\documentclass{biometrika}

\usepackage{amsmath}
\usepackage{amssymb}
\usepackage{amsfonts}
\usepackage{url}
\usepackage{algorithm}
\usepackage{algpseudocode}
\usepackage{tikz}
\usepackage{xcolor}
\usepackage{multirow} 
\usetikzlibrary{arrows.meta,positioning,shapes.multipart,calc}

\usepackage[export]{adjustbox}
\usepackage{rotating}
\usepackage{supertabular}
\usepackage{longtable}
\usepackage{pdflscape}
\usepackage{booktabs}
\usepackage{enumitem}
\usepackage{comment}
\usepackage{graphicx}
\usepackage{placeins}

\definecolor{lpPurple}{HTML}{6A1B9A}

\newif\ifshowrev \showrevfalse
\newcommand{\rev}[1]{#1}
\DeclareRobustCommand{\revn}[1]{\ifshowrev{\leavevmode\color{red}#1}\else#1\fi}
\newcommand{\revncolor}{\ifshowrev\color{red}\fi}
\DeclareRobustCommand{\revb}[1]{\ifshowrev{\leavevmode\color{blue}#1}\else#1\fi}

\definecolor{revcblue}{HTML}{0B5FA5}

\newcommand{\dset}{\mathcal D}
\newcommand{\cset}{\mathcal C}
\newcommand{\ind}[1]{\mathbb{I}\{#1\}}
\newcommand{\mal}{\mathcal}
\newcommand{\mab}{\mathbb}
\providecommand{\coloneqq}{\mathrel{\mathop:}=}

\makeatletter
\providecommand{\paragraph}{\@startsection{paragraph}{4}{\z@}{6pt plus 1pt minus 1pt}{-1em}{\normalfont\itshape}}
\makeatother

\renewcommand{\algorithmicrequire}{\textbf{Input:}}
\renewcommand{\algorithmicensure}{\textbf{Output:}}

\definecolor{linkgreen}{HTML}{1B6E3C}
\usepackage[colorlinks=true,allcolors=linkgreen,hyperfootnotes=false,bookmarksnumbered=true]{hyperref}
\definecolor{revisionOchre}{HTML}{8A591E}
\DeclareRobustCommand{\revd}[1]{\ifshowrev{\leavevmode\color{revisionOchre}#1}\else#1\fi}
\makeatletter
\def\ps@plain{%
  \let\@oddhead\@empty
  \let\@evenhead\@empty
  \def\@oddfoot{\hfil\thepage\hfil}%
  \let\@evenfoot\@oddfoot
}
\makeatother
\hypersetup{
  pdftitle={Weighted confidence set via randomized allocation and honest weighting},
  pdfauthor={Lei Huang, Lingyou Pang, Yunan Wu, Chenglong Ye}
}

\newcommand{\startsupplement}{%
  \FloatBarrier
  \clearpage
  \setcounter{section}{0}%
  \setcounter{subsection}{0}%
  \renewcommand{\thesection}{S\arabic{section}}%
  \renewcommand{\theHsection}{supp.\arabic{section}}%
  \renewcommand{\theHsubsection}{\theHsection.\arabic{subsection}}%
  \resetsuppcounter{equation}%
  \resetsuppcounter{figure}%
  \resetsuppcounter{table}%
  \resetsuppcounter{algorithm}%
  \resetsuppcounter{theorem}%
  \resetsuppcounter{lemma}%
  \resetsuppcounter{corollary}%
  \resetsuppcounter{proposition}%
  \resetsuppcounter{definition}%
  \resetsuppcounter{assumption}%
  \resetsuppcounter{remark}%
  \resetsuppcounter{step}%
  \resetsuppcounter{condition}%
  \resetsuppcounter{property}%
  \resetsuppcounter{restrictions}%
  \resetsuppcounter{example}%
  \resetsuppcounter{algo}%
  \markboth{L. Huang, L. Pang et~al.}{Supplementary material}%
  \pdfbookmark[0]{Supplementary material}{supplement}%
  \section*{Supplementary material}%
}
\newcommand{\resetsuppcounter}[1]{%
  \setcounter{#1}{0}%
  \expandafter\def\csname the#1\endcsname{S\arabic{#1}}%
  \expandafter\def\csname theH#1\endcsname{supp.\arabic{#1}}%
}

\begin{document}
	
	\markboth{L. Huang, L. Pang et~al.}{Honest weighting and coupling design}
	
	\title{Weighted confidence set via randomized allocation and honest weighting}
	
	\author{LEI HUANG\footnotemark[1]\thanks{Lei Huang and Lingyou Pang contributed equally to this work.}}
	\affil{\revn{Department of Statistics and Data Science}, University of California, Davis \\
		\revn{Davis, California 95616, U.S.A.} \email{lllhuang@ucdavis.edu}}
	
	\author{LINGYOU PANG\footnotemark[1]}
	\affil{\revn{Department of Applied Mathematics and Statistics,} Johns Hopkins University, \\
		\revn{Baltimore, Maryland 21218, U.S.A.} \email{lpang7@jh.edu}}
	
	\author{YUNAN WU}
	\affil{Yau Mathematical Sciences Center, Tsinghua University,\\
		\revn{Beijing 100084, China}\email{Corresponding author: wuyunan@mail.tsinghua.edu.cn}}
	\author{\and CHENGLONG YE}
	\affil{Dr. Bing Zhang Department of Statistics, University of Kentucky,\\ \revn{Lexington, Kentucky 40536, U.S.A.} \email{chenglong.ye@uky.edu}}
	
	\setcounter{footnote}{1}
	\maketitle
	
	\begin{abstract}
		Combining several confidence sets is difficult when the candidate sets are statistically dependent. Existing methods often guarantee only a lower coverage level below the nominal one, fix the weights in advance, or select a single candidate. We introduce randomized allocation and honest weighting (RAhW), a framework that adopts honest data-dependent weights and has coverage at least the nominal level. It uses auxiliary randomization to include each point with probability equal to its vote, the accumulative weight of the candidate sets containing it. We study what randomizing the inclusion of points makes possible, how the inclusion decisions should be coupled, and what the optimal coupling costs. With honest Gibbs weights, the expected size of the RAhW-aggregated set exceeds that of the smallest candidate by at most a logarithmic penalty plus twice the size-estimation error, and the weights are stable to such errors. Thresholding all votes at a single uniform random number is the only coupling that minimizes every normalized submodular loss in expectation. Its cost is that the set is empty with the largest probability among all couplings. Lowering this probability makes the set rougher, and we propose a variant that is never empty at the price of a larger expected size. In simulations and a real-data analysis, RAhW maintains nominal coverage with sets 11\% to 51\% shorter than level-corrected majority-vote and randomized mergers.
	\end{abstract}
	\begin{keywords}
		Confidence set aggregation; Coupling design; Finite-sample validity; Honest weighting;
		Randomized confidence set; Submodular optimization.
	\end{keywords}
	
\section{Introduction}\label{sec:intro}

\revd{ Different procedures often produce different confidence sets for a common target \(\theta\), which can either be a fixed parameter or a future response. One special case is} conformal inference, where \revd{varying conformity scores, predictive models, calibration schemes}, or data-splitting \revd{strategies} lead to different conformal prediction intervals \citep{Lei03072018,romano2019conformalized,barber2021predictive}. More generally, suppose we are given a collection of candidate confidence sets $\cset_1,\ldots,\cset_K$ satisfying 
\[
    \mathbb P\{\theta\in\cset_k\}\geq 1-\alpha
    \quad (k=1,\ldots,K)\revd{.}
\]
\revd{Here} the probability is taken over \revd{the randomness in $\cset_k$, or jointly over $(\cset_k,\theta)$ when} \revn{$\theta$ is random}\revd{.}
\revd{Although all $K$ sets share this coverage guarantee, they may differ widely in size and shape and be arbitrarily dependent. The problem, then, is how to combine $\cset_1,\ldots,\cset_K$} to improve efficiency while preserving finite-sample coverage\revd{.}

\revd{Combining} valid confidence sets \revd{adaptively is fundamentally difficult, because individual} marginal validity \revd{will not survive} data-dependent selection \revd{or weighting. If} \revn{the weights or} \revd{chosen sets use the same randomness behind the candidates' coverage guarantees, favoring sets with smaller size can drive coverage below $1-\alpha$. Post-selection inference documents this same mechanism: reusing data to select a procedure and form a confidence set invalidates nominal coverage without adjustment for selection} \citep{Berk2013,fithian2014optimal,Lee2016}.

\revn{Existing} \revd{methods resolve this tension only partially, differing in whether they retain nominal coverage, adaptively aggregate the candidates, or require information beyond} \revn{the realized sets. Treating the} \revd{candidates} \revn{as black boxes, \citet{10.48550/arxiv.2401.09379} study the majority-vote merger $\cset_{\rm maj}=\{y:K^{-1}\sum_{k=1}^K\ind{y\in\cset_k}>1/2\}$, which has coverage at least $1-2\alpha$}\revd{. Using an independent $U\sim{\rm Unif}(0,1)$, they introduce} \revn{two randomized} \revd{variants:} \revn{$\cset^R$}\revd{, with threshold} \revn{$1/2+U/2$ and} \revd{coverage at least} \revn{$1-2\alpha$, and
\[
    \cset^U=\Bigl\{y:K^{-1}\sum_{k=1}^K\ind{y\in\cset_k}>U\Bigr\},
\]}
\revd{with} \revn{coverage at least $1-\alpha$.} \revd{
All three mergers, however, rely on} \revn{equal or prespecified weights and} \revd{cannot adaptively downweight inefficient candidates.}

\revd{Other methods use data-dependent weights, but each has a limitation: coverage requires extra validity conditions, the output is a single candidate, or quantities internal to the candidate procedures are needed}\revn{.} \revn{\citet{10.48550/arxiv.2403.15527} update voting weights sequentially from the past sizes of the candidate sets, with a coverage guarantee that requires a condition relating the weights to the miscoverage indicators. \citet{10.48550/arxiv.2506.20173} select one candidate at random, with selection probabilities constructed to preserve coverage, so that the output is always one of the original sets. When internal quantities such as conformity scores or $p$-values are available, they can be combined before thresholding \citep{10.48550/arxiv.2505.11785}, and localized or covariate-adaptive methods improve individual procedures \citep{Guan2023,HoreBarber2025,GibbsCherianCandes2025,YangKuchibhotla2025}.} \revn{Neither route} \revd{applies} \revn{when only the candidate sets are} \revd{given.}

To our knowledge, no existing procedure uses only the candidate sets, combines them with data-dependent weights, keeps coverage at least $1-\alpha$, and controls the shape of the aggregated set. \revd{To close this gap, we introduce} \revn{randomized allocation and honest weighting (RAhW)}\revb{,} \revd{a framework for data-adaptive confidence-set aggregation at the nominal $1-\alpha$ level. RAhW has two ingredients. First, \textbf{honest weighting} learns candidate weights} \revn{from an independent subsample,} \revd{favoring} \revn{candidates that appear} \revd{more efficient without introducing selection bias.} \revd{Second, \textbf{randomized allocation} uses an independent} \revb{auxiliary random variable} \revd{to include each point} \revn{with probability equal to its vote}\revd{, leaving the coupling across points free to control set geometry. Thresholding} \revb{the vote} \revd{at $U\sim{\rm Unif}(0,1)$ is the simplest instance and} \revn{reduces to $\cset^U$} \revd{under equal weights. Within this framework, we investigate the role of auxiliary randomization} \revb{in general,} \revd{asking what it} \revb{makes possible, how it should be used, and what it costs.}

\revn{Our contributions} \revb{are three-fold}\revn{. First,} \revb{we} \revd{characterize what randomization} \revb{makes possible:} \revd{regardless} \revn{of the} \revd{coupling, every RAhW-aggregated set preserves nominal $1-\alpha$ coverage (}\revn{Proposition~\ref{prop:ct-validity}}\revd{) and has} \revn{expected size} \revd{over the randomization} \revn{equal to the weighted average of the} \revd{candidate} \revn{sizes (Theorem~\ref{thm:expected-size-invariance})}\revd{. Because the expected size depends on} \revn{the weights alone}\revb{, we} \revn{propose honest Gibbs weights, an exponential-weights rule \citep{Catoni2007,McAllester1999,Alquier2024} whose tuning parameter} \revd{bounds the sensitivity of} \revn{the inclusion probabilities} \revd{to size-estimation error} \revn{(Proposition~\ref{prop:gibbs-stability}). Second,} \revb{we determine how} \revd{randomization} \revb{should be used}\revd{: the} \revn{shape of the} \revd{aggregate, including its fragmentation and} \revn{extent, depends on how inclusion decisions} \revd{are coupled across points. On} \revn{every finite partition} \revd{respecting candidate membership, the common-threshold coupling uniquely minimizes all} \revn{normalized submodular} \revd{losses simultaneously in expectation, including} \revn{these measures of shape (Theorem~\ref{thm:universal-submodular-optimality}). For} \revd{any fixed loss, this optimality reflects a} \revn{classical property of the Lov\'asz extension \citep{lovasz1983submodular,Fujishige2005,Bach2013}. Third, we quantify what} \revd{randomization costs: because nominal coverage holds on} \revb{average over the} \revd{auxiliary draw, we derive a lower bound on} \revn{the coverage} \revd{of the common-threshold aggregate conditional on} \revn{each realized threshold (Proposition~\ref{prop:threshold-profile}).} \revd{The aggregated set can also} \revb{be empty, with} \revd{probability} \revn{at most $\alpha$} \revd{on average; at fixed marginals, reducing its empty-set probability necessarily increases roughness (}\revn{Proposition~\ref{prop:price-of-nonemptiness}}\revd{). When empty sets are unacceptable,} \revn{we propose a variant} \revd{that uarantees nonemptiness} \revn{at the cost of} \revd{a larger} \revn{expected size} \revd{(Proposition~\ref{prop:anchored-ct}).}

\section{\revn{Randomized allocation and honest weighting}}
\label{sec:honest-exact-linear-aggregation}

\revd{We now formalize the RAhW framework and then show that every RAhW procedure retains nominal $1-\alpha$ coverage.}

Let \(\theta\in\mal Y\) denote the target quantity, which may be a parameter or a future response. We equip \(\mal Y\) with a measurable structure and assume that all random-set membership indicators considered below are jointly measurable. Let \(\lambda\) be a nonnegative \(\sigma\)-finite measure on \(\mal Y\), so that \(\lambda(\cset)\) \revn{measures} the size of a set \(\cset\). We assume that the relevant conditional expected \(\lambda\)-measures are finite.  

Given candidate confidence sets \(\cset_1,\ldots,\cset_K\subseteq\mal Y\) and  a weight vector
\(w=(w_1,\ldots,w_K)\) in the probability simplex \(\Delta_K=\{u\in[0,1]^K:\sum_{k=1}^{K} u_k=1\}\), for any point $y\in {\mal Y}$, define the \revn{\textbf{weighted vote}} of $y$ as
\begin{equation} \label{eq:weighted-vote}
    v(y)=v(y;w,\cset_{1:K})=\sum_{k=1}^K w_k\ind{y\in\cset_k}\quad (y\in\mal Y).
\end{equation}
That is, $v(y)$ is the total weight of the candidate sets that contain $y$. A deterministic rule includes $y$ when its vote exceeds a fixed threshold, such as $1/2$ in a majority vote. We instead include each point $y$ with probability $v(y)$. Since a uniform random number on $(0,1)$ falls below $v(y)$ with probability $v(y)$, the simplest construction replaces the fixed threshold by a uniform random one shared by all points,
\begin{equation} \label{eq:ct-aggregated-set}
    \cset^{\rm CT}=\{y\in\mal Y:v(y)>U\},
\end{equation}
where \(U\sim\operatorname{Unif}(0,1)\) is independent of all data-generating variables and other auxiliary randomness. We call \revn{$\cset^{\rm CT}$ \textbf{common-threshold aggregation}. Points with larger weighted votes are included whenever points with smaller weighted votes are.}

When \(w_k=1/K\) for all \(k\), \revd{$\cset^{\rm CT}$} reduces to the uniform random-threshold merger \revn{$\cset^U$} of \citet{10.48550/arxiv.2401.09379}. We allow the weights to depend on data, provided that every candidate set keeps coverage at least $1-\alpha$ conditional on the information used to learn the weights. Weights that satisfy this requirement are called \textbf{honest weights}. The simplest way to obtain them is to split the data into two independent parts, learn the weights from the first and construct the candidate sets from the second. Conditioning on the first part then leaves the coverage of every candidate set unchanged. Supplementary Algorithm~\ref{alg:honest-common-threshold} summarizes this implementation.

Sample splitting is sufficient for honest weights but not necessary. The general requirement is the following.

\begin{assumption}\label{ass:conditional-validity-and-measurable}
    Let \(\mal H\) be a conditioning $\sigma$-field containing the data used to learn the weights. We require the weight \revd{vector} \(w\) to be \(\mal H\)-measurable and every candidate set to be conditionally valid in the sense that
\begin{equation}
\label{eq:conditional-validity-honest}
    \mab P(\theta\in\cset_k\mid\mal H)\geq1-\alpha
    \quad (k=1,\ldots,K),
\end{equation}
almost surely. 
\end{assumption}

For example, in a split-conformal construction, \(\mal H\) may contain the held-out subsample used to estimate the \revn{weights} and the training data used to fit the \revn{candidate} procedures, while excluding the calibration data. 

\begin{definition}
    A randomized aggregation is \revn{\textbf{vote-preserving}} if the aggregated set \(\cset\) is conditionally independent of \(\theta\) given \((\mal H,\cset_{1:K})\) and
\begin{equation}
\label{eq:vote-preserving-rule}
    \mab P\!\left(y\in\cset\mid\mal H,\cset_{1:K}\right)
    =\sum_{k=1}^K w_k\ind{y\in\cset_k}=v(y)\quad (y\in\mal Y).
\end{equation}
\revn{A vote-preserving aggregation with honest weights is called an \textbf{RAhW procedure}, and the auxiliary randomness that generates $\cset$ given $(\mal H,\cset_{1:K})$ its \textbf{randomized allocation}.}
\end{definition}

\revd{Thus, conditional on $(\mal H,\cset_{1:K})$}\revn{, a vote-preserving aggregation} \revd{draws $\cset$ independently of $\theta$ so that} \revn{each point $y$ is included with probability} \revd{$v(y)$, while leaving the coupling of} \revn{inclusion decisions} \revd{across points free}\revn{.} \revn{Common-threshold aggregation is the canonical example: the independence and uniformity of \(U\) give}
\begin{equation}
\label{eq:conditional-inclusion-rule}
    \mab P\!\left(y\in\cset^{\rm CT}\mid\mal H,\cset_{1:K}\right)=v(y).
\end{equation}  

\begin{prop}[Validity]
\label{prop:ct-validity}
\revn{Under Assumption~\ref{ass:conditional-validity-and-measurable}, every vote-preserving aggregate $\cset$ satisfies, almost surely,
\begin{equation}
\label{eq:coverage-identity}
    \mab P(\theta\in\cset\mid\mal H)=\sum_{k=1}^K w_k\,\mab P(\theta\in\cset_k\mid\mal H)\geq1-\alpha,
\end{equation}
and hence $\mab P(\theta\in\cset)\geq1-\alpha$. In particular, this holds for $\cset^{\rm CT}$.}
\end{prop}

\revn{By Proposition~\ref{prop:ct-validity},} \revn{every vote-preserving aggregate $\cset$} \revn{retains the level of its candidates, whatever the honest weights and the allocation. With equal weights and the common threshold, this is the guarantee of the merger $\cset^U$ of \citet{10.48550/arxiv.2401.09379}.} \revd{This guarantee averages} \revb{over the auxiliary randomization}\revd{; for the common-threshold aggregate $\cset^{\rm CT}$,} \revb{the next result} \revd{characterizes} \revb{the coverage} \revd{profile conditional on the} \revb{realized threshold} \revd{and bounds it from below}\revb{.}

\begin{prop}[\revn{Coverage given the realized threshold}]
\label{prop:threshold-profile}
\revn{Let $w\in\Delta_K$ be $\mal H$-measurable and suppose that \eqref{eq:conditional-validity-honest} holds. For $u\in[0,1)$ let $\cset_u=\{y\in\mal Y:v(y)>u\}$, so that $\cset^{\rm CT}=\cset_U$, and let $\gamma(u)=\mab P(\theta\in\cset_u\mid\mal H)=\mab P\{v(\theta)>u\mid\mal H\}$. Then, almost surely, $\mab P(\theta\in\cset^{\rm CT}\mid\mal H,U)=\gamma(U)$, the function $\gamma$ is nonincreasing, and
\begin{equation}
\label{eq:threshold-profile}
    \int_0^1\gamma(u)\,du=\mab E\{v(\theta)\mid\mal H\}\geq1-\alpha,
    \qquad
    \gamma(u)\geq1-\frac{\alpha}{1-u}\quad (0\leq u<1).
\end{equation}}
\end{prop}

\revn{Proposition~\ref{prop:threshold-profile}} \revd{shows that nominal $1-\alpha$ coverage} \revb{is an average over} \revd{$U$: conditioning on} \revn{a realized} \revd{threshold $U=u>0$ gives a weaker worst-case guarantee, $1-\alpha/(1-u)$, which decreases in $u$ and remains} \revn{at least $1-2\alpha$ when $u<1/2$.}

Proposition~\ref{prop:ct-validity} gives coverage at least $1-\alpha$ whatever the honest weights and whatever the coupling of the inclusion decisions across points, so both can be chosen for other purposes. 



\section{\revn{Honest Gibbs weights}}
\label{sec:honest-gibbs-marginal-design} 

\revd{This section addresses the first design task: choosing honest weights that preserve nominal coverage and control} \revb{the expected size of the aggregate.} 

\revn{Define the conditional expected size of the $k$-th candidate set as}
\begin{equation}
\label{eq:true-conditional-length}
    \ell_k
    =\mab E\{\lambda(\cset_k)\mid\mal H\}\quad (k=1,\ldots,K).
\end{equation}
Let \(\widehat\ell_1,\ldots,\widehat\ell_K\) be \revd{$\mal H$-measurable} estimators of $\ell_1,\ldots,\ell_K$.
\revn{For instance, when the candidates are prediction intervals, $\widehat\ell_k$ can be the average length of the intervals produced by the $k$-th procedure on the held-out subsample. Section~\ref{sec:experiments} describes the estimates used in the numerical studies.}

We construct the weights by combining these estimators with a prior distribution \(\pi\in\Delta_K\) \revn{with $\pi_k>0$ for every $k$}. For a tuning parameter \(\xi>0\), we define the \revn{\textbf{honest Gibbs weights}} as
\begin{equation}
w_k = \frac{\pi_k\exp(-\xi\widehat \ell_k)}
{\sum_{j=1}^K \pi_j\exp(-\xi\widehat \ell_j)}
\quad (k=1,\ldots,K).
\label{eq:gibbs-weights}
\end{equation}
These weights are \(\mal H\)-measurable and assign greater weight to procedures with smaller estimated expected set sizes\revn{. The parameter \(\xi\) controls their concentration. The weights are the unique minimizer over $q\in\Delta_K$ of $\sum_{k}q_k\widehat\ell_k+\xi^{-1}{\rm KL}(q\|\pi)$, where ${\rm KL}(q\|\pi)=\sum_{k}q_k\log(q_k/\pi_k)$, so the construction is the standard exponential-weights scheme with estimated set size as the loss \citep{Catoni2007,McAllester1999,Alquier2024}. Other regularizers are considered in Supplementary Material, Section~\ref{app:alternative-regularized-designs}.}

\begin{prop}[\revn{Oracle inequality for Gibbs weights}]
\label{thm:gibbs-oracle-inequality}
Let \(w=(w_1,\ldots,w_K)\) be the Gibbs weights defined in \eqref{eq:gibbs-weights}. Any vote-preserving aggregated set $\cset$ formed with these weights \revn{satisfies}
\begin{equation}
\label{eq:gibbs-expected-size-identity}
    \mab E\{\lambda(\cset)\mid \mal H\}
    =
    \sum_{k=1}^K w_k\ell_k .
\end{equation}
Moreover, if
\begin{equation}
\label{eq:length-estimation-event}
    \max_{1\leq k\leq K}|\widehat\ell_k-\ell_k|\leq \delta,
\end{equation}
\revn{then
\begin{equation}
\label{eq:gibbs-oracle-mixture-bound}
    \mab E\{\lambda(\cset)\mid \mal H\}
    \leq
    \inf_{q\in\Delta_K}
    \Bigl\{\sum_{k=1}^K q_k\ell_k+\frac{1}{\xi}{\rm KL}(q\|\pi)\Bigr\}+2\delta ,
\end{equation}
and the right side is at most $\min_{k}\{\ell_k+\xi^{-1}\log(1/\pi_k)\}+2\delta$.}
\end{prop}

\revn{On the event \eqref{eq:length-estimation-event}, the aggregated set achieves adaptivity in size at an extra cost of an entropy term and an estimation term $2\delta$. For the uniform prior $\pi_k=1/K$,}
\rev{\begin{equation}
\label{eq:gibbs-uniform-prior-bound}
    \mab E\{\lambda(\cset)\mid \mal H\}
    \leq
    \min_{1\leq k\leq K}\ell_k
    +
    \frac{\log K}{\xi}
    +2\delta .
\end{equation}}

\revn{These bounds are informative only when $\delta$ is small. \revb{If the estimates only rank the candidates correctly, that is, $\ell_i<\ell_j$ implies $\widehat\ell_i\leq\widehat\ell_j$, then $\sum_k w_k\ell_k\leq\sum_k\pi_k\ell_k$ for every $\xi>0$ (Supplementary Proposition~\ref{prop:exp1b-weak-order-prior}). Weights learned from biased but correctly ordered estimates therefore cannot increase the expected size relative to the prior weights.}}

We next provide a sufficient sampling condition under which \revn{the event \eqref{eq:length-estimation-event}} holds with high probability.

\begin{thm}[\rev{Concentration under bounded auxiliary measurements}]
\label{thm:gibbs-bounded-pilot}
\revn{Let $\mal G$ denote the information available before the auxiliary measurements are drawn. For each procedure $k$, let $\ell_{k1},\ldots,\ell_{kB}\in[0,L]$, with $L<\infty$ a known constant, be measurements of the size of the $k$-th candidate set that are conditionally independent given $\mal G$ with $\mab E\{\ell_{kb}\mid\mal G\}=\mab E\{\lambda(\cset_k)\mid\mal G\}$ (independence across procedures is not required). Let $\widehat\ell_k=B^{-1}\sum_{b=1}^B \ell_{kb}$ and $\mal H=\mal G\vee\sigma(\ell_{kb}:k=1,\ldots,K;\,b=1,\ldots,B)$, and assume that the candidate sets are conditionally independent of the measurements given $\mal G$. Then $\ell_k=\mab E\{\lambda(\cset_k)\mid\mal G\}$ for every $k$ and, for every $\eta\in(0,1)$, with conditional probability at least $1-\eta$ given $\mal G$,
\[
    \max_{1\leq k\leq K}|\widehat\ell_k-\ell_k|
    \leq L\Bigl\{\frac{\log(2K/\eta)}{2B}\Bigr\}^{1/2}.
\]
On this event, every vote-preserving aggregate $\cset$ formed with the Gibbs weights and the uniform prior satisfies
\[
    \mab E\{\lambda(\cset)\mid \mal H\}
    \leq
    \min_{1\leq k\leq K}\ell_k
    +\frac{\log K}{\xi}
    +2L\Bigl\{\frac{\log(2K/\eta)}{2B}\Bigr\}^{1/2}.
\]}
\end{thm}

\revn{\revb{Boundedness is used only for the concentration bound. Supplementary Proposition~\ref{prop:gibbs-unbounded-pilot} gives the corresponding statements for sub-Gaussian measurements and, with median-of-means estimates, for measurements with only a finite variance.} Validity requires none of these conditions.}

\revn{The bound \eqref{eq:gibbs-uniform-prior-bound} \revb{decreases in $\xi$. When $\xi\to\infty$, the weights \eqref{eq:gibbs-weights}} converge to the \textbf{argmin rule}, which places all weight on a candidate $\widehat k\in\arg\min_k\widehat\ell_k$ \revb{and} satisfies \eqref{eq:gibbs-uniform-prior-bound} without the entropy term. However, a finite $\xi$ provides stability, as shown in the following proposition.}

\begin{prop}[\revn{Stability of Gibbs weights}]
\label{prop:gibbs-stability}
\revn{Let $w$ and $w'$ be the Gibbs weights \eqref{eq:gibbs-weights} computed from $\widehat\ell$ and $\widehat\ell'$ with the same prior and the same $\xi$. Then
\[
    \|w-w'\|_1\leq\xi\,\|\widehat\ell-\widehat\ell'\|_\infty .
\]
Consequently, for fixed candidate sets, the corresponding weighted votes satisfy $\sup_{y}|v(y)-v'(y)|\leq(\xi/2)\|\widehat\ell-\widehat\ell'\|_\infty$, and the common-threshold sets formed from $v$ and $v'$ with the same $U$ disagree at any given point with probability at most $(\xi/2)\|\widehat\ell-\widehat\ell'\|_\infty$.}
\end{prop}

By Proposition~\ref{prop:gibbs-stability}, the total change in the weights is at most $\xi$ times the largest change in a size estimate. Equal weights, obtained as $\xi\to0$ under the uniform prior, are stable but do not adapt to $\widehat\ell$. The argmin rule, obtained as $\xi\to\infty$, adapts but is not stable, since near a tie an arbitrarily small change in $\widehat\ell$ moves all the weight. A larger $\xi$ therefore lowers the term $(\log K)/\xi$ in~\eqref{eq:gibbs-uniform-prior-bound} at the price of stability. Section~\ref{sec:experiments} gives the rule used to choose $\xi$ in the numerical studies, and Supplementary Material, Section~\ref{app:regularized-stability}, treats the stability of other regularizers.

Once the honest weights are chosen, the conditional expected size and the inclusion probability $v(y)$ of every point are the same for all vote-preserving aggregates. What remains free is the coupling of the inclusion decisions across points, which determines the shape of the set and the probability that it is empty.

\section{Exact-linear realization and marginal invariance}
\label{sec:marginal-invariance-coupling-polytope}

\revd{This section addresses the second design task: coupling inclusion decisions across points.}

\subsection{Atomwise exact-linear formulation}
\label{subsec:atomwise-exact-linear-formulation}
To reduce the coupling to finitely many inclusion decisions, we partition $\mal Y$ into cells of points that belong to the same candidate sets, and we form the aggregated set as the union of a random selection of cells.
Given $\cset_1,\ldots,\cset_K$, we define the \revn{\textbf{pattern cells}}
\[
    \cset_\Lambda =
    \left(\bigcap_{k\in\Lambda} \cset_k\right)
    \cap
    \left(\bigcap_{k\notin\Lambda} \cset_k^c\right)
    \quad (\Lambda\subseteq\{1,\ldots,K\}).
\]
\revn{The nonempty pattern cells form a finite measurable partition of $\mal Y$, on each cell of which the membership vector $(\ind{y\in\cset_1},\ldots,\ind{y\in\cset_K})$ is constant. A finite measurable partition $\{S_m\}_{m=1}^M$ of $\mal Y$ is a \textbf{refinement} of the pattern-cell partition if each $S_m$ is contained in a single pattern cell\revb{. Its} elements are called \textbf{atoms}.}

Given a fixed refinement $\{S_m\}_{m=1}^M$ and an honest weight vector $w=(w_1,\ldots,w_K)\in\Delta_K$, \revn{define the \textbf{atomwise inclusion probabilities}}
\begin{equation}
\label{eq:atomwise-marginal}
    p_m = \sum_{k=1}^K w_k\ind{S_m\subseteq \cset_k}
    \quad (m=1,\ldots,M).
\end{equation}
\revd{Because candidate} membership is constant \revd{on} each atom, \revd{$p_m=v(y)$ for all $y\in S_m$. These inclusion probabilities} \revb{lie in $[0,1]$} \revd{and} \revb{need not sum to one}\revd{;} \revb{their sum} \revd{gives} \revb{the expected number of included atoms.} \revd{Let} \revn{$B=(B_1,\ldots,B_M)\in\{0,1\}^M$ be an atom-membership vector generated} \revd{by} \revn{auxiliary randomness conditionally independent of $\theta$ given $(\mal H,\cset_{1:K})$.}

\begin{defn}
\label{def:exact-linear-aggregator}
The random set
\begin{equation}
\label{eq:random-set-from-B}
    \cset(B) = \bigcup_{m:B_m=1} S_m
\end{equation}
is called an \revn{\textbf{exact-linear aggregator}} based on the refinement $\{S_m\}_{m=1}^M$ if
\begin{equation}
\label{eq:exact-linear-marginal}
    \mab P(B_m=1\mid \mal H,\cset_{1:K}) = p_m
    \quad (m=1,\ldots,M).
\end{equation}
\revn{The term exact} refers to the equality of the conditional atom-inclusion probabilities \revn{with the weighted votes, not to the coverage of the aggregate, and the term linear to} their specification as weighted sums of the \revn{candidate-set} membership indicators in \eqref{eq:atomwise-marginal}. \revn{A conditional law of $B$ satisfying \eqref{eq:exact-linear-marginal} is called a \textbf{$p$-feasible coupling}.}
\end{defn}

\revn{The definition fixes the coordinatewise marginals of $B$ and leaves its joint law free. Any such law can be generated from a single auxiliary uniform variable, so choosing a coupling amounts to choosing how the randomization is allocated across atoms.}

\subsection{Theoretical guarantee for exact-linear aggregators} \label{subsec:exact-linear-theory}

We next show that every exact-linear aggregator is vote-preserving, has coverage at least $1-\alpha$ under~\eqref{eq:conditional-validity-honest}, and has the same conditional expected size whatever the coupling. The refinement is fixed throughout. For finite unions of intervals on the line, the natural choice is the partition by the endpoints of the candidates. A finer partition admits more couplings (Supplementary Proposition~\ref{prop:refinement-consistency}), but it does not change the common-threshold set~\eqref{eq:ct-aggregated-set}, because whether a point belongs to that set depends only on its own vote and on $U$.

\begin{thm}[\revn{Validity and expected size of exact-linear aggregators}]
\label{thm:exact-linear-characterization-validity}
\label{thm:expected-size-invariance}
Let $w\in \Delta_K$ be $\mal H$-measurable, and let $\cset(B)=\bigcup_{m:B_m=1}S_m$ be a random set based on a finite refinement $\{S_m\}_{m=1}^M$ of the pattern cells.
\revn{(i) The set $\cset(B)$ is an exact-linear aggregator if and only if, for every $y\in\mal Y$,}
    \begin{equation}
    \label{eq:pointwise-exact-linear-rule}
        \mab P(y\in \cset(B)\mid \mal H,\cset_{1:K}) = \sum_{k=1}^K w_k\ind{y\in \cset_k}.
    \end{equation}
    \revn{Consequently, if \eqref{eq:conditional-validity-honest} holds, every exact-linear aggregator satisfies $\mab P(\theta\in \cset(B)\mid \mal H) \geq 1-\alpha$ almost surely.}

    \revn{(ii) For every $p$-feasible coupling $B$,}
    \begin{equation}
    \label{eq:expected-size-invariance-atoms}
        \mab E\{\lambda(\cset(B))\mid \mal H,\cset_{1:K}\} = \sum_{m=1}^M \lambda(S_m)p_m=\sum_{k=1}^K w_k\lambda(\cset_k),
    \end{equation}
    \revn{so the conditional expected $\lambda$-measure does not depend on the coupling.}
\end{thm}

\revn{\revb{Thus exact-linear aggregators are the vote-preserving aggregators that are unions of atoms, and their expected size is the same for every coupling. Their shape is not: connectivity and boundary regularity vary with the coupling.}}

\subsection{Canonical couplings}
\label{subsec:canonical-polytope}
\revd{To illustrate how couplings with the same marginals $p$ differ in behaviour, we consider} \revn{the following $p$-feasible} \revd{constructions}\revn{, whose auxiliary variables are drawn independently of the data and of $\theta$.} \revn{The \textbf{weighted selector} draws $J\sim{\rm Categorical}(w)$ and sets $B_m^{\rm Sel}=\ind{S_m\subseteq\cset_J}$, so that $\cset(B^{\rm Sel})=\cset_J$. The \textbf{common-threshold coupling} draws $U\sim{\rm Unif}(0,1)$ and sets
\begin{equation}
\label{eq:ct-atomwise-coupling}
    B_m^{\rm CT} = \ind{U < p_m} \quad (m=1,\ldots,M),
\end{equation}
so that $\cset(B^{\rm CT}) = \{y\in\mal Y: v(y)>U\} = \cset^{\rm CT}$, recovering \eqref{eq:ct-aggregated-set}. The \textbf{independent coupling} draws $B_m\sim{\rm Bernoulli}(p_m)$ independently across atoms. A Gaussian-copula coupling gives intermediate dependence, and a balanced coupling concentrates the number of included atoms near its mean\revb{. See} Supplementary Material, Sections~\ref{app:coupling-polytope-examples} and~\ref{app:additional-experiments}.}

\subsection{The coupling polytope} \label{subsec:coupling-polytope}
\revd{To optimize systematically over all $p$-feasible couplings rather than individual examples, fix} $(\mal H,\cset_{1:K})$ and the chosen \revn{refinement} $\{S_m\}_{m=1}^M$, so that the marginal vector $p=(p_1,\ldots,p_M)\in[0,1]^M$ is fixed. A conditional joint law of $B\in\{0,1\}^M$ is represented by its probability vector $q=(q_b)_{b\in\{0,1\}^M}$, where $q_b=\mab P(B=b\mid \mal H,\cset_{1:K})$\revn{, and the $p$-feasible couplings form the coupling polytope}
\begin{equation}
\label{eq:coupling-polytope}
    \mal Q(p) = \left\{ q\in\mathbb R_+^{2^M}: \sum_{b}q_b=1,\ \sum_{b}q_b b_m=p_m,\ m=1,\ldots,M \right\}\revn{,}
\end{equation}
\revn{which is nonempty since it contains the independent coupling. For a bounded loss $\Psi:\{0,1\}^M\to\mathbb R$, the conditional expectation of $\Psi(B)$ is linear in $q$, so optimizing it over $p$-feasible couplings is the linear program
\begin{equation}
\label{eq:coupling-lp}
    \min_{q\in\mal Q(p)} \sum_{b\in\{0,1\}^M} q_b\Psi(b).
\end{equation}}
\revb{This program is studied in Supplementary Proposition~\ref{prop:coupling-polytope-lp}. It has $2^M$ variables but} \revn{need not be solved numerically in the cases we consider. For every normalized submodular loss the common-threshold coupling is a solution (Theorem~\ref{thm:universal-submodular-optimality}), and under} \revd{an upper bound on} \revn{the empty-set} \revd{probability} \revn{of Section~\ref{subsec:empty-set-control}}\revd{,} \revn{a submodular loss can be minimized in time polynomial in $M$ \citep{GrotschelLovaszSchrijver1981,Schrijver2000}}\revb{, as described in Supplementary Material, Section~\ref{app:empty-constrained-computation}}\revn{.}

\subsection{Empty-set probability under fixed marginals}
\label{subsec:empty-set-control}
\revd{Across} \revn{the coupling polytope} \revd{$\mal Q(p)$, the} coupling also \revd{governs} the probability that the aggregate is empty. Conditional on $(\mal H,\cset_{1:K})$, write $\pi_{\emptyset}(B)=\mab P\{\cset(B)=\emptyset\mid\mal H,\cset_{1:K}\}$.

\begin{prop}[Sharp empty-set bounds]
\label{prop:empty-set-extremality}
\revn{Let $q_{\min}(p)=\max\{0,1-\sum_{m=1}^M p_m\}$ and $q_{\max}(p)=1-\max_m p_m$.} For any $p$-feasible coupling $B$,
\begin{equation}
\label{eq:empty-set-sharp-bounds}
q_{\min}(p)
\leq \pi_{\emptyset}(B)\leq
q_{\max}(p).
\end{equation}
Both bounds are sharp. \revn{The upper bound is attained by the common-threshold coupling,
\begin{equation}
\label{eq:ct-empty-probability}
\pi_{\emptyset}(B^{\rm CT})=1-\max_m p_m,
\end{equation}
and the lower bound by the ordered wrapped-interval coupling described below.}
\end{prop}
The \textbf{ordered wrapped-interval coupling} draws $U\sim{\rm Unif}(0,1)$ and includes atom $m$ when $U+j$ lies in $[c_{m-1},c_m)$ for some integer $j\geq0$, where $c_0=0$ and $c_m=\sum_{j=1}^m p_j$. These intervals are laid end to end from $0$ to $\sum_{m=1}^M p_m$, so the aggregate is empty exactly when $U\geq\sum_{m=1}^M p_m$, which has probability $q_{\min}(p)$ and cannot happen when $\sum_{m=1}^M p_m\geq1$. For example, let $p=(0.5,0.4,0.3)$, so that $(c_0,c_1,c_2,c_3)=(0,0.5,0.9,1.2)$, and let $U=0.55$. Then $B_m^{\rm CT}=\ind{p_m>0.55}=0$ for every $m$ and the common-threshold aggregate is empty, whereas $\ind{0.55\in[c_{m-1},c_m)}=1$ for $m=2$ and the wrapped-interval coupling includes the second atom. By~\eqref{eq:ct-empty-probability}, the common-threshold aggregate is empty with probability $1-\max_{y}v(y)$, which is zero if and only if all candidates with positive weight share a common point.

\revn{The empty set never contains $\theta$, so by \eqref{eq:coverage-identity} every vote-preserving aggregate $\cset$ under Assumption~\ref{ass:conditional-validity-and-measurable} satisfies
\begin{equation}
\label{eq:empty-at-most-alpha}
    \mab P(\cset=\emptyset\mid\mal H)\leq\mab P(\theta\notin\cset\mid\mal H)\leq\alpha .
\end{equation}}
For the common-threshold coupling, \eqref{eq:empty-at-most-alpha} states that $\mab E\{q_{\max}(p)\mid\mal H\}\leq\alpha$, so the aggregate is empty with probability at most $\alpha$ on average over the candidate sets. For particular candidate sets $q_{\max}(p)$ can exceed $\alpha$, and it equals $1/2$ for two disjoint candidates with equal weights. Any empty-set probability between $q_{\min}(p)$ and $q_{\max}(p)$ can be attained at the same marginals by using the common-threshold coupling with some probability and the wrapped-interval coupling otherwise (Supplementary Material, Section~\ref{app:empty-constrained-computation}). The couplings in $\mal Q(p)$ thus share their coverage and conditional expected size, and differ in the shape of the set and in the probability that it is empty. Section~\ref{sec:universal-submodular-optimality} determines which coupling is best for shape and what a lower empty-set probability costs.

\section{Universal submodular optimality}
\label{sec:universal-submodular-optimality} 

\revd{We now solve the coupling-design problem over $\mal Q(p)$ and address its trade-off with empty realizations. Section~\ref{subsec:ct-optimality}} \revb{shows that the} \revd{common-threshold coupling uniquely minimizes all normalized submodular losses simultaneously in expectation, and Section~\ref{subsec:nonempty-nested} quantifies the cost of lowering empty-set probability and introduces a nonempty anchored variant.}

\subsection{\revn{Optimality of the common-threshold coupling}}
\label{subsec:ct-optimality}

\revd{To identify} \revb{the optimal coupling} \revd{over $\mal Q(p)$, we represent expected losses through} the Lov{\'a}sz extension \revd{and} \revn{show that the common-threshold coupling} \revd{is the unique $p$-feasible law that simultaneously} \revn{minimizes the expectation of every normalized submodular loss.}

Throughout this section, we condition on $(\mal H,\cset_{1:K})$ and fix the \revn{refinement}, any graph defined on its atoms, and the marginal inclusion probabilities $p_1,\ldots,p_M$. \revn{\revb{Under the common-threshold coupling $B^{\rm CT}$ in \eqref{eq:ct-atomwise-coupling}, every indicator is a function of the same $U$, so the inclusion decisions are \textbf{nested}: an atom is included whenever an atom with the same or a smaller inclusion probability is.} 

A function $\Psi:\{0,1\}^M\to\mathbb R$ is \textbf{submodular} if $\Psi(b)+\Psi(b')\geq\Psi(b\vee b')+\Psi(b\wedge b')$ for all $b,b'\in\{0,1\}^M$, where $\vee$ and $\wedge$ denote entrywise maximum and minimum, and \textbf{normalized} if $\Psi(\mathbf 0)=0$. Normalization entails no loss of generality, since subtracting $\Psi(\mathbf 0)$ shifts the expected loss of every coupling by the same amount.} Let $\sigma$ be a permutation of $\{1,\ldots,M\}$ such that $
    p_{\sigma(1)}
    \geq
    \cdots
    \geq
    p_{\sigma(M)},$
with $p_{\sigma(M+1)}=0$, and define the nested index sets $
    A_j
    =
    \{\sigma(1),\ldots,\sigma(j)\}.$ The Lov{\'a}sz extension of $\Psi$ evaluated at $p$ is
\begin{equation}
\label{eq:lovasz-extension}
    f_\Psi(p)
    =
    \sum_{j=1}^M
    \bigl(p_{\sigma(j)}-p_{\sigma(j+1)}\bigr)
    \Psi(\mathbf 1_{A_j}).
\end{equation}

For a normalized submodular function, the Lov{\'a}sz extension agrees with its convex closure on $[0,1]^M$ \citep{lovasz1983submodular,Fujishige2005,Bach2013}.
This characterization yields the following result.

\begin{thm}[Universal lower bound for submodular losses]
\label{thm:universal-submodular-optimality}
Let $\Psi:\{0,1\}^M\to\rev{\mathbb R}$ be a normalized submodular function. For every $p$-feasible coupling $B$,
\begin{equation}
\label{eq:submodular-lower-bound}
    \mab E\{\Psi(B)\mid\mal H,\cset_{1:K}\}
    \geq
    f_\Psi(p)
    \revn{\;=\;\mab E\{\Psi(B^{\rm CT})\mid\mal H,\cset_{1:K}\},}
\end{equation}
\revn{so the common-threshold coupling attains the bound.}
\revn{Conversely, let $B$ be a $p$-feasible coupling such that $\mab P(B_i\neq B_m\mid\mal H,\cset_{1:K})=|p_i-p_m|$ for all $i<m$, as is the case if $B$ attains equality in \eqref{eq:submodular-lower-bound} for every normalized submodular $\Psi$. Then, conditional on $(\mal H,\cset_{1:K})$, $B$ has the same law as $B^{\rm CT}$.}
\end{thm}

\revn{The} \revd{bound~\eqref{eq:submodular-lower-bound}} \revn{and its attainment by a nested chain are classical properties of the Lov}\revd{{\'a}sz} \revn{extension.} \revb{For set aggregation,} \revd{Theorem~\ref{thm:universal-submodular-optimality} implies} \revb{that the} \revd{common-threshold} \revb{coupling is} \revd{optimal across every normalized submodular} \revb{loss $\Psi$ and every} \revd{finite refinement}\revb{, so neither} \revd{need be specified} \revb{in advance.} \revd{Equivalently, the} \revb{vote function $v$ is a fuzzy confidence set in the sense of \citet{GeyerMeeden2005},} \revd{assigning} \revb{each point a degree of membership in $[0,1]$.} \revd{Among all random-set realizations matching these inclusion probabilities, Theorem~\ref{thm:universal-submodular-optimality} uniquely distinguishes} \revb{$\cset^{\rm CT}$} \revd{by this simultaneous optimality}\revb{.}

\begin{rmk}[\revb{Measures of shape}]
\label{rmk:shape-losses}
\revb{Two choices of $\Psi$ in Theorem~\ref{thm:universal-submodular-optimality}} \revd{capture} \revb{the shape of the aggregate} \revd{through its} \revb{inclusion pattern $b\in\{0,1\}^M$}\revd{. First, let} \revb{$G$ be a graph} \revd{on} \revb{the atoms} \revd{whose edges $(i,m)\in E$ join neighbours with weights} \revb{$a_{im}\geq0$. The graph total variation ${\rm TV}_G(b)=\sum_{(i,m)\in E}a_{im}|b_i-b_m|$} \revd{measures boundary roughness by summing} \revb{the weights of} \revd{edges between included and excluded atoms. Second, let} \revb{$g_m\geq0$ be a severity score} \revd{measuring the extremeness of} \revb{atom $S_m$, for instance} \revd{its distance} \revb{from a point estimate. The robust-envelope loss $\Psi_g(b)=\max_{m:b_m=1}g_m$,} \revd{with $\Psi_g(\mathbf 0)=0$, measures extent by} \revb{the largest score among included atoms. Both losses are normalized and submodular}\revd{, so the} \revb{common-threshold coupling minimizes the expectations of ${\rm TV}_G(B)$ and $\Psi_g(B)$ among all $p$-feasible couplings for every graph and all scores}\revd{;} \revb{Supplementary Corollary~\ref{cor:graph-roughness} gives the} \revd{resulting} \revb{lower bounds. For finite unions of intervals on the line,} \revd{ordering} \revb{the atoms from left to right and} \revd{joining} \revb{consecutive atoms by} \revd{unit-weight edges makes} \revb{${\rm TV}_G(b)$ the number of boundary changes $N_{\rm bd}(b)=\sum_{m=1}^{M-1}\ind{b_m\neq b_{m+1}}$,} \revd{while} \revb{the number of connected components is $N_{\rm cc}(b)=\{b_1+b_M+N_{\rm bd}(b)\}/2$}\revd{;} \revb{the common-threshold coupling minimizes the expectations of both.}
\end{rmk}

\subsection{\revn{Reconciling nonemptiness and nestedness}}
\label{subsec:nonempty-nested}

\revn{The nested structure} \revd{behind Theorem~\ref{thm:universal-submodular-optimality} also drives $\cset^{\rm CT}$ to the upper empty-set bound of} \revn{Proposition~\ref{prop:empty-set-extremality}}\revd{, and because normalized losses vanish} \revb{on the empty set,} \revn{part of} \revd{its advantage} \revn{is earned on empty realizations.} \revd{We next show that this tension is unavoidable} \revn{at fixed marginals}\revd{, and then resolve it by anchoring} \revb{the highest-vote points}\revn{.}

\begin{prop}[\revn{Price of nonemptiness at fixed marginals}]
\label{prop:price-of-nonemptiness}
\revn{Let $m^\star$ be an atom with $p_{m^\star}=\max_mp_m$. For every $p$-feasible coupling $B$,
\begin{equation}
\label{eq:price-of-nonemptiness}
    \sum_{m\neq m^\star}
    \mathopen{\revb{\bigl(}}\mab P(B_m\neq B_{m^\star}\mid\mal H,\cset_{1:K})-|p_m-p_{m^\star}|\mathclose{\revb{\bigr)}}
    \geq
    2\mathopen{\revb{\bigl(}}\revb{\pi_\emptyset(B^{\rm CT})}-\pi_\emptyset(B)\mathclose{\revb{\bigr)}}.
\end{equation}
In particular, if $\max_mp_m<1$, no $p$-feasible coupling with $\pi_\emptyset(B)<\revb{\pi_\emptyset(B^{\rm CT})}$ attains the bound \eqref{eq:submodular-lower-bound} for every normalized submodular loss.}
\end{prop}

\revd{For the star graph joining} \revb{atom $m^\star$ to every other atom} \revd{with unit edge weights, the left side of~\eqref{eq:price-of-nonemptiness} is the excess} \revb{expected graph total variation} \revd{(Remark~\ref{rmk:shape-losses}) of $B$ over $B^{\rm CT}$}\revb{. The right side is twice the} \revd{reduction in empty-set probability}\revb{, so lowering this probability} \revd{increases expected} \revb{total variation by at least twice as much. This} \revd{penalty arises from holding the marginals} \revb{$p_m$} \revd{fixed: always including} \revb{the highest-vote points} \revd{eliminates empty realizations for every coupling and makes} \revb{the right side} \revd{of~\eqref{eq:price-of-nonemptiness} vanish}\revb{.} \revn{Suppose that some candidate with positive weight is nonempty, let $v_{\max}=\max_{y}v(y)$, and let $T=\{y:v(y)=v_{\max}\}$} \revb{be the set of highest-vote points. When} \revd{empty aggregates are unacceptable, we define} \revb{the} \revn{\textbf{anchored common-threshold set}
\begin{equation}
\label{eq:anchored-ct}
    \cset^{\rm CT+}=\cset^{\rm CT}\cup T\revb{.}
\end{equation}}
\revb{It} \revn{coincides with $\cset^{\rm CT}$ unless the latter is empty, in which case it} \revb{is} \revn{$T$.}

\begin{prop}[\revn{Anchored common threshold}]
\label{prop:anchored-ct}
\revn{Let $w\in\Delta_K$ be $\mal H$-measurable and suppose that \eqref{eq:conditional-validity-honest} holds. Then \revb{the following hold. (i) The set} $\cset^{\rm CT+}$ is nonempty, $\cset^{\rm CT}\subseteq\cset^{\rm CT+}$, and $\mab P(\theta\in\cset^{\rm CT+}\mid\mal H)\geq\mab P(\theta\in\cset^{\rm CT}\mid\mal H)\geq1-\alpha$ almost surely\revb{. (ii) Its} conditional expected size satisfies
\[
    \mab E\{\lambda(\cset^{\rm CT+})\mid\mal H,\cset_{1:K}\}
    =\sum_{k=1}^Kw_k\lambda(\cset_k)+(1-v_{\max})\lambda(T)
    \leq\frac{1}{v_{\max}}\sum_{k=1}^Kw_k\lambda(\cset_k).
\]
\revb{(iii) On} every refinement $\{S_m\}_{m=1}^M$, $\cset^{\rm CT+}$ is the common-threshold coupling for the anchored marginals $\tilde p_m=1$ if $p_m=\max_jp_j$ and $\tilde p_m=p_m$ otherwise, and therefore minimizes the expectation of every normalized submodular loss among all couplings with marginals $\tilde p$.}
\end{prop}

\revd{In} \revb{Proposition~\ref{prop:anchored-ct}(ii)}\revd{, the extra term $(1-v_{\max})\lambda(T)$ weights $\lambda(T)$} \revb{by the} \revd{conditional empty-set probability $\pi_\emptyset(B^{\rm CT})=1-v_{\max}$, which averages} \revb{at most $\alpha$} \revd{given $\mal H$ by~\eqref{eq:empty-at-most-alpha}. The accompanying bound limits the conditional} \revb{expected size of $\cset^{\rm CT+}$} \revd{to} \revb{at most $1/v_{\max}$ times that of $\cset^{\rm CT}$.}

\revn{In summary,} \revd{whenever} \revb{$v_{\max}<1$}\revd{, no aggregate simultaneously retains} \revb{the inclusion probabilities $p$, which} \revd{yield the expected-size identity~\eqref{eq:expected-size-invariance-atoms} of} \revb{Theorem~\ref{thm:exact-linear-characterization-validity}}\revd{, guarantees nonemptiness, and preserves} \revb{the nested} \revd{structure of} \revb{Section~\ref{subsec:ct-optimality}}\revd{:} \revb{$\cset^{\rm CT}$ can be empty} \revd{(Proposition~\ref{prop:empty-set-extremality}),} \revn{a $p$-feasible} \revb{coupling with} \revd{lower empty-set probability}\revb{, such as the} \revd{weighted selector, breaks nestedness (Proposition~\ref{prop:price-of-nonemptiness}), and} \revb{$\cset^{\rm CT+}$} \revd{incurs} \revb{a larger expected size} \revd{(Proposition~\ref{prop:anchored-ct}). With the theoretical characterization of honest weighting and coupling design complete, Section~\ref{sec:experiments} examines these trade-offs numerically and compares the resulting procedure with existing merging and selection rules.}

\raggedbottom
\section{Numerical studies}
\label{sec:experiments}

\subsection{\revd{Experimental design and methods}}
\label{subsec:exp-methods}
\revd{Our} \revb{numerical studies} \revd{test three implications of the theory: how} honest Gibbs weights \revd{trade mean size against stability, how} \revn{the coupling} \revd{governs set geometry and empty-set behaviour} at fixed marginals\revd{, and how RAhW compares} \revn{with existing merging and selection rules.} \revd{We first \revb{study the weights and the coupling separately in} controlled candidate-set simulations (Section~\ref{subsec:exp1-exact-sets}), a heteroskedastic split-conformal regression study (Section~\ref{subsec:exp2-synthetic-conformal}), and the} \revb{California Housing data} \revd{(Section~\ref{subsec:exp3-california}), and then benchmark the default procedure against external baselines (Section~\ref{subsec:external-comparisons}). Throughout,} \revb{weights are} \revd{learned from independent data} \revb{before the final} \revd{candidate} \revb{sets are} \revd{formed; implementation} \revb{details and} \revd{additional results appear} \revb{in} Supplementary Material, Section~\ref{app:additional-experiments}.

\revd{For the weighting step, we} \revn{compare three} \revd{$\mal H$-measurable rules:} \revn{uniform weights, $w_k=1/K$}\revd{, honest Gibbs weights~\eqref{eq:gibbs-weights} with the scale-invariant tuning} \revn{$\xi=\kappa/\operatorname{median}_j\widehat\ell_j$} \revd{at} \revn{$\kappa=20$ (Supplementary Material, Section~\ref{app:gibbs-tuning-guidance})}\revd{, and} \revn{the argmin rule, which places all weight on the candidate with the smallest estimated size and amounts to} \revd{single-candidate selection on} \revn{independent validation data.} \revd{Because all three rules} \revn{are $\mal H$-measurable, Proposition~\ref{prop:ct-validity}} \revd{guarantees nominal coverage at level $1-\alpha=0.90$ whenever they are paired} \revn{with a} \revd{$p$-feasible coupling.}

\revd{For the coupling step,} we compare the six \revd{$p$-feasible constructions} \revn{of Sections~\ref{subsec:canonical-polytope} and~\ref{subsec:empty-set-control}}\revd{: the common-threshold coupling; the} \revb{weighted selector}\revd{,} \revn{a selection rule of the type studied by \citet{10.48550/arxiv.2506.20173}}\revd{;} \revb{the ordered wrapped-interval coupling, which minimizes empty-set probability}\revd{;} \revb{and the Gaussian-copula, independent and balanced couplings.} \revn{Supplementary Table~\ref{tab:rahw-components}} \revd{summarizes} \revn{all components.} \revd{Unless noted otherwise, boldface} \revn{marks the best entry within each comparable setting}\revd{:} \revn{closest to $0.90$ for coverage and} \revd{smallest} \revn{otherwise.}

\subsection{\revb{Simulation 1: known candidate sets}}
\label{subsec:exp1-exact-sets}
\revd{Specifying candidate sizes and sets directly removes model-estimation error and \revb{separates the effect of the weights from that of the coupling}}\revb{. Simulation~1A} \revd{\revb{studies the weights}, comparing} honest Gibbs weights with the argmin rule \revd{under noisy size estimates and near-ties among candidates; Simulation~1B \revb{studies the coupling}} at fixed marginals\revd{, contrasting all six} \revb{$p$-feasible couplings} \revd{on multi-component sets where shape and empty-set behaviour diverge.}

\medskip\noindent\textbf{\revd{Simulation~1A: weighting under near-ties}}\par\nopagebreak\smallskip\noindent

To compare the average size and the stability of Gibbs weighting and the argmin rule when several candidates have nearly equal expected sizes, we draw the index $k^\star$ of the smallest candidate uniformly from $\{1,\ldots,K\}$ with $K=10$ and set the expected sizes on a circle as
\[
\ell_k=1+\Delta\,\revb{\min\{|k-k^\star|,K-|k-k^\star|\}},
\]
\revb{so} \revd{that $\ell_k$} \revb{increases by $\Delta>0$ with each step away from $k^\star$.} \revb{The weights are computed from estimates of the sizes, generated as} $\widehat\ell_k=\max\{\ell_k+\sigma_k\bar\varepsilon_k,10^{-6}\}$\revb{. Here $\bar\varepsilon_k$ is the mean of $B$ independent noise variables with} a Gaussian, scaled-$t_3$ or contaminated Gaussian distribution\revb{, and $\sigma_k$ is a scale specific to candidate $k$.} We compare Gibbs weighting with $\kappa=20$ and the argmin rule over $50{,}000$ replications. Table~\ref{tab:exp1-near-tie} reports results for $\Delta=0.03$\revb{, and} \revn{Supplementary Table~\ref{tab:exp1-near-tie-sensitivity}} \revb{gives} the full grid $\Delta\in\{0.01,0.03,0.10\}$. Performance is measured by the excess expected size\revb{,}
\[
\revb{R_{\rm Gibbs}=\sum_{k=1}^K w_k\ell_k-\min_j\ell_j,\qquad R_{\rm argmin}=\ell_{\widehat k}-\min_j\ell_j,}
\]
\revb{for the Gibbs weights $w$ and for the candidate $\widehat k$ chosen by the argmin rule.}

\begin{table}[!htbp]
\setlength{\tabcolsep}{7pt}
\tbl{\revb{Simulation}~1A: \revb{excess expected size} \revd{(}$\Delta=0.03$\revd{)}}{%
\begin{tabular}{llccccc}
\hline
Noise & $B$ & \revb{$R_{\rm Gibbs}$} & \revb{$R_{\rm argmin}$} & \revb{SD ratio} & \revb{$q_{0.95}^{\rm Gibbs}$} & \revb{$q_{0.95}^{\rm argmin}$} \\
\hline
Gaussian & 10 & 0.0573 & \textbf{0.0557} & 0.72 & \textbf{0.1136} & 0.1200 \\
Gaussian & 25 & 0.0509 & \textbf{0.0457} & 0.59 & \textbf{0.0908} & 0.1200 \\
$t_3$ & 10 & 0.0569 & \textbf{0.0549} & 0.71 & \textbf{0.1143} & 0.1200 \\
$t_3$ & 25 & 0.0509 & \textbf{0.0452} & 0.59 & \textbf{0.0900} & 0.1200 \\
Contaminated & 10 & 0.0644 & 0.0641 & 0.85 & \textbf{0.1243} & 0.1500 \\
Contaminated & 25 & 0.0594 & \textbf{0.0584} & 0.76 & \textbf{0.1184} & 0.1200 \\
\hline
\end{tabular}}
\label{tab:exp1-near-tie}
\begin{tabnote}
\revd{Means} \revb{of $R_{\rm Gibbs}$ and $R_{\rm argmin}$}\revd{,} \revb{SD ratio} \revd{$\mathrm{SD}(R_{\rm Gibbs})/\mathrm{SD}(R_{\rm argmin})$, and $0.95$ quantiles $q_{0.95}$} \revb{over $50{,}000$ replications. Bold marks a mean smaller at the $0.001$ level in a paired $t$ test, and the smaller} \revd{$0.95$ quantile}\revb{.}
\end{tabnote}
\end{table}

\revn{In all six settings of Table~\ref{tab:exp1-near-tie},} \revb{$R_{\rm Gibbs}$ has a smaller standard deviation and a smaller $0.95$ quantile than $R_{\rm argmin}$, while $R_{\rm argmin}$ has a smaller mean,} \revn{by between $0.5\%$ and $13\%$ of its own value. \revb{A mean in bold is smaller than the other at the $0.001$ level in a paired $t$ test.} This is the trade-off described after Proposition~\ref{prop:gibbs-stability}\revb{. The argmin rule gives a smaller size on average, and Gibbs weighting is more stable.}}

\medskip\noindent\textbf{\revd{Simulation~1B: couplings at fixed marginals}}\par\nopagebreak\smallskip\noindent
To check that the couplings have the same expected size but differ in shape and in the probability of an empty set (Sections~\ref{sec:marginal-invariance-coupling-polytope} and~\ref{sec:universal-submodular-optimality}), we use candidate sets that are unions of disjoint intervals, some far from $\theta$. For such sets the number of connected components and the robust-envelope loss of Remark~\ref{rmk:shape-losses} vary across $p$-feasible couplings. Let $\mal Y=[0,41)$ with Lebesgue measure $\lambda$, partitioned into the $M=41$ atoms $S_m=[m,m+1)$ $(m=0,\ldots,40)$, and let $\theta\in S_{20}$. With probability $0.9$ the candidate $\cset_k$ equals a set $C_k^{(1)}$ that contains $\theta$, and otherwise it equals a set $C_k^{(0)}$ that does not, independently for $k=1,\ldots,10$. Here $C_k^{(1)}$ is a union of three disjoint intervals, a central one containing $S_{20}$ and one on each side, and $C_k^{(0)}$ is obtained by moving the central interval to the right, away from $S_{20}$. For example, $C_1^{(1)}=[3,5)\cup[19,22)\cup[35,37)$ and $C_1^{(0)}=[3,5)\cup[26,29)\cup[35,37)$. For Gibbs weighting, the size estimates are reference sizes plus Gaussian noise with scale proportional to $B^{-1/2}$, where $B=25$ (Supplementary Material, Section~\ref{app:exp1b-design}).


Conditional on the realized candidate sets and weights, we compare the six couplings \revn{of Section~\ref{subsec:exp-methods}} \revd{at identical atomwise marginals} $p$. Table~\ref{tab:exp1-fixed-marginal-couplings} summarizes \revn{$100{,}000$ replications} \revd{per row, where} \revb{$P_0$} \revd{denotes} \revb{the empty-set probability} \revd{and $\Psi_g$ uses severity scores} \revb{$g_m=|m-20|/20$}\revd{. Metric definitions and further summaries are in} Supplementary Material, Section~\ref{app:exp-common-protocol}, \revd{and} \revb{Supplementary} Table~\ref{tab:exp1-fixed-marginal-couplings-full}\revd{.}

\revd{Three patterns emerge from} Table~\ref{tab:exp1-fixed-marginal-couplings}\revd{. First,} Gibbs weighting \revd{lowers} expected size \revd{from $9.320$ to $7.373$, and at fixed} Gibbs marginals \revd{all six couplings share this exact} expected size \revd{and nominal coverage while diverging in shape,} size variability and \revd{emptiness. Second, under Gibbs weights, the} \revn{common-threshold coupling} \revd{achieves the lowest extent, with $\Psi_g=0.575$ versus $0.817$ to $0.833$,} at the cost of greater size variability and \revd{$P_0=0.089<\alpha$, consistent with~\eqref{eq:empty-at-most-alpha}; conditioning on nonempty realizations still leaves $\Psi_g=0.631$} \revn{well below} \revd{the selector's} \revn{$0.828$}\revd{, while mean components shift to} \revn{$3.25$} \revd{versus} \revn{$2.96$}\revd{. Third, the} \revn{wrapped-interval coupling} attains the \revd{zero-emptiness bound $P_0=0$ at the price of much higher fragmentation, $N_{\rm cc}=4.927$}.

\revn{In an independent} \revd{Gibbs-weighted replication} \revn{(Supplementary Tables~\ref{tab:exp1b-anchored} and~\ref{tab:exp1b-level-sets}), the anchored set $\cset^{\rm CT+}$ of Section~\ref{subsec:nonempty-nested}} \revd{eliminates empty realizations, achieves $\Psi_g=0.597$ and coverage $0.963$, and increases} \revn{expected size} \revd{by only} \revn{$3.0\%$ above $7.373$.}

\begin{table}[!htbp]
\setlength{\tabcolsep}{5pt}
\tbl{\revb{Simulation}~1B: fixed-marginal couplings \revd{on} multi-component \revb{sets}}{%
\begin{adjustbox}{max width=\textwidth}
\begin{tabular}{llcccccc}
\hline
Weight & Coupling & Coverage & \revb{Average length (SD)} & $P_0$ & $N_{\rm cc}$ & $N_{\rm bd}$ & $\Psi_g$ \\
\hline
Uniform & Sel & 0.901 & 9.320 (1.664) & \textbf{0.000} & 2.950 & 5.901 & 0.800 \\
Uniform & CT & 0.901 & 9.320 (8.419) & 0.098 & \textbf{2.436} & \textbf{4.872} & \textbf{0.511} \\
Gibbs & Sel & 0.899 & \textbf{7.373} (0.650) & \textbf{0.000} & 2.962 & 5.924 & 0.828 \\
Gibbs & CT & 0.902 & \textbf{7.373} (4.717) & 0.089 & 2.961 & 5.922 & 0.575 \\
Gibbs & GC & 0.901 & \textbf{7.373} (1.973) & \textbf{0.000} & 3.814 & 7.628 & 0.817 \\
Gibbs & Ind & 0.901 & \textbf{7.373} (1.615) & \textbf{0.000} & 4.240 & 8.479 & 0.827 \\
Gibbs & Bal & \textbf{0.900} & \textbf{7.373} (\textbf{0.521}) & \textbf{0.000} & 4.304 & 8.608 & 0.830 \\
Gibbs & MinE & \textbf{0.900} & \textbf{7.373} (\textbf{0.521}) & \textbf{0.000} & 4.927 & 9.854 & 0.833 \\
\hline
\end{tabular}
\end{adjustbox}}
\label{tab:exp1-fixed-marginal-couplings}
\begin{tabnote}
\revd{Entries summarize $100{,}000$ replications per row. Abbreviations:} \revn{Sel, weighted selector; CT, common threshold; GC, Gaussian copula; Ind, independent; Bal, balanced; MinE, ordered wrapped-interval coupling;} \revb{Average length} \revd{(SD),} \revb{mean conditional expected length} \revd{(SD} \revb{of realized} \revd{length);} \revn{$P_0$}\revd{, empty-set probability}\revn{; $N_{\rm cc}$, mean connected components; $N_{\rm bd}$, mean boundary changes; $\Psi_g$, mean robust-envelope loss.}
\end{tabnote}
\end{table}

\subsection{\revb{Simulation 2: split-conformal regression}}
\label{subsec:exp2-synthetic-conformal}

We next introduce model estimation error, heteroskedasticity, and heterogeneous regression estimators \revd{in a split-conformal setting. Comparing} the weighted selector and \revd{common-threshold coupling at matched Gibbs marginals confirms that the invariance and extent guarantees of Theorems~\ref{thm:exact-linear-characterization-validity} and~\ref{thm:universal-submodular-optimality} carry over to fitted intervals: both retain} \revn{nominal coverage} and essentially identical average \revd{length across} \revn{all three noise} \revd{laws}\revn{, while the common-threshold coupling} \revd{consistently reduces $\Psi_g$}.

\revn{We generate $d=10$ covariates $X=(X_1,\ldots,X_{10})^{\mathrm{\scriptscriptstyle T}}$ with independent components uniformly distributed on $(-1,1)$, and responses}
\[
Y=2\sin(\pi X_1)+X_2^2+X_3+\sigma(X)\varepsilon,
\]
where $\sigma(X)=0.3+0.7\,\ind{X_1>0}+0.5|X_2|$ \revd{and} $\varepsilon$ follows a Gaussian, scaled-$t_3$ or contaminated Gaussian mixture distribution. \revd{Each replication partitions} $n=2500$ observations in proportions $(0.50,0.15,0.15,0.20)$ into training, weight-estimation, calibration and test \revd{splits, used respectively} to fit five regression estimators, \revd{learn} honest Gibbs weights, \revd{calibrate} the final conformal intervals \revd{with those weights fixed, and evaluate test-point performance}.
\begin{table}[!htbp]
\setlength{\tabcolsep}{7pt}
\tbl{\revb{Simulation}~2: split-conformal regression}{%
\begin{tabular}{llccc}
\hline
Noise & Coupling & Coverage & Average length & $\Psi_g$ \\
\hline
Gaussian & Sel & \textbf{0.900 (0.002)} & \textbf{3.446 (0.019)} & 1.028 (0.005) \\
Gaussian & CT & \textbf{0.900 (0.002)} & 3.449 (0.019) & \textbf{1.021 (0.005)} \\
$t_3$ & Sel & 0.903 (0.002) & \textbf{2.910 (0.020)} & 1.062 (0.004) \\
$t_3$ & CT & \textbf{0.902 (0.002)} & \textbf{2.910 (0.020)} & \textbf{1.053 (0.004)} \\
Contaminated & Sel & 0.898 (0.002) & 5.886 (0.052) & 1.103 (0.006) \\
Contaminated & CT & \textbf{0.899 (0.002)} & \textbf{5.883 (0.052)} & \textbf{1.069 (0.005)} \\
\hline
\end{tabular}}
\label{tab:exp2-selector-ct}
\begin{tabnote}
\revn{Entries are means over $100$ replications} \revd{under honest Gibbs weights}\revn{, with standard errors in parentheses}\revd{; abbreviations follow Table~\ref{tab:exp1-fixed-marginal-couplings}}\revn{.}
\end{tabnote}
\end{table}

\revn{To isolate the} \revd{coupling effect, the weighted} \revn{selector and common-threshold coupling} \revd{share} \revn{the same fitted estimators, candidate intervals, Gibbs weights and atomwise marginals. Table~\ref{tab:exp2-selector-ct} reports test-point coverage, average total length and $\Psi_g$}\revd{, averaged first} over test points \revd{and then across replications, where} \revn{$g_m$ is the largest endpoint distance of atom $S_m$ from the median centre of the candidate intervals divided by their median half-length.}

\revd{Two findings stand out in Table~\ref{tab:exp2-selector-ct}. First, across} \revn{all three noise} \revd{laws, both couplings preserve nominal $0.90$ coverage, ranging from $0.898$ to $0.903$, and match in average length to within Monte Carlo error. Second, the common-threshold coupling lowers $\Psi_g$ in every setting, most clearly from $1.103$ to $1.069$ under the contaminated mixture, reducing aggregate extent} \revn{with no change in coverage or expected length.}

\subsection{\revb{Real data analysis: California Housing}}
\label{subsec:exp3-california}

\revd{To evaluate \revb{the weights and the coupling together} on real data, we analyse} the California Housing dataset~\citep{Pace1997SparseSA}, \revd{comprising} $20{,}640$ census block-group observations and eight socioeconomic and geographic covariates. The \revd{response is} median house value, standardized within each split using the training-sample mean and standard deviation.

\revd{Retaining the} regression estimators, four-way \revd{split,} conformal calibration \revd{and metrics of} \revb{Simulation}~2\revd{, Table~\ref{tab:main-exp3-aggregation} summarizes} $100$ random splits\revd{. We} compare uniform and Gibbs weighting under both the weighted selector and \revn{common-threshold coupling}\revd{, alongside} \revn{the argmin rule, for which} \revd{both} \revn{couplings coincide} \revd{under point-mass weights}.
\begin{table}[!htbp]
\setlength{\tabcolsep}{7pt}
\tbl{\revn{California Housing}\revd{: weights} \revb{and couplings}}{%
\begin{tabular}{llccc}
\hline
Weight & Coupling & Coverage & Average length & $\Psi_g$ \\
\hline
Uniform & Sel & \textbf{0.901 (0.001)} & 1.586 (0.005) & 1.219 (0.002) \\
Uniform & CT & \textbf{0.901 (0.001)} & 1.586 (0.005) & 1.132 (0.002) \\
Gibbs & Sel & \textbf{0.901 (0.001)} & 1.417 (0.003) & 1.075 (0.002) \\
Gibbs & CT & \textbf{0.901 (0.001)} & 1.417 (0.003) & \textbf{1.055 (0.002)} \\
Argmin & CT & \textbf{0.901 (0.001)} & \textbf{1.402 (0.004)} & 1.067 (0.002) \\
\hline
\end{tabular}}
\label{tab:main-exp3-aggregation}
\begin{tabnote}
\revn{Entries are means over $100$ random splits, with standard errors in parentheses}\revd{; abbreviations follow Table~\ref{tab:exp1-fixed-marginal-couplings}}\revn{.}
\end{tabnote}
\end{table}

Table~\ref{tab:main-exp3-aggregation} shows the effect of the weights and of the coupling on real data. All five procedures have coverage $0.901$, and data-dependent weights reduce the average length by more than $10\%$ relative to uniform weights, from $1.586$ to $1.417$ for Gibbs and $1.402$ for argmin. The argmin rule gives the shortest intervals on average and Gibbs weighting varies less across splits, with standard error $0.003$ against $0.004$ (Supplementary Table~\ref{tab:exp23-gibbs-argmin}), which is the trade-off described after Proposition~\ref{prop:gibbs-stability}.

At fixed marginals, \revn{the selector and common-threshold coupling} \revd{match in} \revn{coverage and} \revd{average length (Theorem~\ref{thm:exact-linear-characterization-validity}), while common-threshold lowers $\Psi_g$ (Theorem~\ref{thm:universal-submodular-optimality}). Because coupling takes effect only when weight is shared across candidates, the drop} \revb{in $\Psi_g$ is} \revd{larger under uniform weights, from $1.219$ to $1.132$, than under Gibbs, from $1.075$ to $1.055$. Nevertheless, Gibbs with common-threshold achieves the lowest $\Psi_g$ overall, $1.055$ versus $1.067$ for argmin, and heavy interval overlap keeps the empty-set rate negligible at $0.0001$ (Supplementary Table~\ref{tab:main-exp3-aggregation-full})}\revn{.}

\subsection{\revn{Comparison with existing procedures}}
\label{subsec:external-comparisons}

\revn{We now} \revd{benchmark our default RAhW procedure, honest} \revn{Gibbs weights with the common-threshold coupling,} \revd{against external baselines on} \revn{an independent Monte Carlo batch} \revd{of the Simulation~2 and California Housing designs}\revn{. In Table~\ref{tab:external-baselines-main}}\revd{, this procedure} \revn{is labelled Gibbs--CT. The \revd{columns} GR-Majority and GR-Randomized} \revd{implement} \revn{the mergers $\cset_{\rm maj}$ and $\cset^R$ of \citet{10.48550/arxiv.2401.09379}} \revd{using candidates calibrated} \revn{at level $1-\alpha/2$} \revd{to guarantee $1-\alpha$ coverage; their} \revn{merger $\cset^U$} \revd{coincides with equal-weight common-threshold aggregation. Finally, Naive-Min selects} \revn{the shortest} \revd{realized} \revn{candidate interval} \revd{at each test point without} \revn{correction.}

\begin{table}[!htbp]
\revncolor
\setlength{\tabcolsep}{5pt}
\tbl{\revd{Comparison with} \revn{external procedures} \revd{(}\revn{level $0.90$}\revd{)}}{%
\begin{tabular}{llcccc}
\hline
\revd{Metric} & \revd{Setting} & Gibbs--CT & GR-Randomized & GR-Majority & Naive-Min \\
\hline
\multirow{4}{*}{\revd{Coverage}} & Gaussian & \revb{\textbf{0.903 \revd{(0.002)}}} & 0.926 \revd{(0.002)} & 0.964 \revd{(0.001)} & 0.861 \revd{(0.003)} \\
 & $t_3$ & \revb{\textbf{0.902 \revd{(0.002)}}} & 0.933 \revd{(0.002)} & 0.963 \revd{(0.001)} & 0.870 \revd{(0.002)} \\
 & Contaminated & \revb{\textbf{0.903 \revd{(0.002)}}} & 0.946 \revd{(0.002)} & 0.955 \revd{(0.001)} & 0.881 \revd{(0.003)} \\
 & California & \revb{\textbf{0.900 \revd{(0.001)}}} & 0.927 \revd{(0.001)} & 0.960 \revd{(0.001)} & 0.867 \revd{(0.001)} \\
\hline\hline
\multirow{4}{*}{\revd{Average length}} & Gaussian & \revb{\textbf{3.492 \revd{(0.017)}}} & 3.908 \revd{(0.023)} & 4.676 \revd{(0.023)} & 2.951 \revd{(0.016)} \\
 & $t_3$ & \revb{\textbf{2.896 \revd{(0.020)}}} & 3.550 \revd{(0.028)} & 4.301 \revd{(0.028)} & 2.528 \revd{(0.018)} \\
 & Contaminated & \revb{\textbf{6.008 \revd{(0.063)}}} & 10.952 \revd{(0.257)} & 12.215 \revd{(0.260)} & 5.083 \revd{(0.055)} \\
 & California & \revb{\textbf{1.410 \revd{(0.004)}}} & 1.689 \revd{(0.006)} & 2.081 \revd{(0.006)} & 1.198 \revd{(0.004)} \\
\hline
\end{tabular}}
\label{tab:external-baselines-main}
\begin{tabnote}
\revd{Entries are means} \revn{over $100$ replications for the synthetic settings and $50$ splits for California Housing}\revd{, with standard errors in parentheses; method labels are defined in the text, and median lengths appear} \revn{in Supplementary Table~\ref{tab:external-baselines-fitted}.} \revb{In each setting, bold marks the coverage closest to $0.90$ and the smallest average length among procedures with coverage at least $0.90$.}
\end{tabnote}
\end{table}

\revn{Table~\ref{tab:external-baselines-main}} \revd{highlights a clear trade-off between validity and efficiency across} \revn{all four settings. Gibbs--CT} \revd{stays within $0.003$ of} \revn{the nominal} \revd{$0.90$ level, between $0.900$ and $0.903$, while cutting average length by} \revn{$11\%$ to $45\%$} \revd{relative to} \revn{GR-Randomized and $25\%$ to $51\%$} \revd{relative to GR-Majority. Both level-corrected} \revn{mergers are conservative}\revd{, with coverage from $0.926$ to $0.964$, and incur the largest length penalty under heavy-tailed contamination where $1-\alpha/2$ recalibration pushes quantiles deep into the tail}\revn{. Naive-Min is shorter still but undercovers} \revd{systematically}\revn{, with coverage between} \revd{$0.861$ and $0.881$}\revn{.}

\revn{Supplementary Material, Section~\ref{app:exp4-regression-coefficient},} \revd{extends this benchmark from prediction intervals to fixed-parameter inference via} \revn{a} \revb{third simulation} \revd{of} \revn{Student-$t$ intervals} \revd{for a common regression slope across $K=10$ correlated studies. There,} \revn{Gibbs--CT} \revd{maintains} \revn{coverage $0.903$} \revd{with} \revn{mean length $0.193$,} \revd{compared with} \revn{$0.551$ for uniform weights and $0.360$ for GR-Randomized}\revd{;} \revn{when all studies are equally precise,} \revd{naive selection drops} \revn{coverage to $0.862$.}

\medskip\noindent\textbf{\revd{Summary of empirical findings}}\par\nopagebreak\smallskip\noindent
\revn{Taken together,} \revd{the numerical studies confirm the three implications outlined in Section~\ref{subsec:exp-methods}. First,} \revn{honest weighting} \revd{maintains nominal coverage where level-corrected} \revn{mergers are conservative and uncorrected selection undercovers.} \revd{Second, relative to honest validation-based selection via the argmin rule}\revn{, Gibbs weighting does not reduce mean size,} \revd{as argmin is} \revn{about $1\%$} \revd{shorter} \revn{on California Housing and $3\%$} \revd{shorter} \revn{in the slope} \revd{study, yet it consistently lowers variability across splits and replications. Third, coupling design} \revn{matters whenever weight is} \revd{shared across candidates: common-threshold reduces} \revn{$\Psi_g$} \revd{substantially for separated multi-component sets (Simulation~1B) and by up to} \revn{$7\%$} \revd{for} \revn{overlapping intervals} \revd{(}\revb{Simulation~2 and California Housing}\revd{).}

\flushbottom

\section{Discussion}
\label{sec:discussion}

The results separate two choices in aggregating confidence sets at the nominal level. The weights determine the expected size, and the coupling determines the shape of the aggregated set and the probability that it is empty. In practice, we recommend reporting $\cset^{\rm CT}$ together with its realized threshold $U$ when an empty set is acceptable as a sign that the candidates disagree. Every point of the set then has a vote above $U$, and by Proposition~\ref{prop:threshold-profile} the coverage given $U$ is at least $1-\alpha/(1-U)$. When the set must be nonempty, the anchored set $\cset^{\rm CT+}$ of Section~\ref{subsec:nonempty-nested} remains nested and is only slightly larger when the candidates overlap substantially. For the weights, honest Gibbs weights tuned as in Section~\ref{subsec:exp-methods} are preferable when stability to errors in the size estimates matters, and the argmin rule when only the mean size does. Users who cannot accept randomization can report the vote function $v$ itself, or the set $\cset_u$ for a fixed threshold $u$, whose coverage is at least $1-\alpha/(1-u)$ by the same proposition.

Two open questions concern the weights. First, honest weights rely on sample splitting or auxiliary data to satisfy Assumption~\ref{ass:conditional-validity-and-measurable}. It is not known how far this can be relaxed, for instance by cross-fitting, stability arguments or selective inference, without losing finite-sample coverage. Second, our weights depend only on the sizes of the candidate sets and are the same at every point. Weights that depend on covariates, or on how the candidates overlap, remain to be developed. A further question is how set aggregation compares with combining conformity scores or $p$-values when these are available.

Other questions concern shape and settings beyond the real line. Measures of shape depend on the chosen partition and graph, but the optimality of $\cset^{\rm CT}$ does not (Theorem~\ref{thm:universal-submodular-optimality}), and the set is defined pointwise, so it can be computed without listing the atoms. Our numerical studies cover only intervals and unions of intervals on the line. Label sets in classification and multivariate confidence regions, where overlap, emptiness and the boundary of the set behave differently, remain to be examined.

	\section*{Declaration of the use of generative AI and AI-assisted technologies}
	
	During the preparation of this work, the authors used \revn{Claude by Anthropic (Claude Opus and Claude Fable, the latter through Claude Code)}
	and ChatGPT by OpenAI to assist with literature summarization, manuscript
	organization, language editing, and LaTeX drafting. \revn{Claude was also used to draft and to check some of the statements and proofs and to revise the text.} The authors reviewed and
	edited all AI-assisted content and take full responsibility for the content of
	the publication.
	
	\section*{Supplementary material}
	\revn{The supplementary material, included below in Sections~\ref{app:additional-proofs}--\ref{app:exp4-regression-coefficient}, contains the proofs of all theoretical results, further examples of couplings, alternative regularized weighting rules, and additional details and results for the numerical studies.}
	
	\startsupplement
\section*{Contents}

\noindent
Section~\ref{app:additional-proofs}. Additional proofs
\dotfill \pageref{app:additional-proofs}

\noindent
Section~\ref{app:coupling-polytope-examples}. Additional coupling-polytope examples
\dotfill \pageref{app:coupling-polytope-examples}

\noindent
Section~\ref{app:alternative-regularized-designs}. Alternative regularized marginal designs
\dotfill \pageref{app:alternative-regularized-designs}

\noindent
Section~\ref{app:additional-experiments}. \revb{Additional details of the numerical studies}
\dotfill \pageref{app:additional-experiments}

\noindent
Section~\ref{app:exp4-regression-coefficient}. \revb{Simulation 3}: honest aggregation
of confidence intervals for an unknown regression coefficient
\dotfill \pageref{app:exp4-regression-coefficient}

\vspace{1em}

﻿\section{Additional proofs}
\label{app:additional-proofs}

This section collects proofs omitted from the main text and auxiliary facts used
in Section~\ref{sec:universal-submodular-optimality}.

\subsection{Proof of Proposition~\ref{prop:ct-validity}}
\label{app:proof-ct-validity}

\begin{proof}
Conditional independence of the auxiliary randomness and the target, together
with \eqref{eq:vote-preserving-rule}, gives
\[
    \mab P(\theta\in\cset^\dagger\mid\mal H,\cset_{1:K},\theta)
    =\sum_{k=1}^K w_k\ind{\theta\in\cset_k}.
\]
Taking conditional expectation given $\mal H$, applying the tower property, and using $\mal H$-measurability
of $w$ yields
\[
    \mab P(\theta\in\cset^\dagger\mid\mal H)
    =\sum_{k=1}^K w_k\mab P(\theta\in\cset_k\mid\mal H)
    \geq1-\alpha.
\]
\revn{The equality is the identity in \eqref{eq:coverage-identity}, and the
inequality uses \eqref{eq:conditional-validity-honest} and $w\in\Delta_K$.}
Taking expectations proves the unconditional statement. The common-threshold
case follows because \eqref{eq:conditional-inclusion-rule} verifies
\eqref{eq:vote-preserving-rule} and $U$ is independent.
\end{proof}

\subsection{\revn{Proof of Proposition~\ref{prop:threshold-profile}}}
\label{app:proof-threshold-profile}

\begin{proof}
\revn{The vote $v(\theta)=\sum_kw_k\ind{\theta\in\cset_k}$ is a random variable
with values in $[0,1]$. Fix a regular conditional distribution of $v(\theta)$
given $\mal H$, and let $\gamma(u)$ be the conditional probability that it
assigns to $(u,1]$. Then $\gamma$ is nonincreasing because the sets $(u,1]$
decrease in $u$. Since $\int_0^1\ind{v(\theta)>u}\,du=v(\theta)$, Tonelli's
theorem for the conditional distribution and the $\mal H$-measurability of $w$
give
\[
    \int_0^1\gamma(u)\,du
    =\mab E\{v(\theta)\mid\mal H\}
    =\sum_{k=1}^Kw_k\,\mab P(\theta\in\cset_k\mid\mal H)
    \geq1-\alpha .
\]
For the pointwise bound, $1-v(\theta)$ is nonnegative with
$\mab E\{1-v(\theta)\mid\mal H\}\leq\alpha$, so the conditional Markov
inequality gives, for $u\in[0,1)$,
\[
    1-\gamma(u)
    =\mab P\{1-v(\theta)\geq1-u\mid\mal H\}
    \leq\frac{\alpha}{1-u}.
\]
Finally, $U$ is independent of $(\mal H,\cset_{1:K},\theta)$ and
$\cset^{\rm CT}=\cset_U$, so
$\mab P(\theta\in\cset^{\rm CT}\mid\mal H,U)=\gamma(U)$ almost surely, which is
the interpretation of $\gamma(u)$ as the coverage given the realized
threshold.}
\end{proof}

\subsection{Proof of Proposition~\ref{thm:gibbs-oracle-inequality}}
\label{app:proof-gibbs-oracle-inequality}

\begin{proof}
First, conditional Tonelli and \eqref{eq:vote-preserving-rule} give
\begin{align*}
    \mab E\{\lambda(\cset^\dagger)\mid \mal H\}
    &=
    \mab E\left[
        \int_{\mal Y}\mab P(y\in\cset^\dagger\mid\mal H,\cset_{1:K})\,\lambda(dy)
        \,\middle|\, \mal H
    \right] \\
    &=
    \mab E\left[
        \sum_{k=1}^K w_k\lambda(\cset_k)
        \,\middle|\, \mal H
    \right].
\end{align*}
Because $w$ is $\mal H$-measurable,
\[
    \mab E\{\lambda(\cset^\dagger)\mid \mal H\}
    =
    \sum_{k=1}^K w_k
    \mab E\{\lambda(\cset_k)\mid \mal H\}
    =
    \sum_{k=1}^K w_k\ell_k,
\]
which proves \eqref{eq:gibbs-expected-size-identity}.

Next, the Gibbs weights satisfy the variational identity
\begin{equation}
\label{eq:gibbs-variational-identity}
    \sum_{k=1}^K w_k\widehat\ell_k
    +
    \frac{1}{\xi}{\rm KL}(w\|\pi)
    =
    \inf_{q\in\Delta_K}
    \left\{
    \sum_{k=1}^K q_k\widehat\ell_k
    +
    \frac{1}{\xi}{\rm KL}(q\|\pi)
    \right\}.
\end{equation}
Since \({\rm KL}(w\|\pi)\geq0\), it follows that, for every \(q\in\Delta_K\),
\begin{equation}
\label{eq:gibbs-basic-inequality}
    \sum_{k=1}^K w_k\widehat\ell_k
    \leq
    \sum_{k=1}^K q_k\widehat\ell_k
    +
    \frac{1}{\xi}{\rm KL}(q\|\pi).
\end{equation}
On the event \eqref{eq:length-estimation-event}, since both \(w\) and \(q\) lie in
the simplex,
\[
    \sum_{k=1}^K w_k\ell_k
    \leq
    \sum_{k=1}^K w_k\widehat\ell_k+\delta,
\]
and
\[
    \sum_{k=1}^K q_k\widehat\ell_k
    \leq
    \sum_{k=1}^K q_k\ell_k+\delta.
\]
Combining these two inequalities with \eqref{eq:gibbs-basic-inequality} gives, for
every \(q\in\Delta_K\),
\[
    \sum_{k=1}^K w_k\ell_k
    \leq
    \sum_{k=1}^K q_k\ell_k
    +
    \frac{1}{\xi}{\rm KL}(q\|\pi)
    +2\delta .
\]
Taking the infimum over \(q\in\Delta_K\), and using
\eqref{eq:gibbs-expected-size-identity}, proves
\eqref{eq:gibbs-oracle-mixture-bound}.

Finally, choosing \(q=e_k\), the \(k\)-th coordinate vector, yields
\[
    {\rm KL}(e_k\|\pi)=\log\frac{1}{\pi_k}.
\]
Minimizing over \(k\) gives \revn{the bound stated after
\eqref{eq:gibbs-oracle-mixture-bound}}. The uniform-prior
bound \eqref{eq:gibbs-uniform-prior-bound} follows immediately from
\(\pi_k=1/K\).
\end{proof}

\subsection{Proof of Theorem~\ref{thm:gibbs-bounded-pilot}}

\begin{proof}
\revn{Write $\mu_k=\mab E\{\lambda(\cset_k)\mid\mal G\}$, which is the common
conditional mean of $\ell_{k1},\ldots,\ell_{kB}$.}
Conditional on $\mal G$, Hoeffding's inequality gives, for every $k$ and $t>0$,
\[
    \mab P\bigl(|\widehat\ell_k-\mu_k|>t\mid\mal G\bigr)
    \leq 2\exp\left(-\frac{2Bt^2}{L^2}\right).
\]
A union bound over $k=1,\ldots,K$ and the choice
$t=L\sqrt{\log(2K/\eta)/(2B)}$ prove the simultaneous estimation bound.
Conditional independence of the final candidate construction and the pilot batch
given $\mal G$ gives
$\mab E\{\lambda(\cset_k)\mid\mal H\}=\mab E\{\lambda(\cset_k)\mid\mal G\}
=\mu_k$, so $\ell_k=\mu_k$.
Substituting this value of $t$ for $\delta$ in
\eqref{eq:gibbs-uniform-prior-bound} proves the \revn{final statement}.
\end{proof}

\subsection{\revn{Unbounded auxiliary measurements}}
\label{app:gibbs-unbounded-pilot}

\revn{Theorem~\ref{thm:gibbs-bounded-pilot} uses boundedness only to obtain a
deviation bound for the size estimates. The next result replaces it by a
sub-Gaussian or a finite-variance condition.}

\begin{prop}[\revn{Concentration without boundedness}]
\label{prop:gibbs-unbounded-pilot}
\revn{Let $\mal G$, the auxiliary measurements $\ell_{kb}$ and $\mal H$ be as in
Theorem~\ref{thm:gibbs-bounded-pilot}, with the same conditional-independence
and common-mean assumptions but without the requirement that the measurements
lie in $[0,L]$. Write $\mu_k=\mab E\{\lambda(\cset_k)\mid\mal G\}$, so that
$\ell_k=\mu_k$, and fix $\eta\in(0,1)$.
\begin{enumerate}[label={(\roman*)}]
\item Suppose that
$\mab E[\exp\{s(\ell_{kb}-\mu_k)\}\mid\mal G]\leq\exp(s^2\sigma^2/2)$ for all
$s\in\mathbb R$, $k$ and $b$, and let $\widehat\ell_k=B^{-1}\sum_b\ell_{kb}$.
Then, with conditional probability at least $1-\eta$ given $\mal G$,
\[
    \max_{1\leq k\leq K}|\widehat\ell_k-\ell_k|
    \leq\sigma\sqrt{\frac{2\log(2K/\eta)}{B}} .
\]
\item Suppose that $\operatorname{Var}(\ell_{kb}\mid\mal G)\leq\sigma^2$ for all
$k$ and $b$. Let $b_\eta=\lceil8\log(K/\eta)\rceil\leq B$ and
$n_\eta=\lfloor B/b_\eta\rfloor$. For each $k$, divide the first
$n_\eta b_\eta$ measurements into $b_\eta$ blocks of size $n_\eta$ and let
$\widehat\ell_k$ be the median of the $b_\eta$ block means. Then, with
conditional probability at least $1-\eta$ given $\mal G$,
\[
    \max_{1\leq k\leq K}|\widehat\ell_k-\ell_k|
    \leq\frac{2\sigma}{\sqrt{n_\eta}} .
\]
\end{enumerate}
In either case, on the stated event and under a uniform prior, every
vote-preserving aggregate $\cset$ formed with the Gibbs weights satisfies
$\mab E\{\lambda(\cset)\mid\mal H\}\leq\min_k\ell_k+(\log K)/\xi+2\delta$, with
$\delta$ the corresponding right-hand side.}
\end{prop}

\begin{proof}
\revn{As in the proof of Theorem~\ref{thm:gibbs-bounded-pilot}, conditional
independence of the candidate sets and the measurements given $\mal G$ gives
$\ell_k=\mu_k$, and in both cases $\widehat\ell_k$ is $\mal H$-measurable.

(i) By conditional independence, $\widehat\ell_k-\mu_k$ is conditionally
sub-Gaussian with variance proxy $\sigma^2/B$, so the Chernoff bound gives
$\mab P(|\widehat\ell_k-\mu_k|>t\mid\mal G)\leq2\exp\{-Bt^2/(2\sigma^2)\}$.
A union bound over $k$ with $t=\sigma\{2\log(2K/\eta)/B\}^{1/2}$ proves the
claim.

(ii) Fix $k$ and let $Z_1,\ldots,Z_{b_\eta}$ be the block means. Each has
conditional mean $\mu_k$ and conditional variance at most
$\sigma^2/n_\eta$, so Chebyshev's inequality gives
$\mab P(|Z_j-\mu_k|>2\sigma n_\eta^{-1/2}\mid\mal G)\leq1/4$. If the median
of the block means differs from $\mu_k$ by more than $2\sigma n_\eta^{-1/2}$,
then at least $b_\eta/2$ of the blocks do. The blocks are conditionally
independent, so the number $N$ of such blocks is a sum of conditionally
independent indicators with conditional mean at most $b_\eta/4$, and
Hoeffding's inequality gives
\[
    \mab P(N\geq b_\eta/2\mid\mal G)
    \leq\exp\{-2b_\eta(1/4)^2\}
    =\exp(-b_\eta/8)\leq\eta/K .
\]
A union bound over $k$ proves the claim\revb{. See} also
\citet{LugosiMendelson2019}.

The final statement is \eqref{eq:gibbs-uniform-prior-bound} on the event
\eqref{eq:length-estimation-event}.}
\end{proof}

\subsection{\revn{Proof of Proposition~\ref{prop:gibbs-stability}}}
\label{app:proof-gibbs-stability}

\begin{proof}
\revn{Let $d=\widehat\ell'-\widehat\ell$ and, for $t\in[0,1]$, let $w(t)$ be
the Gibbs weights \eqref{eq:gibbs-weights} computed from
$\widehat\ell+td$, so that $w(0)=w$ and $w(1)=w'$. Differentiating
\eqref{eq:gibbs-weights} gives
\[
    \frac{d}{dt}w_k(t)
    =-\xi\,w_k(t)\Bigl\{d_k-\sum_{j=1}^Kw_j(t)d_j\Bigr\}.
\]
Let $D_t$ be a random variable taking the value $d_k$ with probability
$w_k(t)$. Then
\[
    \|w'-w\|_1
    \leq\int_0^1\sum_{k=1}^K\Bigl|\frac{d}{dt}w_k(t)\Bigr|\,dt
    =\xi\int_0^1\mab E|D_t-\mab ED_t|\,dt
    \leq\xi\|d\|_\infty ,
\]
because $\mab E|D_t-\mab ED_t|\leq(\mab ED_t^2)^{1/2}\leq\|d\|_\infty$.
For the votes, fix $y$ and let $A=\{k:y\in\cset_k\}$. Since
$\sum_k(w_k-w'_k)=0$,
\[
    |v(y)-v'(y)|
    =\Bigl|\sum_{k\in A}(w_k-w'_k)\Bigr|
    \leq\tfrac12\|w-w'\|_1
    \leq\tfrac{\xi}{2}\|d\|_\infty .
\]
Finally, $\ind{v(y)>U}\neq\ind{v'(y)>U}$ if and only if $U$ lies between
$v(y)$ and $v'(y)$, an event of probability $|v(y)-v'(y)|$ under
$U\sim{\rm Unif}(0,1)$.}
\end{proof}

\subsection{\revn{Coarse-to-fine embedding of exact-linear aggregators}}
\label{app:proof-refinement-consistency}

\revn{The following proposition, used in
Section~\ref{subsec:exact-linear-theory}, shows that a finer partition does not
remove any aggregate representable on a coarser one.}

\begin{prop}[Coarse-to-fine embedding of exact-linear aggregators]
\label{prop:refinement-consistency}
Let $\{S_m\}_{m=1}^M$ and $\{T_i\}_{i=1}^L$ be two finite measurable partitions of $\mal Y$, both refinements of the pattern cells $\{\cset_\Lambda\}_{\Lambda\subseteq[K]}$. Suppose that $\{S_m\}$ refines $\{T_i\}$. Let $\cset^\dagger = \bigcup_{i:Z_i=1}T_i$ be an exact-linear aggregator based on $\{T_i\}$, where the vector $Z=(Z_1,\ldots,Z_L)$ takes values in $\{0,1\}^L$ and satisfies
\[
    \mab P(Z_i=1\mid \mal H,\cset_{1:K}) = \sum_{k=1}^K w_k\ind{T_i\subseteq \cset_k}.
\]
Then there exists an exact-linear coupling $B=(B_1,\ldots,B_M)\in\{0,1\}^M$ on $\{S_m\}$ such that $\cset(B) = \bigcup_{m:B_m=1}S_m  = \cset^\dagger$ almost surely.
\end{prop}

\begin{proof}
Since \(\{S_m\}_{m=1}^M\) refines \(\{T_i\}_{i=1}^L\), for each
\(m\in[M]\) there is a unique index \(\pi(m)\in[L]\) such that
\(S_m\subseteq T_{\pi(m)}\). Define
\[
    B_m\coloneqq Z_{\pi(m)},
    \qquad m=1,\ldots,M.
\]
Then
\[
    \bigcup_{m:B_m=1}S_m
    =
    \bigcup_{i:Z_i=1}\bigcup_{m\in I_i}S_m
    =
    \bigcup_{i:Z_i=1}T_i
    =
    \cset^\dagger .
\]

It remains to verify the exact-linear marginal condition on the finer partition.
Fix \(m\), and let \(i=\pi(m)\). 
Write
\(r_i:=\mab P(Z_i=1\mid\mal H,\cset_{1:K})\). Since both partitions refine the pattern cells
and \(S_m\subseteq T_i\), the base-set membership pattern is the same on
\(S_m\) and \(T_i\). Therefore
\[
    \ind{S_m\subseteq \cset_k}
    =
    \ind{T_i\subseteq \cset_k},
    \qquad k=1,\ldots,K.
\]
Hence
\[
    p_m
    =
    \sum_{k=1}^K w_k\ind{S_m\subseteq \cset_k}
    =
    \sum_{k=1}^K w_k\ind{T_i\subseteq \cset_k}
    =
    r_i .
\]
By construction,
\[
    \mab P(B_m=1\mid \mal H,\cset_{1:K})
    =
    \mab P(Z_i=1\mid \mal H,\cset_{1:K})
    =
    r_i
    =
    p_m.
\]
Thus \(B\) is exact-linear on the finer partition, and the induced random set is
\(\cset^\dagger\). This proves the claim.
\end{proof}

\subsection{Proof of Theorem~\ref{thm:exact-linear-characterization-validity}\revn{(i)}}
\label{app:proof-exact-linear-characterization}

\begin{proof}
For each \(y\in\mal Y\), let \(m(y)\) be the unique atom index such that
\(y\in S_{m(y)}\). Since the atoms form a partition,
\[
    \ind{y\in \cset(B)}
    =
    B_{m(y)}.
\]
Moreover, because \(\{S_m\}_{m=1}^M\) refines the pattern cells, the membership
pattern of \(y\) in the base sets is constant on \(S_{m(y)}\). Hence
\[
    \sum_{k=1}^K w_k\ind{y\in \cset_k}
    =
    \sum_{k=1}^K w_k\ind{S_{m(y)}\subseteq \cset_k}
    =
    p_{m(y)}.
\]
Therefore
\[
    \mab P(y\in \cset(B)\mid \mal H,\cset_{1:K})
    =
    \mab P(B_{m(y)}=1\mid \mal H,\cset_{1:K}).
\]
It follows that the pointwise rule
\[
    \mab P(y\in \cset(B)\mid \mal H,\cset_{1:K})
    =
    \sum_{k=1}^K w_k\ind{y\in \cset_k},
    \qquad y\in\mal Y,
\]
holds if and only if
\[
    \mab P(B_m=1\mid \mal H,\cset_{1:K})=p_m,
    \qquad m=1,\ldots,M.
\]
This proves the equivalence.

Now assume that \(\cset(B)\) is exact-linear. Since \(B\) is generated using
auxiliary randomness independent of \(\theta\) conditional on
\((\mal H,\cset_{1:K})\), applying the pointwise rule at the random target \(\theta\)
and using the tower property gives
\begin{align*}
    \mab P(\theta\in \cset(B)\mid \mal H)
    &=
    \mab E\left[
        \mab P(\theta\in \cset(B)\mid \mal H,\cset_{1:K},\theta)
        \,\middle|\, \mal H
    \right] \\
    &=
    \mab E\left[
        \sum_{k=1}^K w_k\ind{\theta\in \cset_k}
        \,\middle|\, \mal H
    \right] \\
    &=
    \sum_{k=1}^K w_k \mab P(\theta\in \cset_k\mid \mal H) \\
    &\geq
    \sum_{k=1}^K w_k(1-\alpha)
    =
    1-\alpha,
\end{align*}
where the inequality follows from the conditional validity assumption
\eqref{eq:conditional-validity-honest}. Removing the conditioning on $\mal H$
gives the unconditional validity statement.
\end{proof}

\subsection{Proof of Theorem~\ref{thm:expected-size-invariance}\revn{(ii)}}
\label{app:proof-expected-size-invariance}

\begin{proof}
Since the atoms \(S_1,\ldots,S_M\) are disjoint,
\[
    \lambda(\cset(B))
    =
    \lambda\left(\bigcup_{m:B_m=1}S_m\right)
    =
    \sum_{m=1}^M \lambda(S_m)B_m .
\]
Taking conditional expectation given \((\mal H,\cset_{1:K})\), and using
exact-linearity, gives
\[
    \mab E\{\lambda(\cset(B))\mid \mal H,\cset_{1:K}\}
    =
    \sum_{m=1}^M \lambda(S_m)
    \mab P(B_m=1\mid \mal H,\cset_{1:K})
    =
    \sum_{m=1}^M \lambda(S_m)p_m .
\]
This proves \eqref{eq:expected-size-invariance-atoms}.

It remains to rewrite the right-hand side in terms of the original base sets. By
the definition of \(p_m\),
\begin{align*}
    \sum_{m=1}^M \lambda(S_m)p_m
    &=
    \sum_{m=1}^M \lambda(S_m)
    \sum_{k=1}^K w_k\ind{S_m\subseteq \cset_k}  \\
    &=
    \sum_{k=1}^K w_k
    \sum_{m=1}^M \lambda(S_m)\ind{S_m\subseteq \cset_k}.
\end{align*}
Because the refinement \(\{S_m\}_{m=1}^M\) refines the pattern cells, each base set
\(\cset_k\) is a disjoint union of those atoms \(S_m\) satisfying
\(S_m\subseteq \cset_k\). Hence
\[
    \sum_{m=1}^M \lambda(S_m)\ind{S_m\subseteq \cset_k}
    =
    \lambda(\cset_k),
\]
and \eqref{eq:expected-size-invariance-atoms} follows.
\end{proof}

\subsection{\revn{Coupling polytope and linear-programming reduction}}
\label{app:proof-coupling-polytope-lp}

\begin{prop}[Coupling polytope and linear-programming reduction]
\label{prop:coupling-polytope-lp}
Fix $(\mal H,\cset_{1:K})$ and $p=(p_1,\ldots,p_M)$. Let $\Psi:\{0,1\}^M\to\mathbb R$ be any bounded functional. Optimizing conditional expectation over $p$-feasible couplings is equivalent to the linear program
\[
    \inf_{B:\, \mab E\{B_m\mid \mal H,\cset_{1:K}\}=p_m} \mab E\{\Psi(B)\mid \mal H,\cset_{1:K}\}
    =
    \min_{q\in\mal Q(p)} \sum_{b\in\{0,1\}^M} q_b\Psi(b),
\]
which is \eqref{eq:coupling-lp}.

\end{prop}

\begin{proof}
For any exact-linear coupling \(B\), define
\[
    q_b
    =
    \mab P(B=b\mid \mal H,\cset_{1:K}),
    \qquad b\in\{0,1\}^M.
\]
Then \(q\in\mal Q(p)\), and
\[
    \mab E\{\Psi(B)\mid \mal H,\cset_{1:K}\}
    =
    \sum_{b\in\{0,1\}^M}q_b\Psi(b).
\]

Conversely, given any \(q\in\mal Q(p)\), one may generate \(B\) conditionally on
\((\mal H,\cset_{1:K})\) according to the distribution \(q\). The constraints
defining \(\mal Q(p)\) imply
\[
    \mab P(B_m=1\mid \mal H,\cset_{1:K})
    =
    \sum_{b\in\{0,1\}^M}q_b b_m
    =
    p_m,
    \qquad m=1,\ldots,M.
\]
Thus the resulting \(\cset(B)\) is exact-linear. Hence the two optimization
problems have the same feasible values.

Finally, \(\mal Q(p)\) is a closed and bounded polytope in a finite-dimensional
Euclidean space, hence compact, and the objective
\[
    q\mapsto \sum_{b\in\{0,1\}^M} q_b\Psi(b)
\]
is linear. Therefore the infimum over \(\mal Q(p)\) is attained and equals the
displayed minimum.
\end{proof}

\subsection{Proof of Proposition~\ref{prop:empty-set-extremality}}
\label{app:proof-empty-set-extremality}

\begin{proof}
Condition throughout on $(\mal H,\cset_{1:K})$, so the atomwise marginals
$p_1,\ldots,p_M$ are fixed. For any $p$-feasible coupling $B$,
\[
    \{\cset(B)=\emptyset\}
    =
    \bigcap_{m=1}^M\{B_m=0\}.
\]
For every $m$,
\[
    \mab P\{\cset(B)=\emptyset\mid\mal H,\cset_{1:K}\}
    \leq
    \mab P(B_m=0\mid\mal H,\cset_{1:K})
    =1-p_m.
\]
Taking the minimum over $m$ gives the upper bound
$1-\max_m p_m$.

For the lower bound, the union bound gives
\begin{align*}
    \mab P\{\cset(B)\neq\emptyset\mid\mal H,\cset_{1:K}\}
    &=
    \mab P\left(\bigcup_{m=1}^M\{B_m=1\}\,\middle|\,\mal H,\cset_{1:K}\right)\\
    &\leq
    \min\left\{1,\sum_{m=1}^M p_m\right\}.
\end{align*}
Taking complements yields
\[
    \mab P\{\cset(B)=\emptyset\mid\mal H,\cset_{1:K}\}
    \geq
    \max\left\{0,1-\sum_{m=1}^M p_m\right\}.
\]

Under the common-threshold coupling,
$B_m^{\rm CT}=\ind{U<p_m}$ with $U\sim{\rm Unif}(0,1)$, so
\[
    \cset(B^{\rm CT})=\emptyset
    \quad\Longleftrightarrow\quad
    U\geq\max_m p_m.
\]
Hence
\[
    \mab P\{\cset(B^{\rm CT})=\emptyset\mid\mal H,\cset_{1:K}\}
    =1-\max_m p_m,
\]
showing that the upper bound is sharp and is attained by common threshold.

It remains to show sharpness of the lower bound. Set $s_0=0$ and
$s_m=\sum_{j=1}^m p_j$. Let $U\sim{\rm Unif}(0,1)$ independently of all other
randomness. For each $m$, let $A_m$ be the image modulo one of the interval
$[s_{m-1},s_m)$ on the unit circle, and define
\[
    B_m^{\rm wrap}=\ind{U\in A_m}.
\]
Because $p_m\in[0,1]$, the arc $A_m$ has Lebesgue measure $p_m$, so
\[
    \mab P(B_m^{\rm wrap}=1\mid\mal H,\cset_{1:K})=p_m.
\]
Thus $B^{\rm wrap}$ is $p$-feasible. Moreover,
$\bigcup_{m=1}^M A_m$ is the image modulo one of the interval
$[0,\sum_m p_m)$, whose Lebesgue measure is
$\min\{1,\sum_m p_m\}$. Therefore
\[
    \mab P\{\cset(B^{\rm wrap})=\emptyset\mid\mal H,\cset_{1:K}\}
    =
    1-\min\left\{1,\sum_{m=1}^M p_m\right\}
    =
    \max\left\{0,1-\sum_{m=1}^M p_m\right\}.
\]
This proves sharpness of the lower bound.

Finally, by the definition of the atomwise marginals,
\begin{align*}
    \sum_{m=1}^M p_m
    &=
    \sum_{m=1}^M\sum_{k=1}^K
    w_k\ind{S_m\subseteq\cset_k}\\
    &=
    \sum_{k=1}^K w_k
    \#\{m:S_m\subseteq\cset_k\}.
\end{align*}
Hence if every candidate set with positive weight is nonempty, each corresponding
count is at least one and $\sum_m p_m\geq\sum_{k:w_k>0}w_k=1$, so the sharp
lower bound equals zero.
\end{proof}

\subsection{Proof of Theorem~\ref{thm:universal-submodular-optimality}}
\label{app:proof-universal-submodular-optimality}

\begin{proof}
Let \(f_\Psi\) denote the Lov{\'a}sz extension of \(\Psi\). A classical
characterization due to \citet{lovasz1983submodular} states that
\(\Psi\) is submodular if and only if its Lov{\'a}sz extension \(f_\Psi\) is convex.
Moreover, \(f_\Psi(b)=\Psi(b)\) for every \(b\in\{0,1\}^M\). Therefore, for any
exact-linear coupling \(B\),
\[
    \mab E\{\Psi(B)\mid \mal H,\cset_{1:K}\}
    =
    \mab E\{f_\Psi(B)\mid \mal H,\cset_{1:K}\}
    \geq
    f_\Psi\left(
        \mab E\{B\mid \mal H,\cset_{1:K}\}
    \right),
\]
where the inequality follows from Jensen's inequality. Since \(B\) is
exact-linear,
\[
    \mab E\{B\mid \mal H,\cset_{1:K}\}=p.
\]
This proves \eqref{eq:submodular-lower-bound}.

It remains to show that the common-threshold coupling attains this lower bound.
Under the ordering \(p_{\sigma(1)}\geq\cdots\geq p_{\sigma(M)}\), the vector
\(B^{\rm CT}\) takes the value \(\mathbf 1_{A_j}\) when
\[
    p_{\sigma(j+1)}\leq U<p_{\sigma(j)},
    \qquad j=1,\ldots,M,
\]
and takes the value \(\mathbf 0\) when \(U\geq p_{\sigma(1)}\). Since
\(\Psi(\mathbf 0)=0\), we get
\[
    \mab E\{\Psi(B^{\rm CT})\mid \mal H,\cset_{1:K}\}
    =
    \sum_{j=1}^M
    \bigl(p_{\sigma(j)}-p_{\sigma(j+1)}\bigr)
    \Psi(\mathbf 1_{A_j})
    =
    f_\Psi(p).
\]
This proves \revn{the equality in \eqref{eq:submodular-lower-bound}}.

\revn{For the converse, all probabilities are conditional on
$(\mal H,\cset_{1:K})$. For $i\neq m$ the function
$\Psi_{im}(b)=|b_i-b_m|$ is the cut function of a single edge, hence
normalized and submodular by Proposition~\ref{prop:graph-tv-submodular}, and
$f_{\Psi_{im}}(p)=|p_i-p_m|$. A coupling that attains
\eqref{eq:submodular-lower-bound} for every normalized submodular loss
therefore satisfies $\mab P(B_i\neq B_m)=|p_i-p_m|$ for all pairs. Suppose
that this holds, and fix a pair with $p_i\geq p_m$. Then
\begin{align*}
    \mab P(B_i=1,B_m=0)+\mab P(B_i=0,B_m=1)&=p_i-p_m\\
    &=\mab P(B_i=1,B_m=0)-\mab P(B_i=0,B_m=1),
\end{align*}
so $\mab P(B_i=0,B_m=1)=0$, that is, $B_m\leq B_i$ almost surely. Applying
this to all pairs gives
$B_{\sigma(1)}\geq B_{\sigma(2)}\geq\cdots\geq B_{\sigma(M)}$ almost surely,
so $B$ takes values in $\{\mathbf 0,\mathbf 1_{A_1},\ldots,\mathbf 1_{A_M}\}$,
and
\begin{align*}
    \mab P(B=\mathbf 1_{A_j})
    &=\mab P(B_{\sigma(j)}=1,\,B_{\sigma(j+1)}=0)\\
    &=p_{\sigma(j)}-p_{\sigma(j+1)}\qquad (j=1,\ldots,M),
\end{align*}
with $B_{\sigma(M+1)}\coloneqq0$, where the second equality uses
$B_{\sigma(j+1)}\leq B_{\sigma(j)}$. These are the probabilities with which
$B^{\rm CT}$ takes the same values, so the two laws coincide. When several
marginals are tied the ordering $\sigma$ is not unique, but the argument shows
that tied coordinates are almost surely equal, and the chain sets $A_j$ that
depend on the choice of $\sigma$ have probability zero.}
\end{proof}

\subsection{\revn{Proofs for Section~\ref{subsec:nonempty-nested}}}
\label{app:proofs-nonempty-nested}

\begin{proof}[\revn{of Proposition~\ref{prop:price-of-nonemptiness}}]
\revn{All probabilities are conditional on $(\mal H,\cset_{1:K})$. Since
$p_{m^\star}\geq p_m$,
\begin{align*}
    &\mab P(B_m\neq B_{m^\star})-|p_m-p_{m^\star}|\\
    &\qquad=\mab P(B_m\neq B_{m^\star})
      -\{\mab P(B_{m^\star}=1,B_m=0)-\mab P(B_{m^\star}=0,B_m=1)\}\\
    &\qquad=2\,\mab P(B_{m^\star}=0,B_m=1).
\end{align*}
On the other hand, the aggregate is nonempty if and only if $B_{m^\star}=1$
or $B_{m^\star}=0$ and $B_m=1$ for some $m\neq m^\star$, so the union bound
gives
\[
    1-\pi_\emptyset(B)
    \leq p_{m^\star}+\sum_{m\neq m^\star}\mab P(B_{m^\star}=0,B_m=1).
\]
Since \revb{$\pi_\emptyset(B^{\rm CT})=1-p_{m^\star}$ by \eqref{eq:ct-empty-probability}}, combining the two displays proves
\eqref{eq:price-of-nonemptiness}. If $\max_mp_m<1$ and
$\pi_\emptyset(B)<\revb{\pi_\emptyset(B^{\rm CT})}$, the right side of
\eqref{eq:price-of-nonemptiness} is positive, so
$\mab P(B_m\neq B_{m^\star})>|p_m-p_{m^\star}|$ for some $m$, and $B$ does not
attain \eqref{eq:submodular-lower-bound} for the normalized submodular loss
$\Psi(b)=|b_m-b_{m^\star}|$.}
\end{proof}

\begin{proof}[\revn{of Proposition~\ref{prop:anchored-ct}}]
\revn{The vote $v$ takes at most $2^K$ values, so its maximum $v_{\max}$ is
attained and $T$ is a nonempty finite union of pattern cells.

(i) Nonemptiness and the inclusion are immediate from
\eqref{eq:anchored-ct}. The inclusion gives
$\mab P(\theta\in\cset^{\rm CT+}\mid\mal H)\geq
\mab P(\theta\in\cset^{\rm CT}\mid\mal H)$, and the last inequality is
Proposition~\ref{prop:ct-validity}.

(ii) If $U<v_{\max}$ then $T\subseteq\cset^{\rm CT}$ and
$\cset^{\rm CT+}=\cset^{\rm CT}$\revb{. If} $U\geq v_{\max}$ then
$\cset^{\rm CT}=\emptyset$ and $\cset^{\rm CT+}=T$. Hence
$\lambda(\cset^{\rm CT+})=\lambda(\cset^{\rm CT})+\lambda(T)\ind{U\geq v_{\max}}$,
and taking conditional expectations given $(\mal H,\cset_{1:K})$ gives the
equality, since
$\mab E\{\lambda(\cset^{\rm CT})\mid\mal H,\cset_{1:K}\}
=\int v\,d\lambda=\sum_kw_k\lambda(\cset_k)$. Because $v\geq v_{\max}$ on
$T$, we also have $\sum_kw_k\lambda(\cset_k)=\int v\,d\lambda\geq
v_{\max}\lambda(T)$, whence
\[
    \sum_{k=1}^Kw_k\lambda(\cset_k)+(1-v_{\max})\lambda(T)
    \leq\Bigl(1+\frac{1-v_{\max}}{v_{\max}}\Bigr)\sum_{k=1}^Kw_k\lambda(\cset_k)
    =\frac{1}{v_{\max}}\sum_{k=1}^Kw_k\lambda(\cset_k).
\]

(iii) On a refinement $\{S_m\}_{m=1}^M$, the atoms contained in $T$ are those
with $p_m=\max_jp_j$. The inclusion indicator of $S_m$ in $\cset^{\rm CT+}$
is therefore $\ind{U<p_m}$ if $p_m<\max_jp_j$ and one otherwise, which equals
$\ind{U<\tilde p_m}$ almost surely. This is the common-threshold coupling
\eqref{eq:ct-atomwise-coupling} with marginals $\tilde p$, and
Theorem~\ref{thm:universal-submodular-optimality} applied to $\tilde p$ gives
the optimality statement.}
\end{proof}

\subsection{\revn{Empty-set-constrained coupling design}}
\label{app:empty-constrained-computation}

\revn{For a coupling law $q\in\mathcal Q(p)$, the coordinate $q_{\mathbf 0}$
is the conditional probability that no atom is included. Given a tolerance
$\varepsilon\in[0,1]$, let
$\mathcal Q_\varepsilon(p)=\{q\in\mathcal Q(p):q_{\mathbf 0}\leq\varepsilon\}$
and consider the constrained design problem
\begin{equation}
\label{eq:empty-constrained-lp}
    \min_{q\in\mathcal Q_\varepsilon(p)}
    \sum_{b\in\{0,1\}^M}q_b\Psi(b).
\end{equation}
By Proposition~\ref{prop:empty-set-extremality}, $\mathcal Q_\varepsilon(p)$ is
nonempty if and only if $\varepsilon\geq q_{\min}(p)$. This subsection
collects two facts about \eqref{eq:empty-constrained-lp}.}

\paragraph{\revn{Interpolation.}}
\revn{Let $q^{\rm CT}$ and $q^{\rm wrap}$ denote the common-threshold and ordered
wrapped-interval coupling laws. For any $\rho\in[0,1]$, the mixture
$q^{(\rho)}=\rho q^{\rm CT}+(1-\rho)q^{\rm wrap}$ is $p$-feasible by convexity
of $\mathcal Q(p)$ and has empty-set probability
\[
    q^{(\rho)}_{\mathbf 0}
    =\rho\,q_{\max}(p)+(1-\rho)\,q_{\min}(p).
\]
Varying $\rho$ spans the interval between the sharp bounds of
Proposition~\ref{prop:empty-set-extremality}, so every empty-set probability in
$[q_{\min}(p),q_{\max}(p)]$ is attainable. For any loss $\Psi$ the expected
loss of the mixture is the same convex combination of the two expected losses.
The mixture is a feasible point of \eqref{eq:empty-constrained-lp} with
$\varepsilon=q^{(\rho)}_{\mathbf 0}$, but it need not be a minimizer.}

\paragraph{\revn{Computation for submodular losses.}}
\revn{The dual of \eqref{eq:empty-constrained-lp} has variables
$\mu_0\in\mathbb R$, $\mu\in\mathbb R^M$ and $\nu\geq0$, and reads
\begin{align*}
    \max\quad & \mu_0+\sum_{m=1}^Mp_m\mu_m-\varepsilon\nu\\
    \text{subject to}\quad &
    \mu_0+\sum_{m=1}^M\mu_mb_m\leq\Psi(b)\ \ (b\neq\mathbf 0),
    \qquad \mu_0-\nu\leq\Psi(\mathbf 0).
\end{align*}
It has $M+2$ variables and $2^M$ constraints. Given a candidate
$(\mu_0,\mu,\nu)$, the constraint for $b=\mathbf 0$ is checked directly, and
the remaining constraints hold if and only if
\[
    \min_{b\neq\mathbf 0}\Bigl\{\Psi(b)-\sum_{m=1}^M\mu_mb_m\Bigr\}\geq\mu_0 .
\]
When $\Psi$ is submodular, so is $b\mapsto\Psi(b)-\sum_m\mu_mb_m$, and its
minimum over nonempty configurations is the smallest of the $M$ minima over
the sublattices $\{b:b_m=1\}$, $m=1,\ldots,M$. Each is an unconstrained
submodular minimization on $M-1$ coordinates, which can be carried out in
strongly polynomial time with a value oracle for $\Psi$
\citep{Schrijver2000}. The dual therefore has a polynomial-time separation
oracle, and by the equivalence of separation and optimization
\citep{GrotschelLovaszSchrijver1981} the program
\eqref{eq:empty-constrained-lp} can be solved in time polynomial in $M$ and in
the encoding length of $p$, $\varepsilon$ and the values of $\Psi$, with an
optimal coupling supported on at most $M+2$ configurations. In practice the
same oracle drives column generation: the restricted program is initialized
with the configurations in the supports of $q^{\rm CT}$ and $q^{\rm wrap}$,
at most $2M+2$ in number, which contain a feasible point whenever
$\varepsilon\geq q_{\min}(p)$ by the interpolation above, and configurations
returned by the oracle are added until none violates the dual constraints.
Without the empty-set constraint the same argument applies with $\nu=0$, but
is not needed, since Theorem~\ref{thm:universal-submodular-optimality} gives
the solution in closed form. We have not implemented this procedure, and for
losses that are not submodular the pricing problem can be intractable.}

\subsection{\revb{Graph roughness and robust-envelope loss}}
\label{app:proof-graph-roughness-optimality}
\label{app:proof-robust-envelope-optimality}

\revb{The following corollary of Theorem~\ref{thm:universal-submodular-optimality} gives the lower bounds on the expectations of the graph total variation ${\rm TV}_G$ and of the robust-envelope loss $\Psi_g$ defined in Remark~\ref{rmk:shape-losses} of the main text.}

\begin{cor}[\revb{Graph roughness and robust-envelope loss}]
\label{cor:graph-roughness}
\label{cor:robust-envelope-loss}
\revb{For every $p$-feasible coupling $B$, every graph $G$ on the atoms with nonnegative edge weights and all $g_1,\ldots,g_M\geq0$,
\begin{align}
    \mab E\{{\rm TV}_G(B)\mid\mal H,\cset_{1:K}\}
    &\geq
    \sum_{(i,m)\in E}a_{im}|p_i-p_m|,
    \label{eq:graph-roughness-bound}\\
    \mab E\{\Psi_g(B)\mid\mal H,\cset_{1:K}\}
    &\geq
    \sum_{j=1}^M
    \bigl(p_{\sigma(j)}-p_{\sigma(j+1)}\bigr)
    \max_{i\leq j}g_{\sigma(i)},
    \label{eq:robust-envelope-ct-value}
\end{align}
where $p_{\sigma(1)}\geq\cdots\geq p_{\sigma(M)}$ and $p_{\sigma(M+1)}=0$. The common-threshold coupling attains equality in both. No alignment between the ordering $\sigma$ and the severity ranking is required.}
\end{cor}

\begin{proof}
By Proposition~\ref{prop:graph-tv-submodular},
\({\rm TV}_G\) is a normalized submodular function on \(\{0,1\}^M\). Applying
Theorem~\ref{thm:universal-submodular-optimality} with
\(\Psi={\rm TV}_G\) gives the optimality of the common-threshold coupling.

It remains only to identify the value of the optimum. Under the common-threshold
coupling,
\[
    B_i^{\rm CT}\neq B_m^{\rm CT}
    \quad\Longleftrightarrow\quad
    U\in
    \bigl(\min\{p_i,p_m\},\max\{p_i,p_m\}\bigr).
\]
Therefore
\[
    \mab P(B_i^{\rm CT}\neq B_m^{\rm CT}\mid \mal H,\cset_{1:K})
    =
    |p_i-p_m|.
\]
By linearity of expectation,
\[
    \mab E\{{\rm TV}_G(B^{\rm CT})\mid \mal H,\cset_{1:K}\}
    =
    \sum_{(i,m)\in E}a_{im}|p_i-p_m|.
\]
This proves \revn{that the common-threshold coupling attains equality in
\eqref{eq:graph-roughness-bound}}.

\revb{For the robust-envelope loss,} by Proposition~\ref{prop:robust-envelope-submodular}, \(\Psi_g\) is a
normalized submodular function on \(\{0,1\}^M\). Applying
Theorem~\ref{thm:universal-submodular-optimality} with \(\Psi=\Psi_g\) gives
\[
    \mab E\{\Psi_g(B)\mid \mal H,\cset_{1:K}\}
    \geq
    \mab E\{\Psi_g(B^{\rm CT})\mid \mal H,\cset_{1:K}\}
\]
for every exact-linear coupling \(B\) with marginals \(p\). This proves the
optimality statement.

It remains to identify the value under the common-threshold coupling. Let
\(\sigma\) be a permutation such that
\[
    p_{\sigma(1)}\geq \cdots \geq p_{\sigma(M)},
    \qquad
    p_{\sigma(M+1)}=0,
\]
and define
\[
    A_j=\{\sigma(1),\ldots,\sigma(j)\},
    \qquad j=1,\ldots,M.
\]
Under the common-threshold coupling,
\[
    B^{\rm CT}=\mathbf 1_{A_j}
    \quad\text{with probability}\quad
    p_{\sigma(j)}-p_{\sigma(j+1)} .
\]
On this event,
\[
    \Psi_g(B^{\rm CT})
    =
    \max_{\ell\leq j}g_{\sigma(\ell)}.
\]
Therefore
\[
    \mab E\{\Psi_g(B^{\rm CT})\mid \mal H,\cset_{1:K}\}
    =
    \sum_{j=1}^M
    \bigl(p_{\sigma(j)}-p_{\sigma(j+1)}\bigr)
    \max_{\ell\leq j}g_{\sigma(\ell)}.
\]
This \revn{identifies the right side of \eqref{eq:robust-envelope-ct-value} as the
value attained by the common-threshold coupling}.
\end{proof}

\subsection{Auxiliary facts for Section~\ref{sec:universal-submodular-optimality}}
\label{app:auxiliary-submodular-facts}

Throughout this subsection, for \(b\in\{0,1\}^M\), write
\[
    A_b=\{m\in[M]: b_m=1\}.
\]

\begin{prop}[Submodularity of graph total variation]
\label{prop:graph-tv-submodular}
Let \(G=([M],E)\) be an undirected graph with nonnegative edge weights
\(\{a_{ij}:(i,j)\in E\}\). Define
\[
    {\rm TV}_G(b)
    =
    \sum_{(i,j)\in E} a_{ij}|b_i-b_j|,
    \qquad b\in\{0,1\}^M.
\]
Then \({\rm TV}_G\) is a submodular set function on \(\{0,1\}^M\). Equivalently,
for all \(b,b'\in\{0,1\}^M\),
\[
    {\rm TV}_G(b)+{\rm TV}_G(b')
    \geq
    {\rm TV}_G(b\vee b')+{\rm TV}_G(b\wedge b'),
\]
where the maximum and minimum are taken coordinatewise.
\end{prop}

\begin{proof}
For \(A\subseteq[M]\), write
\[
    \delta_G(A)
    =
    \sum_{(i,j)\in E}a_{ij}\ind{i\in A,\ j\notin A
    \text{ or } j\in A,\ i\notin A}.
\]
Then \({\rm TV}_G(b)=\delta_G(A_b)\). It is therefore enough to show that the
weighted cut function \(\delta_G\) is submodular.

Fix two subsets \(A,A'\subseteq[M]\). Decompose \([M]\) into four disjoint parts:
\[
    I=A\cap A',
    \qquad
    P=A\setminus A',
    \qquad
    Q=A'\setminus A,
    \qquad
    O=[M]\setminus(A\cup A').
\]
An edgewise check gives
\[
    \delta_G(A)+\delta_G(A')
    -
    \delta_G(A\cup A')
    -
    \delta_G(A\cap A')
    =
    2\sum_{\substack{(i,j)\in E:\\ i\in P,\ j\in Q}}
    a_{ij},
\]
where the sum is interpreted symmetrically over unordered edges. Since all
weights \(a_{ij}\) are nonnegative, the right-hand side is nonnegative. Hence
\[
    \delta_G(A)+\delta_G(A')
    \geq
    \delta_G(A\cup A')+\delta_G(A\cap A'),
\]
which proves submodularity.
\end{proof}

\begin{prop}[Submodularity of robust-envelope losses]
\label{prop:robust-envelope-submodular}
Let \(g_1,\ldots,g_M\geq0\), and define
\[
    \Psi_g(b)
    =
    \max_{m:b_m=1} g_m,
    \qquad b\in\{0,1\}^M,
\]
with the convention \(\Psi_g(\mathbf 0)=0\). Then \(\Psi_g\) is submodular.
\end{prop}

\begin{proof}
For \(A\subseteq[M]\), write
\[
    \Psi_g(A)=\max_{m\in A}g_m,
    \qquad \Psi_g(\varnothing)=0.
\]
For any \(A,A'\subseteq[M]\),
\[
    \Psi_g(A\cup A')
    =
    \max\{\Psi_g(A),\Psi_g(A')\},
\]
while
\[
    \Psi_g(A\cap A')
    \leq
    \min\{\Psi_g(A),\Psi_g(A')\}.
\]
Therefore
\begin{align*}
    \Psi_g(A\cup A')+\Psi_g(A\cap A')
    &\leq
    \max\{\Psi_g(A),\Psi_g(A')\}
    +
    \min\{\Psi_g(A),\Psi_g(A')\}\\
    &=
    \Psi_g(A)+\Psi_g(A').
\end{align*}
This is exactly the submodularity inequality.
\end{proof}

\begin{prop}[Boundary changes and \revn{components} on a line]
\label{prop:boundary-components-identity}
Let \(b=(b_1,\ldots,b_M)\in\{0,1\}^M\). Define the number of internal boundary
changes by
\[
    N_{\rm bd}(b)
    =
    \sum_{m=1}^{M-1}\ind{b_m\neq b_{m+1}},
\]
and define the number of connected components of included atoms by
\[
    N_{\rm cc}(b)
    =
    \sum_{m=1}^M \ind{b_{m-1}=0,\ b_m=1},
    \qquad b_0=0.
\]
Then
\[
    N_{\rm cc}(b)
    =
    \frac{1}{2}\{b_1+b_M+N_{\rm bd}(b)\}.
\]
Consequently, for any coupling of \(B\), if the marginal probabilities of
\(B_1\) and \(B_M\) are fixed, minimizing
\(\mab E\{N_{\rm bd}(B)\}\) is equivalent to minimizing
\(\mab E\{N_{\rm cc}(B)\}\).
\end{prop}

\begin{proof}
Introduce two virtual endpoints
\[
    b_0=b_{M+1}=0,
\]
and define the total number of boundary changes, including the two outer
boundaries, by
\[
    \widetilde N_{\rm bd}(b)
    =
    \sum_{m=0}^{M}\ind{b_m\neq b_{m+1}}.
\]
Each connected component of included atoms is a maximal consecutive block of ones.
Such a block has exactly two boundary changes in the extended sequence
\[
    b_0,b_1,\ldots,b_M,b_{M+1}:
\]
one change from \(0\) to \(1\) when the block starts, and one change from \(1\) to
\(0\) when the block ends. Therefore
\[
    \widetilde N_{\rm bd}(b)=2N_{\rm cc}(b).
\]
On the other hand, \(\widetilde N_{\rm bd}(b)\) differs from the internal boundary
count \(N_{\rm bd}(b)\) only by the two outer boundary terms:
\[
    \widetilde N_{\rm bd}(b)
    =
    \ind{b_0\neq b_1}
    +
    \sum_{m=1}^{M-1}\ind{b_m\neq b_{m+1}}
    +
    \ind{b_M\neq b_{M+1}}.
\]
Since \(b_0=b_{M+1}=0\), this becomes
\[
    \widetilde N_{\rm bd}(b)=b_1+N_{\rm bd}(b)+b_M.
\]
Combining this identity with \(\widetilde N_{\rm bd}(b)=2N_{\rm cc}(b)\) gives
\[
    2N_{\rm cc}(b)=b_1+b_M+N_{\rm bd}(b),
\]
as claimed. Taking expectations gives the final statement.
\end{proof}


\section{Additional coupling-polytope examples}
\label{app:coupling-polytope-examples}

This section gives several examples of coupling-design problems over the
coupling polytope. Throughout this section, we condition on
\((\mal H,\cset_{1:K})\), and hence regard the atomwise marginal probabilities
\(p_1,\ldots,p_M\) as fixed. Let
\[
    \mal Q(p)
    =
    \left\{
    q\in\mab R_+^{2^M}:
    \sum_{b\in\{0,1\}^M}q_b=1,\quad
    \sum_{b\in\{0,1\}^M}q_b b_m=p_m,\ m=1,\ldots,M
    \right\}
\]
be the coupling polytope from
Section~\ref{sec:marginal-invariance-coupling-polytope}. Let
\(a_m=\lambda(S_m)\), and write
\[
    L(b)=\sum_{m=1}^M a_m b_m,
    \qquad
    \mu=\sum_{m=1}^M a_m p_m .
\]
Here \(L(b)\) is the realized size of the aggregated set when the inclusion
vector is \(b\), and \(\mu\) is its coupling-invariant conditional expectation.

\subsection{Relation to existing random-threshold mergers}
\label{app:random-threshold-comparison}

Table~\ref{tab:random-threshold-comparison} distinguishes the constructions of
\citet{10.48550/arxiv.2401.09379} from the honest adaptive rule studied in this
paper. In particular, our equal-weight common-threshold rule is their $C^U$,
not a new merger. The extension considered here uses pilot-measurable adaptive
weights and analyses the joint coupling after the induced pointwise marginals
have been fixed.

\begin{table}[htbp]
\centering
\small
\caption{Random-threshold constructions and their generic coverage guarantees.
The guarantee for the final row also requires conditional validity relative to
the information used to choose the weights.}
\label{tab:random-threshold-comparison}
\begin{adjustbox}{max width=\textwidth}
\begin{tabular}{lll}
\hline
Construction & Inclusion rule & Generic coverage \\
\hline
Gasparin--Ramdas $C^U$ & $K^{-1}\sum_k\ind{y\in\cset_k}>U$ & $1-\alpha$ \\
Gasparin--Ramdas $C^R$ & $K^{-1}\sum_k\ind{y\in\cset_k}>1/2+U/2$ & $1-2\alpha$ \\
Gasparin--Ramdas $C^W$ & $\sum_k w_k\ind{y\in\cset_k}>1/2+U/2$ & $1-2\alpha$ \\
Honest adaptive common threshold & $\sum_k w_k\ind{y\in\cset_k}>U$ & $1-\alpha$ \\
\hline
\end{tabular}
\end{adjustbox}
\end{table}

\begin{prop}[Variance-minimizing couplings as a linear program]
\label{prop:variance-minimizing-coupling-lp}
Among all exact-linear couplings with atomwise marginals \(p_1,\ldots,p_M\), the
minimum conditional variance of the realized size is
\[
    V_{\min}(p,a)
    =
    \min_{q\in\mal Q(p)}
    \sum_{b\in\{0,1\}^M}
    q_b\{L(b)-\mu\}^2 .
\]
Equivalently,
\[
    V_{\min}(p,a)
    =
    \min_{q\in\mal Q(p)}
    \sum_{b\in\{0,1\}^M}
    q_b
    \left(
    \sum_{m=1}^M a_m(b_m-p_m)
    \right)^2 .
\]
Thus variance minimization is a linear program over the same coupling polytope.
\end{prop}

\begin{proof}
For any exact-linear coupling \(B\),
\[
    \lambda\{\cset(B)\}
    =
    \sum_{m=1}^M a_m B_m
    =
    L(B).
\]
By exact-linearity,
\[
    \mab E\{\lambda(\cset(B))\mid \mal H,\cset_{1:K}\}
    =
    \sum_{m=1}^M a_m p_m
    =
    \mu .
\]
If \(q_b=\mab P(B=b\mid \mal H,\cset_{1:K})\), then
\[
    \operatorname{Var}\{\lambda(\cset(B))\mid \mal H,\cset_{1:K}\}
    =
    \sum_{b\in\{0,1\}^M}q_b\{L(b)-\mu\}^2 .
\]
Conversely, every \(q\in\mal Q(p)\) defines an exact-linear conditional law for
\(B\). Minimizing over exact-linear couplings is therefore exactly the displayed
linear program.
\end{proof}

\begin{prop}[Bounds and an equal-atom formula]
\label{prop:min-variance-bounds}
Let
\[
    V_{\min}(p,a)
    =
    \inf
    \operatorname{Var}\{\lambda(\cset(B))\mid \mal H,\cset_{1:K}\},
\]
where the infimum is over all exact-linear couplings with atomwise marginals
\(p_1,\ldots,p_M\).

\begin{enumerate}
    \item Let
    \[
        \mal A
        =
        \left\{
        \sum_{m=1}^M a_m b_m:
        b\in\{0,1\}^M
        \right\}
    \]
    be the set of possible realized sizes. Define
    \[
        s_-=\max\{s\in\mal A:s\leq\mu\},
        \qquad
        s_+=\min\{s\in\mal A:s\geq\mu\},
    \]
    with \(s_-=s_+=\mu\) if \(\mu\in\mal A\). Then
    \[
        V_{\min}(p,a)
        \geq
        (\mu-s_-)(s_+-\mu).
    \]

    \item The independent atomwise coupling gives the upper bound
    \[
        V_{\min}(p,a)
        \leq
        \sum_{m=1}^M a_m^2p_m(1-p_m).
    \]

    \item If all atoms have the same size, \(a_m=a>0\), and
    \[
        \bar\mu=\sum_{m=1}^M p_m,
        \qquad
        r=\lfloor \bar\mu\rfloor,
        \qquad
        \gamma=\bar\mu-r\in[0,1),
    \]
    then
    \[
        V_{\min}(p,a)
        =
        a^2\gamma(1-\gamma).
    \]
    In particular, the minimum variance is zero whenever \(\sum_m p_m\) is an
    integer, and is always at most \(a^2/4\).
\end{enumerate}
\end{prop}

\begin{proof}
For the first claim, let \(Z=\lambda\{\cset(B)\}\). Then \(Z\in\mal A\) and
\(\mab E\{Z\mid \mal H,\cset_{1:K}\}=\mu\). Since no point of \(\mal A\) lies
strictly between \(s_-\) and \(s_+\),
\[
    (Z-s_-)(Z-s_+)\geq0
\]
almost surely. Taking conditional expectations gives
\[
    \mab E\{(Z-s_-)(Z-s_+)\mid \mal H,\cset_{1:K}\}\geq0.
\]
Expanding the left-hand side yields
\[
    \operatorname{Var}(Z\mid \mal H,\cset_{1:K})
    -
    (\mu-s_-)(s_+-\mu)
    \geq0,
\]
which proves the lower bound.

For the second claim, take independent atomwise inclusion,
\[
    B_m\sim{\rm Bernoulli}(p_m),
    \qquad m=1,\ldots,M,
\]
independently over \(m\). This is a feasible exact-linear coupling. Under this
coupling,
\[
    \operatorname{Var}\left(\sum_{m=1}^M a_mB_m\right)
    =
    \sum_{m=1}^M a_m^2p_m(1-p_m),
\]
so the minimum variance cannot exceed this value.

It remains to prove the equal-atom formula. Suppose \(a_m=a\) for every \(m\), and
write
\[
    N(B)=\sum_{m=1}^M B_m.
\]
Then
\[
    \lambda\{\cset(B)\}=aN(B),
    \qquad
    \mab E\{N(B)\mid \mal H,\cset_{1:K}\}=\bar\mu.
\]
Because \(N(B)\) is integer-valued, the inequality
\[
    (N-r)(N-r-1)\geq0
\]
holds almost surely. Taking expectations and using \(\bar\mu=r+\gamma\) gives
\[
    \operatorname{Var}\{N(B)\mid \mal H,\cset_{1:K}\}
    \geq
    \gamma(1-\gamma).
\]
Indeed,
\[
    \mab E\{(N-r)(N-r-1)\}
    =
    \operatorname{Var}(N)-\gamma(1-\gamma).
\]

It remains to show attainability. The vector \(p=(p_1,\ldots,p_M)\) lies in the
polytope
\[
    \left\{
    x\in[0,1]^M:
    \sum_{m=1}^M x_m=r+\gamma
    \right\}.
\]
This polytope is contained in the convex hull of binary vectors with either
\(r\) or \(r+1\) ones. Hence there exist nonnegative weights \(\{q_b\}\),
supported only on vectors \(b\) satisfying
\[
    \sum_{m=1}^M b_m\in\{r,r+1\},
\]
such that
\[
    \sum_b q_b=1,
    \qquad
    \sum_b q_b b_m=p_m,\quad m=1,\ldots,M.
\]
The corresponding exact-linear coupling satisfies
\[
    N(B)\in\{r,r+1\}
\]
and
\[
    \mab P\{N(B)=r+1\mid \mal H,\cset_{1:K}\}=\gamma.
\]
Therefore
\[
    \operatorname{Var}\{N(B)\mid \mal H,\cset_{1:K}\}
    =
    \gamma(1-\gamma),
\]
and multiplying by \(a^2\) gives
\[
    V_{\min}(p,a)=a^2\gamma(1-\gamma).
\]
\end{proof}

\subsection{Balanced maximum-entropy coupling}
\label{app:balanced-maxent-coupling}

Proposition~\ref{prop:min-variance-bounds} shows that, in the equal-atom case,
the minimum variance is attained by couplings for which the number of included atoms is
supported on two adjacent integers. We now describe a canonical way to realize
such a coupling.

Let
\[
    s=\sum_{m=1}^M p_m,
    \qquad
    r=\lfloor s\rfloor,
    \qquad
    \gamma=s-r\in[0,1),
\]
and write
\[
    N(B)=\sum_{m=1}^M B_m.
\]
We call an exact-linear coupling balanced if
\[
    N(B)\in\{r,r+1\}
    \qquad\text{almost surely}.
\]
When \(\gamma=0\), this means \(N(B)=r\) almost surely. When
\(0<\gamma<1\), exact-linearity forces
\[
    \mab P\{N(B)=r+1\mid\mal H,\cset_{1:K}\}=\gamma,
    \qquad
    \mab P\{N(B)=r\mid\mal H,\cset_{1:K}\}=1-\gamma.
\]

\begin{prop}[Convex-order minimality of balanced cardinality]
\label{prop:balanced-cardinality-convex-order}
Let \(B\) be any exact-linear coupling with marginals \(p_1,\ldots,p_M\), and let
\(B^{\rm bal}\) be any balanced exact-linear coupling with the same marginals.
Then, for every convex function \(\phi:\mab R\to\mab R\),
\[
    \mab E\{\phi(N(B))\mid\mal H,\cset_{1:K}\}
    \geq
    \mab E\{\phi(N(B^{\rm bal}))\mid\mal H,\cset_{1:K}\}.
\]
Equivalently,
\[
    \mab E\{\phi(N(B))\mid\mal H,\cset_{1:K}\}
    \geq
    (1-\gamma)\phi(r)+\gamma\phi(r+1).
\]
Consequently, if all atoms have equal size \(a_m=a\), then balanced couplings
minimize every convex loss of the realized aggregate size \(aN(B)\) among all
exact-linear couplings.
\end{prop}

\begin{proof}
Since \(B\) is exact-linear,
\[
    \mab E\{N(B)\mid\mal H,\cset_{1:K}\}
    =
    \sum_{m=1}^M p_m
    =
    r+\gamma .
\]
First suppose \(0<\gamma<1\). Let \(\ell\) be the affine function interpolating
\(\phi\) at \(r\) and \(r+1\):
\[
    \ell(x)
    =
    \phi(r)+(x-r)\{\phi(r+1)-\phi(r)\}.
\]
By convexity, \(\phi(n)\geq \ell(n)\) for every integer \(n\). Hence
\[
    \mab E\{\phi(N(B))\mid\mal H,\cset_{1:K}\}
    \geq
    \mab E\{\ell(N(B))\mid\mal H,\cset_{1:K}\}.
\]
Since \(\ell\) is affine,
\[
    \mab E\{\ell(N(B))\mid\mal H,\cset_{1:K}\}
    =
    \ell(r+\gamma)
    =
    (1-\gamma)\phi(r)+\gamma\phi(r+1).
\]
A balanced coupling attains equality because \(N(B^{\rm bal})\) is supported on
\(\{r,r+1\}\) and has mean \(r+\gamma\). If \(\gamma=0\), the same conclusion
follows directly from Jensen's inequality:
\[
    \mab E\{\phi(N(B))\mid\mal H,\cset_{1:K}\}
    \geq
    \phi\left(\mab E\{N(B)\mid\mal H,\cset_{1:K}\}\right)
    =
    \phi(r),
\]
with equality for any coupling satisfying \(N(B)=r\) almost surely.
\end{proof}

Balanced couplings are generally not unique. To obtain a canonical member of this
class, we select the maximum-entropy law among balanced exact-linear couplings.
Define
\[
    \mal Q_{\rm bal}(p)
    =
    \left\{
    q\in\mal Q(p):
    q_b=0 \text{ whenever }
    \sum_{m=1}^M b_m\notin\{r,r+1\}
    \right\}.
\]
The balanced maximum-entropy coupling is
\[
    q^{\rm bal}
    \in
    \arg\max_{q\in\mal Q_{\rm bal}(p)}
    \left\{
    -\sum_{b\in\{0,1\}^M}q_b\log q_b
    \right\},
\]
with the convention \(0\log0=0\). The following construction gives an explicit
form for this law.

\begin{prop}[Fixed-size exponential-family construction]
\label{prop:balanced-maxent-fixed-size-construction}
Assume first that \(0<\gamma<1\). Introduce a dummy coordinate with marginal
\[
    p_0=1-\gamma,
\]
and set
\[
    \widetilde p=(p_0,p_1,\ldots,p_M),
    \qquad
    k=r+1.
\]
Let
\[
    \Omega_{M+1,k}
    =
    \left\{
    b\in\{0,1\}^{M+1}:
    \sum_{m=0}^M b_m=k
    \right\}.
\]
After removing deterministic coordinates with \(\widetilde p_m\in\{0,1\}\), the
maximum-entropy fixed-size law with marginals \(\widetilde p\) has the form
\[
    \widetilde q_\eta(b)
    =
    \frac{\exp(\eta^\top b)}
    {\sum_{c\in\Omega_{M+1,k}}\exp(\eta^\top c)}
    \ind{b\in\Omega_{M+1,k}},
\]
where \(\eta\) is chosen so that
\[
    \sum_{b\in\Omega_{M+1,k}}\widetilde q_\eta(b)b_m
    =
    \widetilde p_m,
    \qquad m=0,1,\ldots,M.
\]
The original inclusion vector
\[
    B_m^{\rm bal}=\widetilde B_m,\qquad m=1,\ldots,M,
\]
obtained by discarding the dummy coordinate, is an exact-linear balanced
coupling. Moreover, this law is the maximum-entropy element of
\(\mal Q_{\rm bal}(p)\).

When \(\gamma=0\), the same construction is used without a dummy coordinate, on
the fixed-size support
\[
    \Omega_{M,r}
    =
    \left\{
    b\in\{0,1\}^M:
    \sum_{m=1}^M b_m=r
    \right\}.
\]
\end{prop}

\begin{proof}
We prove the case \(0<\gamma<1\)\revb{. The} case \(\gamma=0\) is the same without the
dummy coordinate. By construction,
\[
    \sum_{m=0}^M \widetilde p_m
    =
    1-\gamma+\sum_{m=1}^M p_m
    =
    1-\gamma+r+\gamma
    =
    r+1
    =
    k.
\]
Thus \(\widetilde p\) belongs to the hypersimplex
\[
    \left\{
    x\in[0,1]^{M+1}:\sum_{m=0}^M x_m=k
    \right\}
    =
    \operatorname{conv}(\Omega_{M+1,k}).
\]
Therefore at least one fixed-size law with mean \(\widetilde p\) exists.

Consider the entropy maximization problem over all laws on
\(\Omega_{M+1,k}\) with mean \(\widetilde p\):
\[
    \max_{\widetilde q}
    \left\{
    -\sum_{b\in\Omega_{M+1,k}}\widetilde q_b\log \widetilde q_b:
    \widetilde q_b\ge0,\ 
    \sum_b\widetilde q_b=1,\ 
    \sum_b\widetilde q_b b=\widetilde p
    \right\}.
\]
The feasible set is a compact polytope and entropy is continuous, so a maximizer
exists. If all non-deterministic coordinates satisfy \(0<\widetilde p_m<1\), then
\(\widetilde p\) lies in the relative interior of
\(\operatorname{conv}(\Omega_{M+1,k})\). Hence the feasible set contains a
strictly positive law on \(\Omega_{M+1,k}\). The entropy maximizer must then have
full support: if a maximizer assigned zero mass to some \(b\), mixing it with a
strictly positive feasible law would increase entropy for sufficiently small
positive mixing weight.

For a full-support entropy maximizer, the nonnegativity constraints are inactive.
The Lagrangian first-order conditions give
\[
    -(\log \widetilde q_b+1)+\alpha+\eta^\top b=0,
    \qquad b\in\Omega_{M+1,k}.
\]
Thus
\[
    \widetilde q_b
    =
    \frac{\exp(\eta^\top b)}
    {\sum_{c\in\Omega_{M+1,k}}\exp(\eta^\top c)},
    \qquad b\in\Omega_{M+1,k}.
\]
The parameter \(\eta\) is unique up to adding a constant multiple of the all-one
vector, since every \(b\in\Omega_{M+1,k}\) has the same cardinality \(k\).

The calibration equations are equivalently
\[
    \mab E_\eta \widetilde B=\widetilde p.
\]
Indeed, if
\[
    A(\eta)=
    \log\sum_{b\in\Omega_{M+1,k}}\exp(\eta^\top b),
\]
then
\[
    \frac{\partial A(\eta)}{\partial \eta_m}
    =
    \frac{\sum_{b\in\Omega_{M+1,k}}b_m\exp(\eta^\top b)}
         {\sum_{b\in\Omega_{M+1,k}}\exp(\eta^\top b)}
    =
    \mab E_\eta \widetilde B_m.
\]
Thus \(\nabla A(\eta)=\mab E_\eta \widetilde B\).

After sampling \(\widetilde B\), discard the dummy coordinate and set
\(B_m^{\rm bal}=\widetilde B_m\) for \(m=1,\ldots,M\). Then
\[
    \mab E B_m^{\rm bal}
    =
    \mab E \widetilde B_m
    =
    p_m,
    \qquad m=1,\ldots,M,
\]
so the resulting coupling is exact-linear. Moreover,
\[
    N(B^{\rm bal})
    =
    \sum_{m=1}^M \widetilde B_m
    =
    k-\widetilde B_0
    \in\{r,r+1\}.
\]
Hence the coupling is balanced.

Finally, the map
\[
    b\longmapsto (r+1-|b|,b)
\]
is a bijection between inclusion vectors \(b\in\{0,1\}^M\) with
\(|b|\in\{r,r+1\}\) and vectors in \(\Omega_{M+1,k}\). This bijection preserves
entropy and translates the original marginals \(p\) together with the balanced
condition into the fixed-size marginals \(\widetilde p\). Therefore the
maximum-entropy fixed-size law above corresponds exactly to the maximum-entropy
law in \(\mal Q_{\rm bal}(p)\).

Boundary coordinates with \(\widetilde p_m=0\) or \(1\) are deterministic. They
are removed before applying the full-support argument above, or equivalently
obtained as limits with \(\eta_m\to-\infty\) or \(\eta_m\to+\infty\).
\end{proof}

\begin{rmk}[Computational scope of balanced calibration]
\label{rmk:balanced-calibration-scope}
Proposition~\ref{prop:balanced-maxent-fixed-size-construction} is an existence
and representation result for finite-enumerable supports. Numerical use requires
enumerating the relevant fixed-size support and solving
$\nabla A(\eta)=\widetilde p$. This supplement does not specify a generic
solver, stopping tolerance, or failure-handling rule, so the construction should
not be read as an off-the-shelf scalable algorithm.
\end{rmk}

\begin{rmk}[Relation to the main text]
\label{rmk:variance-lp-relation-main-text}
The variance objective in Proposition~\ref{prop:variance-minimizing-coupling-lp}
and the balanced construction above are different from the submodular objectives
in Section~\ref{sec:universal-submodular-optimality}. The purpose of this
section is not to advocate variance minimization or cardinality stabilization
as the primary coupling rule, but to illustrate the general coupling-polytope
principle: once the atomwise marginals have been fixed, many additional
coupling-dependent criteria can be optimized or canonically regularized.
These constructions are relative to the atomization fixed in the main text.
In particular, the number of included atoms and the balanced coupling generally change
under refinement, which may enlarge the corresponding feasible coupling class.
The common-threshold coupling is special because it gives a closed-form optimizer
for the broad submodular class studied in the main text, while the balanced
maximum-entropy coupling gives a canonical stability-oriented alternative in the
equal-atom setting.
\end{rmk}

\section{Alternative regularized marginal designs}
\label{app:alternative-regularized-designs}

This section expands on \revn{the variational characterization of the Gibbs weights in
Section~\ref{sec:honest-gibbs-marginal-design}}. The main text uses
the KL-regularized Gibbs rule because it has a closed form and yields the deterministic
comparison in Proposition~\ref{thm:gibbs-oracle-inequality}. The validity and
coupling results, however, do not rely on the specific KL choice. They apply to
any $\mal H$-measurable weight vector under the common conditional-validity
assumptions. Thus one may replace the KL penalty by another discrepancy
\(D(q,\pi)\) to obtain alternative pilot-measurable marginal-design rules.

Throughout this section, let
\[
    \widehat\ell=(\widehat\ell_1,\ldots,\widehat\ell_K)
\]
be the honest estimated lengths, and let \(\pi\in\Delta_K\) be a prior weight
vector. Consider the regularized marginal-design problem
\begin{equation}
\label{eq:general-regularized-marginal-design}
    w^D
    \in
    \arg\min_{q\in\Delta_K}
    \left\{
    \sum_{k=1}^K q_k\widehat\ell_k
    +
    \lambda D(q,\pi)
    \right\},
\end{equation}
where \(\lambda>0\) controls the strength of regularization. The resulting
aggregator is formed exactly as in the main text, using \(w^D\) in place of the
Gibbs weights. If $w^D$ is $\mal H$-measurable, then it satisfies the weight-measurability part of the honesty assumption.

\subsection{A general deterministic comparison}

The following observation shows that the deterministic comparison in
Section~\ref{sec:honest-gibbs-marginal-design} is not specific to the KL
penalty. What is special about KL is the resulting exponential closed form.

\begin{prop}[Deterministic comparison for regularized \revn{designs}]
\label{prop:general-regularized-oracle}
Let \(D:\Delta_K\times\Delta_K\to[0,\infty]\) be any discrepancy function, and let
\(w^D\) be any solution of \eqref{eq:general-regularized-marginal-design}. Let
\(\cset^\dagger_D\) be any exact-linear aggregator formed with weights \(w^D\).
On any event on which
\[
    \max_{1\leq k\leq K}|\widehat\ell_k-\ell_k|\leq \delta,
\]
we have
\begin{equation}
\label{eq:general-regularized-oracle}
    \mab E\{\lambda(\cset^\dagger_D)\mid \mal H\}
    \leq
    \inf_{q\in\Delta_K}
    \left\{
    \sum_{k=1}^K q_k\ell_k
    +
    \lambda D(q,\pi)
    \right\}
    +2\delta.
\end{equation}
\end{prop}

\begin{proof}
By Theorem~\ref{thm:expected-size-invariance},
\[
    \mab E\{\lambda(\cset^\dagger_D)\mid \mal H\}
    =
    \sum_{k=1}^K w_k^D\ell_k.
\]
On the event \(\max_k|\widehat\ell_k-\ell_k|\leq\delta\),
\[
    \sum_{k=1}^K w_k^D\ell_k
    \leq
    \sum_{k=1}^K w_k^D\widehat\ell_k+\delta.
\]
By optimality of \(w^D\), for every \(q\in\Delta_K\),
\[
    \sum_{k=1}^K w_k^D\widehat\ell_k+\lambda D(w^D,\pi)
    \leq
    \sum_{k=1}^K q_k\widehat\ell_k+\lambda D(q,\pi).
\]
Since \(D(w^D,\pi)\geq0\),
\[
    \sum_{k=1}^K w_k^D\widehat\ell_k
    \leq
    \sum_{k=1}^K q_k\widehat\ell_k+\lambda D(q,\pi).
\]
Again using the estimation event,
\[
    \sum_{k=1}^K q_k\widehat\ell_k
    \leq
    \sum_{k=1}^K q_k\ell_k+\delta.
\]
Combining the three displays gives
\[
    \sum_{k=1}^K w_k^D\ell_k
    \leq
    \sum_{k=1}^K q_k\ell_k+\lambda D(q,\pi)+2\delta.
\]
Taking the infimum over \(q\in\Delta_K\) proves
\eqref{eq:general-regularized-oracle}.
\end{proof}

\begin{rmk}[Geometry of aggregation under different discrepancies]
\label{rmk:aggregation-geometry}
Consider again the regularized aggregation problem
\[
\inf_{q \in \Delta_K}
\left\{
\langle q, \widehat\ell \rangle + \lambda\, D(q,\pi)
\right\},
\]
where \(\widehat\ell=(\widehat\ell_1,\dots,\widehat\ell_K)\) is the estimated
length vector, \(\pi\in\Delta_K\) is a reference distribution, and \(D(q,\pi)\)
is a discrepancy measure. The choice of \(D\) determines the geometry of the
solution and leads to qualitatively different aggregation rules.

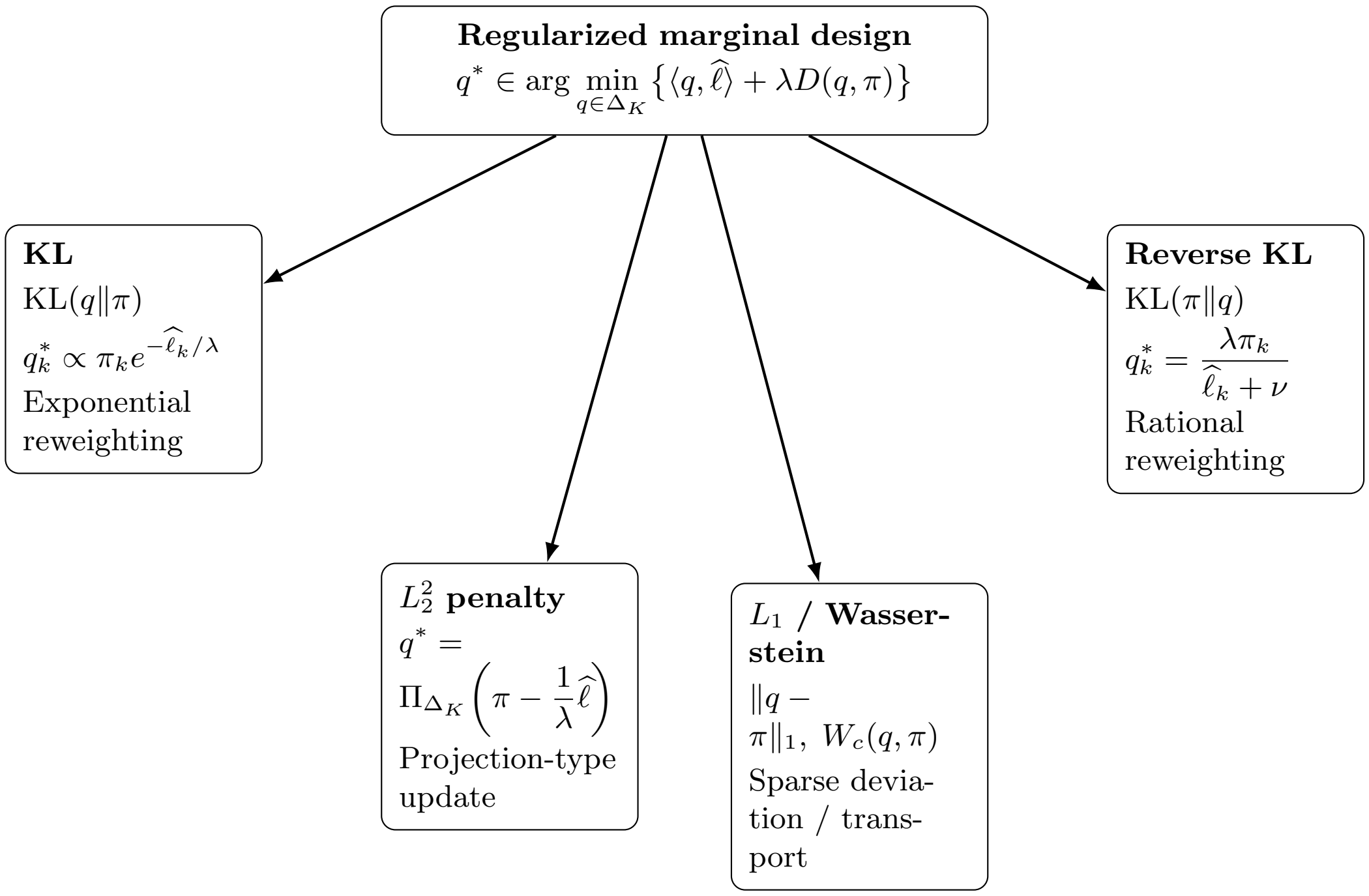
\begin{figure}[htbp]
\centering
\small
\begin{tikzpicture}[
    node distance=0.9cm and 1.2cm,
    box/.style={
        draw,
        rounded corners,
        align=left,
        text width=2.25cm,
        inner sep=5pt
    },
    arr/.style={-{Latex[length=2mm]}, thick}
]

\node[box, align=center, text width=5.8cm] (top) {
\textbf{Regularized marginal design}\\[2pt]
$\displaystyle
q^* \in \arg\min_{q\in\Delta_K}
\bigl\{
\langle q,\widehat\ell\rangle + \lambda D(q,\pi)
\bigr\}
$
};

\node[box, below left=of top] (kl) {
\textbf{KL}\\[2pt]
${\rm KL}(q\|\pi)$\\[2pt]
$\displaystyle
q_k^*\propto \pi_k e^{-\widehat\ell_k/\lambda}
$\\[2pt]
Exponential reweighting
};

\node[box, below right=of top] (rkl) {
\textbf{Reverse KL}\\[2pt]
${\rm KL}(\pi\|q)$\\[2pt]
$\displaystyle
q_k^*=\frac{\lambda\pi_k}{\widehat\ell_k+\nu}
$\\[2pt]
Rational reweighting
};

\node[box, below right=of kl] (l2) {
\textbf{$L_2^2$ penalty}\\[2pt]
$\displaystyle
q^*=\Pi_{\Delta_K}\!\left(\pi-\frac{1}{\lambda}\widehat\ell\right)
$\\[2pt]
Projection-type update
};

\node[box, below left=of rkl] (l1w) {
\textbf{$L_1$ / Wasserstein}\\[2pt]
$\|q-\pi\|_1,\; W_c(q,\pi)$\\[2pt]
Sparse deviation / transport
};

\draw[arr] (top) -- (kl);
\draw[arr] (top) -- (rkl);
\draw[arr] (top) -- (l2);
\draw[arr] (top) -- (l1w);

\end{tikzpicture}
\caption{Different discrepancy measures induce different marginal-design rules.
KL regularization yields exponential weights, reverse KL yields rational
reweighting, squared Euclidean penalties lead to projection-type updates, while
\(L_1\) and Wasserstein discrepancies promote sparse deviation and geometry-aware
transport.}
\label{fig:aggregation-geometry}
\end{figure}

A particularly important class is given by \emph{Bregman divergences}
\citep{Bregman1967}. If \(D=D_\Phi\) is generated by a strictly convex function
\(\Phi\), i.e.,
\[
D_\Phi(q\|\pi)
=
\Phi(q)-\Phi(\pi)-\langle \nabla\Phi(\pi), q-\pi\rangle,
\]
then any interior optimizer \(q^*\) satisfies the first-order condition
\[
\nabla \Phi(q^*)
=
\nabla \Phi(\pi)
-
\frac{1}{\lambda}\bigl(\widehat\ell+\mu\mathbf 1\bigr),
\]
for some scalar \(\mu\), or equivalently
\[
q^*
=
(\nabla\Phi)^{-1}
\!\left(
\nabla\Phi(\pi)
-
\frac{1}{\lambda}\bigl(\widehat\ell+\mu\mathbf 1\bigr)
\right).
\]
Thus the aggregation rule can be interpreted as a linear shift in the dual space
induced by \(\Phi\), followed by mapping back to the simplex. This is the usual
mirror-geometry interpretation of Bregman regularization
\citep{NemirovskiYudin1983,BeckTeboulle2003}.
\end{rmk}

\subsection{KL regularization and Gibbs weights}

The classical Gibbs posterior arises when
\[
    D(q,\pi)={\rm KL}(q\|\pi)
    =
    \sum_{k=1}^K q_k\log\frac{q_k}{\pi_k}.
\]
This exponential-tilting form is standard in Gibbs posterior and PAC-Bayesian constructions \citep{Catoni2007}\revb{. See} also \citet{McAllester1999} and \citet{Alquier2024}. The resemblance is motivational\revb{. We} do not assert a PAC-Bayesian generalization theorem here. In the present setting, the regularized problem becomes
\[
    \min_{q\in\Delta_K}
    \left\{
    \sum_{k=1}^K q_k\widehat\ell_k
    +
    \lambda\sum_{k=1}^K q_k\log\frac{q_k}{\pi_k}
    \right\}.
\]
The Lagrangian is
\[
    \mal L(q,\nu)
    =
    \sum_{k=1}^K q_k\widehat\ell_k
    +
    \lambda\sum_{k=1}^K q_k\log\frac{q_k}{\pi_k}
    +
    \nu\left(\sum_{k=1}^K q_k-1\right).
\]
The first-order condition yields
\[
    \widehat\ell_k
    +
    \lambda\left(\log\frac{q_k}{\pi_k}+1\right)
    +\nu
    =0,
\]
and hence
\[
    q_k
    \propto
    \pi_k\exp\left(-\frac{\widehat\ell_k}{\lambda}\right).
\]
Setting \(\xi=1/\lambda\) gives the Gibbs weights
\[
    q_k
    =
    \frac{\pi_k\exp(-\xi\widehat\ell_k)}
    {\sum_{j=1}^K \pi_j\exp(-\xi\widehat\ell_j)}.
\]
Thus the Gibbs rule is not an ad hoc soft minimum: it is exactly the
KL-regularized marginal-design solution.

\subsection{Reverse KL regularization}

If instead one uses the reverse KL discrepancy
\[
    D(q,\pi)={\rm KL}(\pi\|q)
    =
    \sum_{k=1}^K \pi_k\log\frac{\pi_k}{q_k},
\]
with \(\pi_k>0\), then one solves
\[
    \min_{q\in\Delta_K}
    \left\{
    \sum_{k=1}^K q_k\widehat\ell_k
    +
    \lambda\sum_{k=1}^K \pi_k\log\frac{\pi_k}{q_k}
    \right\}.
\]
The first-order condition for an interior solution is
\[
    \widehat\ell_k-\lambda\frac{\pi_k}{q_k}+\nu=0.
\]
Therefore
\[
    q_k^*
    =
    \frac{\lambda\pi_k}{\widehat\ell_k+\nu},
    \qquad k=1,\ldots,K,
\]
where \(\nu>-\min_k\widehat\ell_k\) is chosen so that
\(\sum_{k=1}^K q_k^*=1\). This yields a rational reweighting scheme
rather than an exponential one.

\subsection{Squared Euclidean regularization}

For the squared Euclidean discrepancy
\[
    D(q,\pi)=\frac{1}{2}\|q-\pi\|_2^2,
\]
the regularized problem becomes
\[
    \min_{q\in\Delta_K}
    \left\{
    \sum_{k=1}^K q_k\widehat\ell_k
    +
    \frac{\lambda}{2}\|q-\pi\|_2^2
    \right\}.
\]
Completing the square gives
\[
    q^*
    =
    \Pi_{\Delta_K}
    \left(
    \pi-\frac{1}{\lambda}\widehat\ell
    \right),
\]
where \(\Pi_{\Delta_K}\) denotes Euclidean projection onto the simplex. Thus
Euclidean regularization gives an additive correction of \(\pi\), followed by
projection. Unlike the KL rule, it may set some weights exactly to zero.

\subsection{\(L^1\)-type regularization}

An \(L^1\)-type penalty,
\[
    D(q,\pi)=\|q-\pi\|_1,
\]
leads to the piecewise-linear problem
\[
    \min_{q\in\Delta_K}
    \left\{
    \sum_{k=1}^K q_k\widehat\ell_k
    +
    \lambda\|q-\pi\|_1
    \right\}.
\]
This penalty tends to promote sparse deviations from the prior rather than smooth
multiplicative reweighting. Operationally, it allows mass to move away from
\(\pi\) only when the estimated length improvement is large enough to offset the
linear cost.

\subsection{Transport regularization}

If the candidate procedures are endowed with a ground cost \(c(k,j)\), one may use a
transport discrepancy
\[
    D(q,\pi)=W_c(q,\pi),
\]
where \(W_c\) is the optimal transport cost between \(q\) and \(\pi\). Optimal
transport provides a natural way to encode geometry in probability distributions
\citep{Villani2009,PeyreCuturi2019}. The regularized problem becomes
\[
    \min_{q\in\Delta_K}
    \left\{
    \sum_{k=1}^K q_k\widehat\ell_k
    +
    \lambda W_c(q,\pi)
    \right\}.
\]
This is useful when the candidate procedures have an intrinsic geometry, for example when
they correspond to neighbouring tuning parameters, bandwidths, or model sizes.
Transport regularization penalizes long-range movement of mass and therefore
encourages local redistribution from the prior towards procedures with smaller expected $\lambda$-measure.

\subsection{\revn{Stability of regularized designs}}
\label{app:regularized-stability}

\revn{Proposition~\ref{prop:gibbs-stability} is an instance of a general
property of strongly convex penalties. For $\sigma>0$, say that
$D(\cdot,\pi)$ is $\sigma$-strongly convex with respect to $\|\cdot\|_1$ on
$\Delta_K$ if, for all $q,q'\in\Delta_K$ and $t\in[0,1]$,
\begin{equation}
\label{eq:strong-convexity-l1}
    D\{tq+(1-t)q',\pi\}
    \leq
    tD(q,\pi)+(1-t)D(q',\pi)
    -\frac{\sigma}{2}\,t(1-t)\|q-q'\|_1^2 .
\end{equation}}

\begin{prop}[\revn{Stability of regularized marginal designs}]
\label{prop:regularized-stability}
\revn{Suppose that $D(\cdot,\pi)$ is finite at some point of $\Delta_K$ and
is $\sigma$-strongly convex with respect to $\|\cdot\|_1$ on $\Delta_K$. Let
$w$ and $w'$ be solutions of \eqref{eq:general-regularized-marginal-design}
computed from $\widehat\ell$ and $\widehat\ell'$ with the same $\pi$ and the
same $\lambda$. Then
\[
    \|w-w'\|_1\leq\frac{1}{\lambda\sigma}\,
    \|\widehat\ell-\widehat\ell'\|_\infty ,
\]
and the statements of Proposition~\ref{prop:gibbs-stability} for the weighted
votes and for the common-threshold sets hold with $\xi$ replaced by
$1/(\lambda\sigma)$.}
\end{prop}

\begin{proof}
\revn{Let $\Phi(q)=\sum_kq_k\widehat\ell_k+\lambda D(q,\pi)$ and let $\Phi'$
be the same function with $\widehat\ell'$ in place of $\widehat\ell$. The
linear terms do not affect \eqref{eq:strong-convexity-l1}, so $\Phi$ and
$\Phi'$ satisfy it with $\lambda\sigma$ in place of $\sigma$. The minimum
values $\Phi(w)$ and $\Phi'(w')$ are finite, hence so are $D(w,\pi)$ and
$D(w',\pi)$. For $t\in(0,1)$, the optimality of $w$ gives
\[
    \Phi(w)\leq\Phi\{tw'+(1-t)w\}
    \leq t\Phi(w')+(1-t)\Phi(w)
    -\frac{\lambda\sigma}{2}\,t(1-t)\|w-w'\|_1^2 .
\]
Subtracting $(1-t)\Phi(w)$, dividing by $t$ and letting $t\to0$ gives
$\Phi(w')-\Phi(w)\geq(\lambda\sigma/2)\|w-w'\|_1^2$. In the same way,
$\Phi'(w)-\Phi'(w')\geq(\lambda\sigma/2)\|w-w'\|_1^2$. Adding the two
inequalities, the penalty terms cancel, and
\[
    \lambda\sigma\|w-w'\|_1^2
    \leq\sum_{k=1}^K(w'_k-w_k)(\widehat\ell_k-\widehat\ell'_k)
    \leq\|w-w'\|_1\,\|\widehat\ell-\widehat\ell'\|_\infty ,
\]
which is the first claim. The statements for the votes and for the
common-threshold sets follow from it exactly as in the proof of
Proposition~\ref{prop:gibbs-stability}.}
\end{proof}

\revn{We apply the proposition to the penalties of this section.}

\revn{\emph{Kullback--Leibler penalty.} Let $m=tq+(1-t)q'$. A direct
calculation gives
$t\,{\rm KL}(q\|\pi)+(1-t)\,{\rm KL}(q'\|\pi)-{\rm KL}(m\|\pi)
=t\,{\rm KL}(q\|m)+(1-t)\,{\rm KL}(q'\|m)$, and Pinsker's inequality,
${\rm KL}(q\|m)\geq\frac12\|q-m\|_1^2$, bounds the right side below by
$\frac12t(1-t)\|q-q'\|_1^2$. Hence \eqref{eq:strong-convexity-l1} holds with
$\sigma=1$, for every $K$ and every $\pi$. With $\lambda=1/\xi$ the
proposition gives $\|w-w'\|_1\leq\xi\|\widehat\ell-\widehat\ell'\|_\infty$,
which is Proposition~\ref{prop:gibbs-stability}.}

\revn{\emph{Squared Euclidean penalty.} For
$D(q,\pi)=\frac12\|q-\pi\|_2^2$, the two sides of
\eqref{eq:strong-convexity-l1} without the last term differ by
$\frac12t(1-t)\|q-q'\|_2^2\geq\frac{1}{2K}t(1-t)\|q-q'\|_1^2$, so
\eqref{eq:strong-convexity-l1} holds with $\sigma=1/K$ and the constant is
$K/\lambda$. This constant is attained when $K$ is even: let $\pi$ be uniform,
$\widehat\ell=0$ and $\widehat\ell'=\epsilon s$, where $s$ has $K/2$ entries
equal to $1$ and $K/2$ equal to $-1$, and $0<\epsilon\leq\lambda/K$. Then
$w=\pi$ and $w'=\pi-\epsilon s/\lambda$, so that
$\|w-w'\|_1=K\epsilon/\lambda$. When $K$ is odd, the same argument with the
best constant in the comparison of the two norms on vectors that sum to zero
gives the constant $(K-1/K)/\lambda$, which is also attained.}

\revn{\emph{$L^1$ and transport penalties.} These penalties are convex and
piecewise linear, so they are not strongly convex, and no bound of this form
holds for them. Let $K=2$, $\pi=(1/2,1/2)$ and $D(q,\pi)=\|q-\pi\|_1$. The
solution is $w=\pi$ when $|\widehat\ell_1-\widehat\ell_2|<2\lambda$ and a
vertex of $\Delta_2$ when $|\widehat\ell_1-\widehat\ell_2|>2\lambda$, so that
an arbitrarily small change in the estimates can give $\|w-w'\|_1=1$. With
unit ground cost the transport penalty is half the $L^1$ penalty in this
example, and the same holds for it.}

\revn{\emph{Comparison at a common price.} By
\eqref{eq:general-regularized-oracle} with $q$ a vertex $e_k$ of $\Delta_K$,
the penalty adds at most $c=\lambda\max_kD(e_k,\pi)$ to the bound
$\min_k\ell_k+2\delta$ on the expected size. Under the uniform prior,
$\max_kD(e_k,\pi)$ is $\log K$ for the Kullback--Leibler penalty and
$(K-1)/(2K)$ for the squared Euclidean penalty. For a given $c$, the
constant $1/(\lambda\sigma)$ is therefore $(\log K)/c$ for the former and, by
the preceding paragraph, $(K-1)/(2c)$ for the latter when $K$ is even and
$(K-1)^2(K+1)/(2K^2c)$ when $K$ is odd. The Kullback--Leibler penalty has the
smaller constant for every $K\geq4$, and the ratio of the two constants grows
as $K/\log K$.}

\begin{rmk}[Role of alternative marginal designs]
\label{rmk:alternative-designs-role}
The alternatives above affect only \revb{the choice of weights}: they change the
weights \(w_k\), and hence the atomwise inclusion probabilities \(p_m\). They do
not alter the validity argument, which holds for any $\mal H$-measurable weight vector satisfying the common conditional-validity assumptions,
nor the realization and coupling results of Sections~\ref{sec:marginal-invariance-coupling-polytope}--\ref{sec:universal-submodular-optimality},
which apply after the marginals have been fixed. The KL/Gibbs choice is used in
the main text because it has a closed form, varies smoothly with the estimated
lengths, and is accompanied by the deterministic entropy-regularized comparison
in Proposition~\ref{thm:gibbs-oracle-inequality}.
\end{rmk}

\section{\revb{Additional details of the numerical studies}}
\label{app:additional-experiments}

This section describes the data-generating mechanisms and implementation of
\revb{Simulations~1 and~2 and the California Housing analysis}.  We first give the parts of the protocol shared across the
\revb{studies}, then describe each \revb{study} separately, and then report
supplementary comparisons and numerical checks.

\subsection{Common protocol, estimands, and couplings}
\label{app:exp-common-protocol}

\paragraph{Honesty and sample roles.}
All data-adaptive weights are computed without using the observations that
construct the final base sets.  \revb{Simulation}~1 uses an independent pilot.  In
\revb{Simulation~2 and the California Housing analysis}, each replication is divided into four disjoint samples,
\[
 D_{\rm tr},\qquad D_w,\qquad D_{\rm cal},\qquad D_{\rm test}.
\]
The training sample fits the regression estimators.  The weight sample is used
only to estimate their interval lengths and choose the weights.  The
calibration sample constructs the final split-conformal intervals, and the
test sample is reserved for evaluation.  The auxiliary random variable used
to realize an aggregate is independent of all four samples.  We use one fresh
auxiliary draw for each replication or test point.

\revn{Algorithm~\ref{alg:honest-common-threshold} summarizes the split-data
implementation of honest common-threshold aggregation described in
Section~\ref{sec:honest-exact-linear-aggregation}, and
Table~\ref{tab:rahw-components} lists the weighting rules and couplings compared
in the \revb{numerical studies}.}

\begin{algorithm}[H]
\caption{Honest common-threshold aggregation framework}
\label{alg:honest-common-threshold}
\begin{algorithmic}[1]
\Require Base procedures \(A_1,\ldots,A_K\), data \(\dset_s\) for confidence set construction, held-out subsample of data \(\dset_w\) for weight estimation.
\State 1. Construct confidence sets, i.e., \(\cset_k=A_k(\dset_s)\), \(k=1,\ldots,K\).
\State 2. Compute honest weights \(w\in\Delta_K\) based on the performance of \(A_1,\ldots,A_K\) on $\dset_w$.
\State 3. Compute \(v(y)=\sum_{k=1}^K w_k\ind{y\in\cset_k}\)
\State 4. Draw \(U\sim{\rm Unif}(0,1)\), independently of all other randomness
\Ensure Aggregated confidence set \(\cset^{\rm CT}=\{y\in\mal Y:v(y)>U\}\)
\end{algorithmic}
\end{algorithm}

\begin{table}[H]
\centering
\caption{Weighting rules and couplings compared in the \revb{numerical studies}. Any weighting rule can be combined with any coupling.}
\label{tab:rahw-components}
\begin{tabular}{@{}ll@{}}
\toprule
\multicolumn{2}{@{}l}{\textit{Weighting rules (determine the inclusion probabilities $p$)}}\\
\midrule
Uniform & $w_k=1/K$ for every candidate \\
Gibbs   & Honest Gibbs weights~\eqref{eq:gibbs-weights} with $\kappa=20$ \\
Argmin  & All weight on the candidate with smallest estimated size, $w=e_{\widehat k}$, \\
        & $\widehat k=\min\arg\min_k\widehat\ell_k$\revb{,} the $\xi\to\infty$ limit of Gibbs \\
\midrule
\multicolumn{2}{@{}l}{\textit{Couplings (determine the joint law of the inclusion indicators)}}\\
\midrule
Sel  & Weighted selector: returns $\cset_J$ with $J\sim{\rm Categorical}(w)$ \\
     & (Section~\ref{subsec:canonical-polytope})\revb{,} a selection rule as in \citet{10.48550/arxiv.2506.20173} \\
CT   & Common threshold: includes $y$ when $v(y)>U$, with one $U\sim{\rm Unif}(0,1)$ \\
GC   & Gaussian copula \\
Ind  & Independent across atoms \\
Bal  & Balanced \\
MinE & MinEmpty: ordered wrapped-interval coupling minimizing the empty-set \\
     & probability (Section~\ref{subsec:empty-set-control}) \\
\bottomrule
\end{tabular}
\end{table}

\paragraph{Weight designs.}
Let $\widehat\ell_k$ be the length estimate for candidate procedure $k$, computed from the
pilot or weight sample.  With a uniform prior, the Gibbs weights are
\begin{equation}
 w_k(\kappa)=
 \frac{\exp\{-\xi(\kappa)\widehat\ell_k\}}
      {\sum_{j=1}^K\exp\{-\xi(\kappa)\widehat\ell_j\}},
 \qquad
 \xi(\kappa)=
 \frac{\kappa}{\operatorname{median}_j\widehat\ell_j}.
 \label{eq:exp-gibbs-implementation}
\end{equation}
We use the pre-specified multiplier $\kappa=20$ in the reported Gibbs
comparisons.  Setting $\kappa=0$ gives uniform weights.  The honest pilot
argmin places all weight on $\min\arg\min_k\widehat\ell_k$, with deterministic
tie-breaking\revb{. It} is the $\xi\to\infty$ limit of the Gibbs rule.  Following the
main text, every validity-preserving procedure in the tables is a sub-method of
the RAhW (\revn{randomized} allocation and honest weighting) framework and is labelled
RAhW-$\langle$weight$\rangle$-$\langle$coupling$\rangle$, with weight in
$\{$Uniform, Gibbs, Argmin$\}$ and coupling in $\{$Sel, CT, GC, Ind, Bal,
MinE$\}$ as defined below\revb{. For} example, RAhW-\textsc{Argmin-CT} is the honest
pilot argmin realized by common threshold.

\paragraph{Atomization and matched marginals.}
Once the base sets $\cset_1,\ldots,\cset_K$ have been constructed, let
$S_1,\ldots,S_M$ denote their nonempty atoms and define
\[
 \Pi_{mk}=\ind{S_m\subseteq\cset_k},\qquad
 p_m=\sum_{k=1}^K w_k\Pi_{mk},\qquad
 \cset(B)=\bigcup_{m:B_m=1}S_m.
\]
The weighted selector draws $J\sim\operatorname{Categorical}(w)$ and
sets $B_m=\Pi_{mJ}$.  The common-threshold rule draws
$U\sim\operatorname{Unif}(0,1)$ and sets $B_m=\ind{p_m>U}$.  Consequently,
both satisfy
\[
 \Pr(B_m=1\mid\mal H,\cset_{1:K})=p_m,
 \qquad
 \mathbb E\{\lambda(\cset(B))\mid\mal H,\cset_{1:K}\}
 =\sum_{m=1}^M\lambda(S_m)p_m.
\]
The selector and common-threshold rule therefore differ only in how they
couple the atom indicators.  This makes the selector a natural benchmark for
assessing the effect of the common-threshold dependence structure.

For the multi-component \revb{simulation} we also consider four exact-marginal
alternatives.  The independent coupling draws the $B_m$ independently from
$\operatorname{Bernoulli}(p_m)$.  The Gaussian-copula coupling generates a
stationary Gaussian AR(1) sequence with correlation parameter $\rho=0.5$,
transforms it to uniforms, and thresholds coordinate $m$ at $p_m$.  The
balanced coupling first randomly permutes the atoms and then applies systematic
unequal-probability sampling, with a dummy atom added when $\sum_m p_m$ is not
an integer.  It preserves every $p_m$ and restricts the number of included atoms
to $\{\lfloor\sum_m p_m\rfloor,\lceil\sum_m p_m\rceil\}$.  The
MinEmpty coupling is the ordered wrapped-interval construction from
Proposition~\ref{prop:empty-set-extremality}: with $s_m=\sum_{j\leq m}p_j$,
place the intervals $[s_{m-1},s_m)$ consecutively modulo one and set
$B_m=1$ when a common $U\sim\operatorname{Unif}(0,1)$ falls in the resulting
arc.  It preserves every $p_m$ and attains $q_{\min}(p)$.  Within a
replication, all six couplings use the same base sets, incidence matrix,
weights, and marginal vector $p$.

\paragraph{Reported quantities.}
For a realized inclusion configuration $B_{1:M}$, we record coverage, set length
$L=\lambda\{\cset(B)\}$, whether the set is empty, the number of connected
components $N_{\rm cc}$, and graph total variation
\[
 N_{\rm bd}={\rm TV}(B)=\sum_{m=1}^{M-1}|B_{m+1}-B_m|.
\]
We additionally report the robust-envelope loss
$\Psi_g(B)=\max_{m:B_m=1}g_m$, with value zero for an empty set.  In the
multi-component \revb{simulation},
$g_m=|m-t|/\max(t,M-1-t)$ for target index $t$.  In the regression
\revb{studies}, the reference is the median base-interval centre and the scale is
the median base half-length\revb{. The severity} $g_m$ is the largest scaled endpoint distance of
atom $S_m$ from that reference.  Standard errors are computed across
independent data replications or random splits, not across repeated auxiliary
draws for the same fitted objects.

\paragraph{Guide to the reported metrics.}
The following reference table retains the notation and column labels used in
\revb{all the numerical studies}. For the formulas only, $r=1,\ldots,n_{\rm rep}$ indexes
independent replications or splits, and $i=1,\ldots,n_{{\rm test},r}$ indexes
test points\revb{. Simulations~1B and~3} have one target per replication.
Subscripts $r,i$ indicate the corresponding realization of an existing
quantity. Write $\bar Z=n_{\rm rep}^{-1}\sum_r Z_r$ and
$s_Z^2=(n_{\rm rep}-1)^{-1}\sum_r(Z_r-\bar Z)^2$ for any replication-level
summary $Z_r$. Except where a quantile, SD, ratio, or conditional mean is
specified, table entries average these summaries across replications.
For \revb{Simulation~2 and the California Housing analysis}, pointwise quantities are first averaged over test points.
Smaller size or loss is preferable only subject to adequate coverage\revb{.
Weight-concentration} diagnostics have no universal preferred direction.

\begingroup
\small
\setlength{\tabcolsep}{4pt}
\renewcommand{\arraystretch}{1.18}
\setlength{\LTleft}{0pt}
\setlength{\LTright}{0pt}
\def\theHtable{notation}%
\addtocounter{table}{-1}
\begin{longtable}{@{}p{0.18\textwidth}p{0.47\textwidth}p{0.30\textwidth}@{}}
\toprule
\textbf{Notation} & \textbf{Definition or reported formula} & \textbf{Interpretation} \\
\midrule
\endhead
\midrule\multicolumn{3}{r}{\emph{Continued on the next page}}\\
\endfoot
\bottomrule
\endlastfoot
{\raggedright Coverage\revb{,} CR\par}
& {\raggedright $\mathrm{CR}_r=n_{{\rm test},r}^{-1}\sum_i\ind{\text{target}_{ri}\in\cset_{ri}(B)}$\revb{. Report} $\overline{\mathrm{CR}}$.\par}
& {\raggedright Target inclusion frequency\revb{. Compare} with $1-\alpha$, rather than minimize.\par} \\
\addlinespace
{\raggedright $L$\revb{,} size\revb{,} AL\revb{,} average length\par}
& {\raggedright $L=\lambda\{\cset(B)\}=\sum_m\lambda(S_m)B_m$ \revb{and} $\mathrm{AL}_r=n_{{\rm test},r}^{-1}\sum_i L_{ri}$.\par}
& {\raggedright Total included length, not the span of the convex hull\revb{. Unit-width} atom count in \revb{Simulation}~1B.\par} \\
\addlinespace
{\raggedright ML\par}
& {\raggedright $\mathrm{ML}_r=\operatorname{median}_i L_{ri}$\revb{. Report} $\overline{\mathrm{ML}}$.\par}
& {\raggedright Mean of within-split median lengths, not a median pooled across splits. External-baseline rows also average over their auxiliary draws.\par} \\
\addlinespace
{\raggedright Exact $\mab E[L]$\revb{,} $\mab E$[AL]\par}
& {\raggedright $\mab E\{L\mid\mal H,\cset_{1:K}\}=\sum_m\lambda(S_m)p_m$\revb{. Average} over test points, when present, then replications.\par}
& {\raggedright Integrates out the auxiliary coupling draw\revb{. Identical} for matched marginals.\par} \\
\addlinespace
{\raggedright $\mab E$[CR]\par}
& {\raggedright $\sum_k w_k\ind{\text{target}\in\cset_k}$, averaged over test points and replications.\par}
& {\raggedright Analytic conditional coverage under the auxiliary draw\revb{. Still} varies with fitted data.\par} \\
\addlinespace
{\raggedright Size diff.\par}
& {\raggedright $\overline{L_r-\sum_m\lambda(S_{rm})p_{rm}}$, with SE computed from the paired differences.\par}
& {\raggedright Monte Carlo discrepancy from exact expected size\revb{. Should} be near zero.\par} \\
\addlinespace
{\raggedright SD($L$)\revb{,} SD(size)\par}
& {\raggedright $s_L$ across realized aggregate sizes in \revb{Simulation}~1B.\par}
& {\raggedright Dispersion of realized size, not uncertainty in its estimated mean.\par} \\
\addlinespace
{\raggedright $q_{.05}$--$q_{.95}$\par}
& {\raggedright Empirical 5th and 95th percentiles of $\{L_r\}$ in the full \revb{Simulation}~1B table.\par}
& {\raggedright Central 90\% range of realized sizes\revb{. Not} a confidence interval for mean size.\par} \\
\addlinespace
{\raggedright $P_0$\revb{,} Empty rate\par}
& {\raggedright $P_0=\Pr(L=0)$, estimated by the mean of $\ind{L=0}$.\par}
& {\raggedright Frequency of zero-size aggregates, recorded as empty in the simulations.\par} \\
\addlinespace
{\raggedright $\mab E[L\mid L>0]$\revb{,} Components $\mid L>0$\par}
& {\raggedright $\displaystyle\frac{\sum_r Z_r\ind{L_r>0}}{\sum_r\ind{L_r>0}}$, for $Z_r=L_r$ or $N_{{\rm cc},r}$.\par}
& {\raggedright Size or fragmentation conditional on positive size\revb{. Excludes} empty realizations.\par} \\
\addlinespace
{\raggedright $N_{\rm cc}$\revb{,} Components\revb{,} \# components\par}
& {\raggedright $\#\{\text{connected components of }\cset(B)\}$\revb{,} zero for the empty set\revb{. Report} its mean.\par}
& {\raggedright Fragmentation. Unconditional means can be below one because empty sets count as zero.\par} \\
\addlinespace
{\raggedright $N_{\rm bd}$\revb{,} Boundary changes\par}
& {\raggedright $\mathrm{TV}(B)=\sum_{m=1}^{M-1}|B_{m+1}-B_m|$\revb{. Report} its mean.\par}
& {\raggedright Changes between adjacent atom indicators\revb{. Exterior} boundaries are not added, so this need not equal $2N_{\rm cc}$.\par} \\
\addlinespace
{\raggedright $\Psi_g$\par}
& {\raggedright $\Psi_g(B)=\max_{m:B_m=1}g_m$, with $\Psi_g(0)=0$\revb{. Report} its mean. The severity $g_m$ is specified above.\par}
& {\raggedright Worst included atom severity. Smaller values limit the most extreme included points relative to the specified reference and scale.\par} \\
\addlinespace
{\raggedright RL (\revb{California Housing})\par}
& {\raggedright $\displaystyle\overline{\mathrm{AL}_r/\mathrm{AL}_{r,\text{Uniform-CT}}}$.\par}
& {\raggedright Mean of splitwise length ratios to Uniform-CT\revb{. Below} one means shorter on average in relative terms.\par} \\
\addlinespace
{\raggedright RL (\revb{Simulation~3})\par}
& {\raggedright $\displaystyle\overline{\mathrm{AL}}/\overline{\mathrm{AL}_{\text{Uniform-CT}}}$.\par}
& {\raggedright Ratio of mean lengths, rather than mean of ratios. Its SE accounts for the paired denominator.\par} \\
\addlinespace
{\raggedright Relative expected length (tuning grid)\par}
& {\raggedright $\displaystyle\overline{\frac{\sum_k w_{rk}(\kappa)\ell_{rk}}{K^{-1}\sum_k\ell_{rk}}}$, where $\ell_{rk}$ is the true size in \revb{Simulation}~1A or analytic expected base length in the other \revb{studies}.\par}
& {\raggedright Per-replication normalization by uniform weighting before averaging\revb{. Removes} coupling-draw noise.\par} \\
\addlinespace
{\raggedright $R(w)$\revb{,} Gibbs / pilot argmin \revb{excess expected size}\par}
& {\raggedright $R(w)=\sum_k w_k\ell_k-\min_j\ell_j$\revb{. Here} \revb{$R_{\rm Gibbs}$ and $R_{\rm argmin}$} use Gibbs and pilot-argmin weights, respectively.\par}
& {\raggedright Excess expected size over the oracle candidate in \revb{Simulation}~1A\revb{. Smaller} is better.\par} \\
\addlinespace
{\raggedright \revb{$R_{\rm Gibbs}$, $R_{\rm argmin}$ columns}\newline \revb{$\mathrm{SD}_{\rm Gibbs}$, $\mathrm{SD}_{\rm argmin}$}\newline \revb{$q_{.95}^{\rm Gibbs}$, $q_{.95}^{\rm argmin}$}\par}
& {\raggedright For \revb{$j\in\{{\rm Gibbs},{\rm argmin}\}$: the mean, the standard deviation} and the empirical 95th percentile of $\{R_{j,r}\}$ \revb{over the replications $r$}, respectively.\par}
& {\raggedright Mean, dispersion, and upper tail \revb{of the excess expected size} across replications.\par} \\
\addlinespace
{\raggedright SD ratio\revb{,} Gibbs / pilot argmin $q_{.95}$\par}
& {\raggedright SD ratio is \revb{$\mathrm{SD}_{\rm Gibbs}/\mathrm{SD}_{\rm argmin}$}. In the fitted-design comparison, use replication-level analytic expected length in place of \revb{the excess expected size} for both SDs and quantiles.\par}
& {\raggedright Ratio below one means Gibbs is less variable\revb{. The} quantile concerns \revb{the excess expected size} or analytic length as indicated by the table.\par} \\
\addlinespace
{\raggedright $\Delta R$\revb{,} $\Delta$AL\revb{,} other $\Delta$ columns\par}
& {\raggedright $\bar Z_{\text{first}}-\bar Z_{\text{reference}}$, with paired SE $s_{Z_{\text{first}}-Z_{\text{reference}}}/\sqrt{n_{\rm rep}}$.\par}
& {\raggedright Gibbs minus argmin for weighting comparisons\revb{. Comparator} minus CT for coupling comparisons. Negative size/loss differences favour the first method.\par} \\
\addlinespace
{\raggedright SE\revb{,} mean (SE)\par}
& {\raggedright $\mathrm{SE}(\bar Z)=s_Z/\sqrt{n_{\rm rep}}$. For \revb{Simulation~3} RL, use $s_V/\sqrt{n_{\rm rep}}$, where $V_r=(\mathrm{AL}_r-\mathrm{RL}\,\mathrm{AL}_{r,\text{Uniform-CT}})/\overline{\mathrm{AL}_{\text{Uniform-CT}}}$.\par}
& {\raggedright Monte Carlo uncertainty across independent replications or splits, not across test points or auxiliary draws.\par} \\
\addlinespace
{\raggedright $H(w)$\par}
& {\raggedright $H(w)=-\sum_k w_k\log w_k$, with $0\log0=0$\revb{. Report} its replication mean.\par}
& {\raggedright Weight entropy using natural logs: zero for a point mass and $\log K$ for uniform weights.\par} \\
\addlinespace
{\raggedright $N_{\rm eff}$\revb{,} Eff.\ support\par}
& {\raggedright $N_{\rm eff}=\exp\{H(w)\}$\revb{. The} column reports $\overline{\exp\{H(w_r)\}}$.\par}
& {\raggedright Entropy-based effective number of candidates, from 1 to $K$\revb{. Exponentiation} precedes averaging.\par} \\
\addlinespace
{\raggedright Top weight\newline (SD)\par}
& {\raggedright Mean and sample SD of $\{\max_k w_{rk}\}_r$.\par}
& {\raggedright Concentration on the largest-weight candidate\revb{. Parentheses} here denote SD, not SE.\par} \\
\addlinespace
{\raggedright Top-candidate acc., Gibbs / pilot argmin\par}
& {\raggedright Mean of $\ind{\arg\max_k w_k=k^\star}$ for each rule, using the stated deterministic tie-breaking.\par}
& {\raggedright Probability that the top-weight or selected candidate is the oracle\revb{. Does} not assess the full weight vector.\par} \\
\addlinespace
{\raggedright $\Pr(R_{\rm Gibbs}\leq R_{\rm argmin})$\par}
& {\raggedright Mean of \revb{$\ind{R_{\rm Gibbs}\leq R_{\rm argmin}}$} across paired replications.\par}
& {\raggedright Frequency with which Gibbs has no larger \revb{excess expected size. A} different criterion from \revb{its mean}.\par} \\
\addlinespace
{\raggedright Oracle weight\revb{,} Near-oracle mass\par}
& {\raggedright $w_R$ and $\sum_{k:|k-R|\leq1}w_k$, respectively, averaged across replications in \revb{Simulation~3}.\par}
& {\raggedright Weight assigned to the oracle study and its immediate neighbours\revb{. Here} $R$ remains the latent regime index.\par} \\
\end{longtable}
\endgroup

In the \revb{sensitivity table for Simulation~1A}, each displayed SD ratio, quantile, or mean
is itself averaged over the six noise--scale cells\revb{. It} is not recomputed from
pooled observations. Its paired-difference SE is
$\sqrt{\sum_{c=1}^{6}\mathrm{SE}_c^2}/6$.
The existing design labels are unchanged: scalar $B$ denotes pilot size
(distinct from the atom indicators $B_m$), $\kappa$ the Gibbs multiplier,
$\Delta$ the size gap \revb{between neighbouring candidates}, $n$ final-sample size, and $\rho$ dependence
or CT-mixture probability as specified by the \revb{study}. In \revb{Simulation~3},
$R$ is the oracle study index and $\gamma$ controls efficiency heterogeneity.

\paragraph{Bold entries.}
All tables follow the convention of Section~\ref{sec:experiments}: the best
entry of each column is in bold, where coverage is best when closest to the
nominal level $1-\alpha$ and every other reported quantity is best when
smallest\revb{. Comparisons} are made within each scenario block\revb{,} and all ties at the
displayed precision are bolded.  Columns reporting paired differences, ratios,
ranges, or diagnostics (such as $N_{\rm eff}$, $H(w)$, selection accuracy, or
the oracle weight) are not bolded, and rows that are not validity-preserving
implementable procedures (\textsc{Naive-Min}, the Best-Single oracle, and the
base-procedure average) are excluded from the comparison.  In the paired
Gibbs-versus-argmin tables and in tables whose columns are methods
(Tables~\ref{tab:temperature-fixed-grid}, \ref{tab:exp4-gamma}, and
\ref{tab:exp4-rho-n}), the comparison is made within each row.

\subsection{Choosing the Gibbs tuning parameter}
\label{app:gibbs-tuning-guidance}

The parametrization \revb{of the numerical studies} in \eqref{eq:exp-gibbs-implementation} writes
$\xi(\kappa)=\kappa/\operatorname{median}_j\widehat\ell_j$, making $\kappa$
dimensionless and invariant to a common rescaling of the size measure.  Its
magnitude also has a direct odds interpretation:
\[
 \frac{w_a(\kappa)}{w_b(\kappa)}
 =\exp\left\{\kappa
 \frac{\widehat\ell_b-\widehat\ell_a}
 {\operatorname{median}_j\widehat\ell_j}\right\}.
\]
Thus $\kappa=20$ gives odds about $2.7{:}1$ for a 5\% pilot-size advantage and
about $7.4{:}1$ for a 10\% advantage.  The reported default $\kappa=20$ was
fixed before evaluation and is not claimed to be theoretically optimal.

We evaluated the pre-specified grid $\kappa\in\{0,1,2,5,10,20,50\}$ across
\revb{the three simulations and the California Housing analysis}.  Table~\ref{tab:temperature-fixed-grid} reports six canonical
settings.  Raising $\kappa$ from 20 to 50 changes relative expected length by
only 0.4--1.1 percentage points, while the effective support size at
$\kappa=20$ ranges from 1.19 to 3.59\revb{. The} reported conclusions are therefore
not driven by an isolated tuning value.

\begin{table}[H]
\centering\small
\caption{Relative-length sensitivity over the complete pre-specified multiplier grid. Each entry is normalized by the corresponding Uniform-weight expected length.}
\label{tab:temperature-fixed-grid}
\begin{tabular}{lrrrrrrr}
\hline
Scenario & 0 & 1 & 2 & 5 & 10 & 20 & 50 \\
\hline
\revb{Simulation~1A: all cells} & 1.000 & 0.995 & 0.989 & 0.975 & 0.959 & 0.946 & \textbf{0.940} \\
\revb{Simulation}~2: Contaminated & 1.000 & 0.996 & 0.992 & 0.984 & 0.974 & 0.963 & \textbf{0.954} \\
\revb{Simulation}~2: Gaussian & 1.000 & 0.986 & 0.974 & 0.944 & 0.918 & 0.904 & \textbf{0.901} \\
\revb{Simulation}~2: $t_3$ & 1.000 & 0.978 & 0.957 & 0.913 & 0.882 & 0.869 & \textbf{0.864} \\
California Housing & 1.000 & 0.987 & 0.975 & 0.944 & 0.910 & 0.885 & \textbf{0.873} \\
\revb{Simulation~3}: $B=50$, $\gamma=0.25$ & 1.000 & 0.838 & 0.704 & 0.494 & 0.397 & 0.360 & \textbf{0.353} \\
\hline
\end{tabular}
\end{table}

As an honest adaptive alternative, we also used five-fold cross-validation
entirely within the pilot or weight sample: for each fold, weights are fitted on
the other folds and scored by held-out estimated size, and the smallest
$\kappa$ within one standard error of the minimum score is selected before
recomputing weights on the full pilot sample.  The selected multiplier and
final weights remain measurable with respect to the honest pilot sigma-field.
Across the \revb{cells of Simulation~1A} the selected $\kappa$ has median 1 and interquartile
range $[0,20]$\revb{. The} median is 20 in all three \revb{Simulation}~2 noise settings and
50 in \revb{the California Housing analysis and Simulation~3}.  In the homogeneous $\gamma=0$ setting of
\revb{Simulation~3}, 99.6\% of replications select $\kappa=0$.  Fixed-$20$, fixed-$50$,
and pilot-adaptive coverage estimates range from 0.893 to 0.903, with no
systematic trend as concentration increases.  These results support
$\kappa=20$ as a simple pre-specified default and pilot-only tuning as a fully
honest alternative when adaptation is desired.

\subsection{Design of \revb{Simulation} 1A: \revb{candidates of similar size}}
\label{app:data-generation}

This \revb{simulation} isolates the effect of estimating the aggregation weights.
For replication $r$, draw an oracle candidate
$k_r^\star\sim\operatorname{Unif}\{1,\ldots,K\}$ and set
\[
 \ell_{rk}=1+\Delta\,\revb{\min\{|k-k_r^\star|,K-|k-k_r^\star|\}},\qquad K=10.
\]
Thus candidates close to $k_r^\star$ have similar expected sizes, with $\Delta$
controlling the separation between them.  To study marginal design without
additional coupling noise, we work directly with the expected-size vector
$\ell_r$.  Its pilot estimate is
\[
 \widehat\ell_{rk}
 =\max\{\ell_{rk}+\sigma_k\bar\varepsilon_{rk},10^{-6}\}.
\]
The homogeneous design uses $\sigma_k=0.50$, and the procedure-specific scale
design uses
\[
 \sigma_k=0.50\left\{0.65+0.70\frac{k-1}{K-1}\right\}.
\]
For Gaussian pilot noise,
$\bar\varepsilon_{rk}\sim N(0,1/B)$.  For scaled-$t_3$ noise, it is the mean
of $B$ independent $t_3/\sqrt3$ variables.  Under contamination, it is the
mean of $B$ independent draws that are $N(0,1)$ with probability $0.9$ and
$N(0,25)$ otherwise.

The simulation crosses
$\Delta\in\{0.01,0.03,0.10\}$,
$B\in\{10,25,50,100\}$, the three pilot-noise laws, and the two scale
patterns.  We evaluate the Gibbs multipliers
$\kappa\in\{0,1,2,5,10,20,50\}$.  The main comparison uses
$\kappa=20$, fixed before the evaluation simulations were run.
Development and evaluation use disjoint random-number streams.  Each
evaluation cell contains $50{,}000$ replications, and the estimand is
\[
 R_r(w)=\sum_{k=1}^K w_{rk}\ell_{rk}-\min_j\ell_{rj}.
\]

\subsection{Design of \revb{Simulation} 1B: multi-component known sets}
\label{app:exp1b-design}

This \revb{simulation} is designed to make coupling effects visible.  Let $M=41$ and
index the ordered unit-width atoms by $m\in\{0,\ldots,M-1\}$, with target atom
$t=(M-1)/2=20$.  \revb{Atom $m$ is the interval $S_m=[m,m+1)$ of $\mal Y=[0,M)$, the target $\theta$ lies in $S_t$, and a set of indices stands for the union of the corresponding atoms.}  For integers $a\leq b$, write
\[
 \mathcal B(a,b)=
 \{m:\max(0,a)\leq m\leq\min(M-1,b)\}.
\]
For an integer $x$, write $[x]_s$ for its remainder upon division by $s$.
For candidate $k\in\{1,\ldots,K\}$, define
\[
 a_k=3+[2(k-1)]_8,\qquad
 b_k=M-5-[3(k-1)]_9,\qquad
 h_k=[k-1]_2,
\]
and the two peripheral blocks
\[
 A_k=\mathcal B(a_k-h_k,a_k+1)
 \cup\mathcal B(b_k-1,b_k+h_k).
\]
Let $q_k=t+7+[k-1]_5$.  The target-containing and target-excluding configurations are
\begin{align*}
 C_k^{(1)}
 &=A_k\cup
   \mathcal B(t-1-h_k,t+1+[k-1]_3),\\
 C_k^{(0)}
 &=\left[A_k\cup
   \mathcal B(q_k-1-h_k,q_k+1+[k-1]_3)\right]
   \setminus\{t\}.
\end{align*}
Thus every target-containing configuration contains the target atom, every target-excluding configuration
omits it, and both are unions of multiple blocks.  In each replication, draw
a Bernoulli vector $Z=(Z_1,\ldots,Z_K)$ and return
$\cset_k=C_k^{(Z_k)}$.  Every regime below satisfies
$\Pr(Z_k=1)=0.9$:
\begin{enumerate}
\item \revb{Independent} $\operatorname{Bernoulli}(0.9)$ indicators\revb{.}
\item \revb{One} common $\operatorname{Bernoulli}(0.9)$ shock shared by all candidate procedures\revb{.}
\item \revb{One} uniformly chosen target-excluding configuration and target-containing configurations for all other candidates, using
      $\alpha=1/K=0.1$\revb{.}
\item \revb{Independent} $\operatorname{Bernoulli}(0.9)$ shocks shared within the
      adjacent pairs $(1,2),(3,4),\ldots,(9,10)$.
\end{enumerate}

We use either uniform or Gibbs weights.  For Gibbs weighting, the reference
size for candidate $k$ is the average size of its target-containing and target-excluding configurations,
\[
 \ell_k^0=
 \frac{|C_k^{(1)}|+|C_k^{(0)}|}{2},
\]
and the pilot estimate is
\[
 \widehat\ell_k=\ell_k^0+
 \frac{\tau_k}{\sqrt B}E_k,\qquad
 E_k\stackrel{\rm iid}{\sim}N(0,1),\qquad
 \tau_k=0.20\left\{0.70+0.60\frac{k-1}{K-1}\right\},
\]
with $B=25$, the pilot sample size used to estimate candidate sizes within
each replication.  We then compute the weights using
\eqref{eq:exp-gibbs-implementation}.  The reference size $\ell_k^0$ is a
$50/50$ proxy rather than the expected size
$0.9|C_k^{(1)}|+0.1|C_k^{(0)}|$\revb{. This} choice does not affect validity, and
its effect on efficiency is quantified in
Section~\ref{app:exp1b-pilot-information}.

Each row of main-text Table~\ref{tab:exp1-fixed-marginal-couplings} and
Table~\ref{tab:exp1-fixed-marginal-couplings-full} is based on
$100{,}000$ Monte Carlo replications under the independent Bernoulli regime.
Within each replication, the couplings share the same realized candidate sets
and, for each weighting rule, the same weights and atomwise marginals\revb{. Each}
coupling uses one fresh auxiliary draw to generate an aggregated set.
The other dependence regimes likewise use $100{,}000$ replications per
weighting rule.

\subsection{Design of \revb{Simulation} 2: synthetic split-conformal regression}\label{subsec:exp2}

For each replication, generate $n=2500$ independent observations in
dimension $d=10$ according to
\begin{align*}
 X&\sim\operatorname{Unif}([-1,1]^{10}),\\
 f(X)&=2\sin(\pi X_1)+X_2^2+X_3,\\
 \sigma(X)&=0.3+0.7\ind{X_1>0}+0.5|X_2|,\\
 Y&=f(X)+\sigma(X)\varepsilon.
\end{align*}
Only the first three coordinates enter the signal or noise scale\revb{. The} other
seven are noise features available to every estimator.  The error is standard
Gaussian, $t_3/\sqrt3$, or
$0.9N(0,1)+0.1N(0,100)$.  Each noise setting uses $100$ independent
replications and nominal miscoverage $\alpha=0.10$.

Each replication is randomly partitioned as
\[
 (D_{\rm tr},D_w,D_{\rm cal},D_{\rm test})
 \quad\text{with proportions}\quad
 (0.50,0.15,0.15,0.20).
\]
The five training-split regression estimators and their fixed specifications are \revb{as follows.}
\begin{enumerate}
\item \revb{Standardized} ridge regression with penalty $1$\revb{.}
\item \revb{Random-forest} regression with $150$ trees and minimum leaf size $5$\revb{.}
\item \revb{Squared-error} gradient boosting with $250$ trees, learning rate $0.05$,
      and depth $3$\revb{.}
\item \revb{Standardized} $30$-nearest-neighbour regression with distance weights\revb{.}
\item \revb{Lower} and upper quantile gradient-boosting regressors at
      $\alpha/2$ and $1-\alpha/2$, each with $250$ trees and depth $3$.
\end{enumerate}
All unspecified estimator options use the scikit-learn defaults in the released
environment, and all stochastic estimators use the recorded replication seed.

The first four estimators use absolute-residual split conformalization.  If
$\widehat\mu_k$ is a fitted centre and $D$ is a calibration sample, let
\[
 q_k(D)=\text{the }\left\lceil(|D|+1)(1-\alpha)\right\rceil
 \text{th smallest value of }
 \{|Y_i-\widehat\mu_k(X_i)|:i\in D\}.
\]
Their interval is
$[\widehat\mu_k(x)-q_k(D),\widehat\mu_k(x)+q_k(D)]$.
For the quantile estimator, the conformity score is
$\max\{\widehat q_{\alpha/2}(X_i)-Y_i,
Y_i-\widehat q_{1-\alpha/2}(X_i)\}$, and its corresponding empirical
quantile expands both fitted endpoints.

Each fitted estimator is first calibrated on $D_w$, and
$\widehat\ell_k$ is the average length of these pilot intervals evaluated on
$D_w$.  This pilot calibration is used only for weight construction.  After
the weights are fixed, every estimator is recalibrated from scratch on
$D_{\rm cal}$, and the resulting intervals are evaluated on $D_{\rm test}$.
There is no cross-fitting within $D_w$\revb{. Honesty} follows from the separation of
the weight and final calibration samples.

\subsection{Design of \revb{the} California Housing \revb{analysis}}

We load the StatLib California Housing data through scikit-learn
\citep{Pace1997SparseSA}.  The data contain $20{,}640$ 1990 census block
groups, eight numeric predictors, no missing values, and median house value in
units of \$100,000.  We use every observation.  For each of $100$ random
splits, the response mean and standard deviation are estimated on
$D_{\rm tr}$ and used to standardize the responses in all four splits.  The
collection of regression estimators, split proportions, weight construction, final calibration,
and test evaluation are otherwise identical to \revb{Simulation}~2.  The target is
the held-out response\revb{. There} is no simulated regression function in this
\revb{analysis}.

\subsection{Further results for \revb{Simulation} 1A: marginal-design sensitivity}

\begin{table}[H]
\centering
\scriptsize
\setlength{\tabcolsep}{3.4pt}
\caption{\revb{Simulation~1A: sensitivity} over the complete pre-specified gap and pilot-size grid. Each row averages the Gaussian, scaled-$t_3$, and contaminated pilot laws under both homogeneous and procedure-specific scales (six cells\revb{, with} $50{,}000$ fresh replications per cell). The displayed Gibbs rule has frozen multiplier $\kappa=20$.}
\label{tab:exp1-near-tie-sensitivity}
\begin{adjustbox}{max width=\textwidth}
\begin{tabular}{cccccccc}
\hline
$\Delta$ & $B$ & \revb{$R_{\rm Gibbs}$} & \revb{$R_{\rm argmin}$} & $\Delta R$ (SE) & SD ratio & Gibbs $q_{.95}$ & Pilot argmin $q_{.95}$ \\
\hline
0.01 & 10 & 0.0231 & \textbf{0.0230} & 0.0002 (0.00001) & 0.76 & \textbf{0.0420} & 0.0500 \\
0.01 & 25 & 0.0224 & \textbf{0.0219} & 0.0005 (0.00001) & 0.64 & \textbf{0.0382} & 0.0500 \\
0.01 & 50 & 0.0219 & \textbf{0.0207} & 0.0012 (0.00002) & 0.53 & \textbf{0.0347} & 0.0500 \\
0.01 & 100 & 0.0214 & \textbf{0.0190} & 0.0024 (0.00002) & 0.41 & \textbf{0.0312} & 0.0433 \\
0.03 & 10 & 0.0591 & \textbf{0.0577} & 0.0015 (0.00003) & 0.76 & \textbf{0.1157} & 0.1300 \\
0.03 & 25 & 0.0533 & \textbf{0.0490} & 0.0044 (0.00004) & 0.64 & \textbf{0.0987} & 0.1200 \\
0.03 & 50 & 0.0493 & \textbf{0.0408} & 0.0085 (0.00004) & 0.55 & \textbf{0.0849} & 0.1100 \\
0.03 & 100 & 0.0460 & \textbf{0.0317} & 0.0143 (0.00004) & 0.48 & \textbf{0.0715} & 0.1000 \\
0.10 & 10 & 0.1111 & \textbf{0.1018} & 0.0093 (0.00009) & 0.76 & \textbf{0.2606} & 0.3167 \\
0.10 & 25 & 0.0820 & \textbf{0.0642} & 0.0178 (0.00008) & 0.70 & \textbf{0.1829} & 0.2333 \\
0.10 & 50 & 0.0662 & \textbf{0.0410} & 0.0252 (0.00007) & 0.66 & 0.1360 & \textbf{0.1333} \\
0.10 & 100 & 0.0560 & \textbf{0.0233} & 0.0327 (0.00006) & 0.67 & \textbf{0.1069} & 0.1333 \\
\hline
\end{tabular}
\end{adjustbox}
\end{table}

The complete grid shows that smoothing is most useful when the candidate sizes
are close and the pilot ranking is noisy.  As the pilot becomes more reliable,
the cost of smoothing \revb{in mean excess expected size} becomes more apparent, and the upper-tail
advantage need not persist.  These results reinforce the trade-off described
in the main text.

\begin{table}[H]
\centering
\scriptsize
\setlength{\tabcolsep}{3.3pt}
\caption{Weight and selection stability for the main \revb{cells of Simulation~1A}. Accuracy is the probability that the largest-weight candidate is the oracle\revb{. Here} $H(w)$ is \revb{the entropy $-\sum_k w_k\log w_k$ of the Gibbs weights, $N_{\rm eff}$ is the mean of $\exp\{H(w)\}$ over the replications, the effective number of candidates under the Gibbs weights,} and top weight is reported as mean (SD).}
\label{tab:exp1-weight-stability}
\begin{adjustbox}{max width=\textwidth}
\begin{tabular}{llcccccc}
\hline
Pilot noise & $B$ & Top-candidate acc., Gibbs/pilot argmin & $H(w)$ & \revb{$N_{\rm eff}$} & Top weight (SD) & $\Pr(R_{\rm Gibbs}\le R_{\rm argmin})$ & Mean $\Delta R$ \\
\hline
Gaussian & 10 & 0.187/0.187 & 0.884 & 2.711 & 0.684 (0.211) & 0.435 & 0.0016 \\
Gaussian & 25 & 0.252/0.252 & 1.271 & 3.898 & 0.556 (0.199) & 0.367 & 0.0052 \\
$t_3$ & 10 & 0.195/0.195 & 0.929 & 2.883 & 0.672 (0.221) & 0.437 & 0.0019 \\
$t_3$ & 25 & 0.256/0.256 & 1.295 & 4.033 & 0.549 (0.207) & 0.365 & 0.0057 \\
Contaminated & 10 & 0.144/0.144 & 0.479 & 1.801 & 0.822 (0.195) & 0.477 & 0.0003 \\
Contaminated & 25 & 0.175/0.175 & 0.766 & 2.430 & 0.724 (0.213) & 0.454 & 0.0011 \\
\hline
\end{tabular}
\end{adjustbox}
\end{table}

Table~\ref{tab:exp1-weight-stability} helps explain this pattern.  Gibbs
distributes weight across several plausible candidates, whereas the pilot argmin
places unit mass on a single candidate.  For Gibbs, selection accuracy records only whether
the largest weight falls on the oracle\revb{. The excess expected size} uses the full weight vector and
is therefore the more relevant efficiency criterion.

\subsection{Further results for \revb{Simulation} 1B: dependence sensitivity}

The full set of summaries corresponding to main-text Table~\ref{tab:exp1-fixed-marginal-couplings} is given first.

\begin{table}[H]
\centering
\scriptsize
\setlength{\tabcolsep}{2.7pt}
\caption{Full fixed-marginal results for \revb{Simulation}~1B. CR is realized coverage, $L=\lambda\{\cset(B)\}$, Size diff. is empirical mean size minus exact $\mab E[L]$, and $\Psi_g$ is robust-envelope loss.}
\label{tab:exp1-fixed-marginal-couplings-full}
\begin{adjustbox}{max width=\textwidth}
\begin{tabular}{lccccccccccc}
\hline
Method & CR & Exact $\mab E$[$L$] & Size diff. (SE) & SD($L$) & $q_{.05}$--$q_{.95}$ & Empty rate & $\mab E$[$L\mid L>0$] & Components & Components $\mid L>0$ & Boundary changes & $\Psi_g$ \\
\hline
RAhW-\textsc{Uniform-Sel} & 0.901 & 9.320 & 0.004 (0.005) & 1.664 & 7.000--12.000 & \textbf{0.000} & 9.324 & 2.950 & 2.950 & 5.901 & 0.800 \\
RAhW-\textsc{Uniform-CT} & 0.901 & 9.320 & 0.023 (0.027) & 8.419 & 0.000--24.000 & 0.098 & 10.363 & \textbf{2.436} & \textbf{2.701} & \textbf{4.872} & \textbf{0.511} \\
RAhW-\textsc{Gibbs-Sel} & 0.899 & \textbf{7.373} & -0.002 (0.002) & 0.650 & 7.000--9.000 & \textbf{0.000} & 7.371 & 2.962 & 2.962 & 5.924 & 0.828 \\
RAhW-\textsc{Gibbs-CT} & 0.902 & \textbf{7.373} & 0.022 (0.015) & 4.717 & 0.000--15.000 & 0.089 & 8.116 & 2.961 & 3.250 & 5.922 & 0.575 \\
RAhW-\textsc{Gibbs-GC} & 0.901 & \textbf{7.373} & 0.010 (0.006) & 1.973 & 4.000--11.000 & \textbf{0.000} & 7.385 & 3.814 & 3.815 & 7.628 & 0.817 \\
RAhW-\textsc{Gibbs-Ind} & 0.901 & \textbf{7.373} & -0.007 (0.005) & 1.615 & 5.000--10.000 & \textbf{0.000} & \textbf{7.367} & 4.240 & 4.240 & 8.479 & 0.827 \\
RAhW-\textsc{Gibbs-Bal} & \textbf{0.900} & \textbf{7.373} & -0.003 (0.002) & \textbf{0.521} & 7.000--8.000 & \textbf{0.000} & 7.370 & 4.304 & 4.304 & 8.608 & 0.830 \\
RAhW-\textsc{Gibbs-MinE} & \textbf{0.900} & \textbf{7.373} & -0.000 (0.002) & \textbf{0.521} & 7.000--8.000 & \textbf{0.000} & 7.373 & 4.927 & 4.927 & 9.854 & 0.833 \\
\hline
\end{tabular}
\end{adjustbox}
\end{table}

\begin{table}[H]
\centering
\scriptsize
\setlength{\tabcolsep}{3.2pt}
\caption{Dependence sensitivity for Selector versus \textsc{CT}. Column names follow the main-table metric family\revb{. All} differences are Selector minus \textsc{CT}. Negative differences favour Selector and positive differences favour \textsc{CT} for loss or geometry metrics. Each row uses $100{,}000$ replications and matched atomwise marginals.}
\label{tab:exp1-dependence-sensitivity}
\begin{adjustbox}{max width=\textwidth}
\begin{tabular}{llcccccc}
\hline
Weight design & Failure dependence & CR, Sel./CT & SD(size), Sel./CT & $\Delta$ empty rate & $\Delta$ components & $\Delta$ boundary changes & $\Delta\Psi_g$ \\
\hline
Uniform & Independent & 0.901/0.901 & \textbf{1.664}/8.419 & -0.098 & 0.514 & 1.029 & 0.289 \\
Uniform & Common shock & 0.901/0.901 & \textbf{1.665}/7.680 & -0.020 & 0.519 & 1.038 & 0.277 \\
Uniform & Exactly one failure & 0.900/0.900 & \textbf{1.669}/8.423 & -0.100 & 0.522 & 1.043 & 0.292 \\
Uniform & Block dependent & 0.900/0.900 & \textbf{1.666}/8.387 & -0.098 & 0.523 & 1.046 & 0.289 \\
Gibbs ($\kappa=20$) & Independent & \textbf{0.899}/0.902 & \textbf{0.650}/4.717 & -0.089 & 0.001 & 0.001 & 0.253 \\
Gibbs ($\kappa=20$) & Common shock & 0.901/0.901 & \textbf{0.651}/4.243 & -0.033 & 0.032 & 0.064 & 0.250 \\
Gibbs ($\kappa=20$) & Exactly one failure & \textbf{0.900}/0.901 & \textbf{0.651}/4.747 & -0.098 & 0.005 & 0.010 & 0.255 \\
Gibbs ($\kappa=20$) & Block dependent & \textbf{0.900}/0.899 & \textbf{0.652}/4.719 & -0.092 & 0.009 & 0.019 & 0.254 \\
\hline
\end{tabular}
\end{adjustbox}
\end{table}

The Selector--\textsc{CT} comparison is consistent across the four dependence
regimes.  Selector produces more stable sizes and avoids the empty
realizations that can occur under \textsc{CT}\revb{, which} performs at least
as well for the unconditional submodular losses.  Conditioning on a nonempty
set may reverse the ordering of the component counts because an empty set has
zero loss.  The robust-envelope comparison is less sensitive to this
convention.

For the independent-regime Gibbs setting used in the main fixed-marginal table,
we additionally interpolate between common threshold and MinEmpty by choosing
common threshold with probability $\rho\in\{0.25,0.50,0.75\}$ and MinEmpty
otherwise, independently of the data.  The mixture remains $p$-feasible.
Table~\ref{tab:exp1-emptyset-mixture} shows a monotone interpolation from zero
empty probability towards the common-threshold endpoint, accompanied by lower
fragmentation and robust-envelope loss as $\rho$ increases.  This is one
explicit feasible path through the coupling polytope, not the solution of the
empty-set-constrained minimum-loss problem.

\begin{table}[H]
\centering\small
\caption{CT--MinEmpty interpolation in \revb{Simulation}~1B.  The suffix is the probability (per cent) of choosing CT\revb{. All} rows use the same Gibbs marginals and have exact expected size $7.373$.}
\label{tab:exp1-emptyset-mixture}
\begin{tabular}{lrrrrr}
\hline
Method & SD($L$) & Empty rate & Components & Boundary changes & $\Psi_g$ \\
\hline
RAhW-\textsc{Gibbs-CT} & 4.717 & 0.089 & \textbf{2.961} & \textbf{5.922} & \textbf{0.575} \\
RAhW-\textsc{Gibbs-MinE} & \textbf{0.521} & \textbf{0.000} & 4.927 & 9.854 & 0.833 \\
RAhW-\textsc{Gibbs-CT-MinE-25} & 2.376 & 0.021 & 4.438 & 8.877 & 0.769 \\
RAhW-\textsc{Gibbs-CT-MinE-50} & 3.341 & 0.044 & 3.947 & 7.893 & 0.704 \\
RAhW-\textsc{Gibbs-CT-MinE-75} & 4.088 & 0.066 & 3.454 & 6.909 & 0.640 \\
\hline
\end{tabular}
\end{table}

\revn{\paragraph{Anchored common threshold and fixed-threshold level sets.}
To illustrate Propositions~\ref{prop:threshold-profile}
and~\ref{prop:anchored-ct}, we re-implemented the \revb{Simulation}~1B design from the
specification above (independent regime, $100{,}000$ replications, seed
$20261113$\revb{,} script \texttt{revision\_code/exp1b\_anchored\_ct.py}). The rows for
Sel, CT and MinE in Table~\ref{tab:exp1b-anchored} agree with those of
main-text Table~\ref{tab:exp1-fixed-marginal-couplings} to within Monte Carlo
error, which checks the re-implementation. The anchored set
$\cset^{\rm CT+}$ uses the same threshold draw as CT and returns the
highest-vote atoms when CT is empty. It is never empty\revb{. Its} exact expected size
exceeds the common value by $3.3\%$ under uniform weights and $3.0\%$ under
Gibbs weights, against average values of the bound $1/v_{\max}-1$ of $12\%$
and $13\%$\revb{. Its} coverage rises to $0.999$ and $0.963$, because the
highest-vote region usually contains the target. Its component count and
$\Psi_g$ exceed those of CT slightly, since CT earns zero loss on its empty
realizations, and are lower than those of CT conditional on a nonempty set
($2.70$ and $0.568$ under uniform weights, $3.24$ and $0.630$ under Gibbs
weights).}

\begin{table}[H]
\centering
\revncolor
\small
\caption{\revn{\revb{Simulation}~1B with the anchored common-threshold set (CT+).
Independent re-implementation, $100{,}000$ replications. $\mathbb E[L]$ is the
exact conditional expected size averaged over replications\revb{. The} Monte Carlo
standard errors are at most $0.001$ for coverage and $P_0$, $0.007$ for
$N_{\rm cc}$, $0.013$ for $N_{\rm bd}$ and $0.0012$ for $\Psi_g$.}}
\label{tab:exp1b-anchored}
\begin{tabular}{llccccccc}
\hline
Weight & Coupling & Coverage & $\mathbb E[L]$ & SD($L$) & $P_0$ & $N_{\rm cc}$ & $N_{\rm bd}$ & $\Psi_g$ \\
\hline
Uniform & Sel & 0.901 & 9.320 & 1.664 & 0.000 & 2.951 & 5.901 & 0.800 \\
Uniform & CT & 0.899 & 9.320 & 8.437 & 0.101 & 2.431 & 4.862 & 0.511 \\
Uniform & CT+ & 0.999 & 9.626 & 8.142 & 0.000 & 2.538 & 5.076 & 0.520 \\
Uniform & MinE & 0.901 & 9.320 & 0.468 & 0.000 & 6.925 & 13.850 & 0.819 \\
Gibbs & Sel & 0.899 & 7.373 & 0.652 & 0.000 & 2.962 & 5.924 & 0.827 \\
Gibbs & CT & 0.898 & 7.373 & 4.727 & 0.092 & 2.945 & 5.889 & 0.572 \\
Gibbs & CT+ & 0.963 & 7.597 & 4.425 & 0.000 & 3.037 & 6.073 & 0.597 \\
Gibbs & MinE & 0.900 & 7.373 & 0.521 & 0.000 & 4.924 & 9.849 & 0.833 \\
\hline
\end{tabular}
\end{table}

\revn{Table~\ref{tab:exp1b-level-sets} reports the deterministic level sets
$\cset_u=\{y:v(y)>u\}$ in the same replications. Their coverage is the profile
$\gamma(u)$ of Proposition~\ref{prop:threshold-profile}: it decreases in $u$,
averages to $0.90$ over $u\sim{\rm Unif}(0,1)$, and lies above the bound
$1-\alpha/(1-u)$ at every threshold examined. The weighted-majority set
$\cset_{1/2}$ has coverage $0.999$ under uniform weights and $0.971$ under
Gibbs weights, against the guaranteed level $0.80$, and is never empty in this
design. The guaranteed level of a fixed level set reaches $1-\alpha$ only as
$u\to0$, where $\cset_u$ is the union of the weighted candidates\revb{. Attaining}
the level $1-\alpha$ at the expected size $\sum_kw_k\lambda(\cset_k)$ is what
requires the random threshold.}

\begin{table}[H]
\centering
\revncolor
\small
\caption{\revn{\revb{Simulation}~1B: coverage, guaranteed level, mean size, empty rate
and mean number of components of the fixed-threshold level sets
$\cset_u=\{y:v(y)>u\}$. Same replications as
Table~\ref{tab:exp1b-anchored}\revb{. The} Monte Carlo standard errors of the
coverage entries are at most $0.002$.}}
\label{tab:exp1b-level-sets}
\begin{tabular}{lcccccc}
\hline
Weight & $u$ & Coverage & $1-\alpha/(1-u)$ & Mean size & Empty rate & $N_{\rm cc}$ \\
\hline
Uniform & 0.10 & 1.000 & 0.889 & 22.70 & 0.000 & 3.53 \\
Uniform & 0.25 & 1.000 & 0.867 & 16.87 & 0.000 & 5.88 \\
Uniform & 0.50 & 0.999 & 0.800 & 4.55 & 0.000 & 2.01 \\
Uniform & 0.75 & 0.928 & 0.600 & 2.79 & 0.072 & 0.93 \\
Uniform & 0.90 & 0.348 & 0.000 & 1.04 & 0.652 & 0.35 \\
Gibbs & 0.10 & 0.999 & 0.889 & 12.68 & 0.000 & 5.18 \\
Gibbs & 0.25 & 0.999 & 0.867 & 12.68 & 0.000 & 5.18 \\
Gibbs & 0.50 & 0.971 & 0.800 & 6.93 & 0.000 & 2.98 \\
Gibbs & 0.75 & 0.729 & 0.600 & 2.19 & 0.271 & 0.73 \\
Gibbs & 0.90 & 0.728 & 0.000 & 2.19 & 0.272 & 0.73 \\
\hline
\end{tabular}
\end{table}

\begin{figure}[H]
\centering
\includegraphics[width=\textwidth]{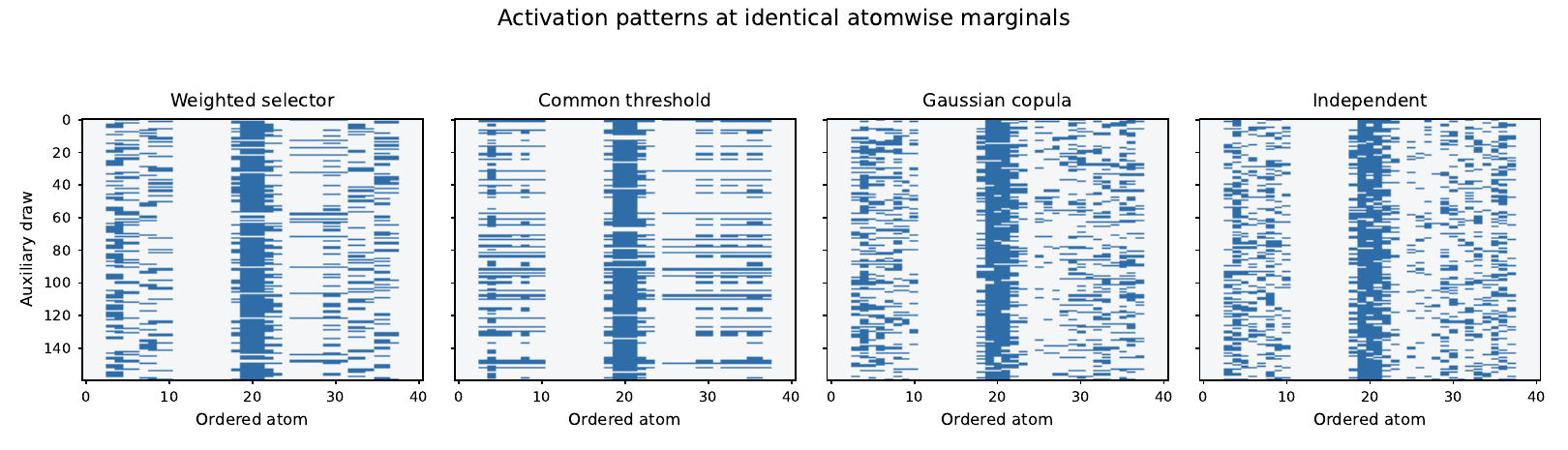}
\caption{Auxiliary draws from four couplings with identical base sets, uniform
candidate weights, and atomwise marginals.  The weighted selector
preserves a candidate procedure's multi-block pattern, \textsc{CT} creates nested level
sets, Gaussian-copula inclusion is locally dependent, and independent
inclusion is more fragmented.}
\label{fig:activation-raster-fixed-marginals}
\end{figure}

Numerical checks confirm that all couplings preserve the prescribed atomwise
marginals.  The observed differences in empirical coverage and mean size are
consistent with Monte Carlo error, and the paired geometric comparisons agree
with the theoretical ordering.

\subsection{\revb{Simulation} 1B: pilot information and a centring ablation}
\label{app:exp1b-pilot-information}

This follow-up examines the information carried by the Gibbs weights in
\revb{Simulation}~1B.  It does not change the candidate configurations, the
couplings, the historical random-number streams, or main-text
Table~\ref{tab:exp1-fixed-marginal-couplings}.

\paragraph{Pilot centre.}
Write $C_k^{(1)}$ and $C_k^{(0)}$ for the target-containing and
target-excluding configurations of candidate $k$, and
$\cset_k=C_k^{(Z_k)}$ with $\Pr(Z_k=1)=0.9$ in every dependence regime.
The expected size of candidate $k$ is
\begin{equation}
\label{eq:exp1b-true-size}
\mu_k=0.9|C_k^{(1)}|+0.1|C_k^{(0)}|.
\end{equation}
The pilot in Section~\ref{app:exp1b-design} is instead centred at the
reference size
\[
m_k^{(A)}=\ell_k^0=\tfrac12\{|C_k^{(1)}|+|C_k^{(0)}|\},\qquad
\mu_k-\ell_k^0=0.4\{|C_k^{(1)}|-|C_k^{(0)}|\},
\]
which is a $50/50$ size proxy rather than an unbiased estimate of
$\mu_k$.  We compare it with an oracle-centred pilot, $m_k^{(B)}=\mu_k$.
The two arms share the pilot noise and the Gibbs rule:
\begin{equation}
\label{eq:exp1b-two-centers}
\widehat\ell_k^{(a)}=m_k^{(a)}+\frac{\tau_k}{\sqrt{B}}E_k,\qquad
E_k\stackrel{\rm iid}{\sim}N(0,1),\qquad B=25,
\qquad a\in\{A,B\},
\end{equation}
with $\tau_k$ as in Section~\ref{app:exp1b-design} and weights given by
\eqref{eq:exp-gibbs-implementation} with $\kappa=20$.  Thus the normalized
multiplier $\kappa$, rather than the realized tuning parameter
$\xi^{(a)}=\kappa/\operatorname{median}_j\widehat\ell_j^{(a)}$, is held
fixed, so changing the centre changes both the pilot gaps and the median
normalization.  Arm~B is a sensitivity benchmark, not an implementable
pilot procedure.

\begin{table}[!htbp]
\centering
\footnotesize
\setlength{\tabcolsep}{4pt}
\caption{Candidate sizes and pilot centres in \revb{Simulation}~1B. $\ell_k^0$ is the original 50/50 proxy and $\mu_k=0.9|C_k^{(1)}|+0.1|C_k^{(0)}|$ the expected size. Mean weights $\bar w_k$ are averages over 100{,}000 pilot draws (independent regime)\revb{. Entries} are diagnostics and are not bolded.}
\label{tab:exp1b-pilot-centers}
\begin{tabular}{rcccccccc}
\hline
$k$ & $|C_k^{(1)}|$ & $|C_k^{(0)}|$ & $\ell_k^0$ & $\mu_k$ & $\ell_k^0-\mu_k$ & $\tau_k$ & $\bar w_k^{(A)}$ & $\bar w_k^{(B)}$ \\
\hline
1 & 7 & 7 & 7 & 7 & 0 & 0.140 & 0.310 & 0.448 \\
2 & 11 & 11 & 11 & 11 & 0 & 0.153 & 0.000 & 0.000 \\
3 & 9 & 7 & 8 & 8.8 & $-0.8$ & 0.167 & 0.034 & 0.010 \\
4 & 10 & 10 & 10 & 10 & 0 & 0.180 & 0.000 & 0.001 \\
5 & 8 & 6 & 7 & 7.8 & $-0.8$ & 0.193 & 0.311 & 0.082 \\
6 & 12 & 10 & 11 & 11.8 & $-0.8$ & 0.207 & 0.000 & 0.000 \\
7 & 7 & 7 & 7 & 7 & 0 & 0.220 & 0.311 & 0.449 \\
8 & 11 & 11 & 11 & 11 & 0 & 0.233 & 0.000 & 0.000 \\
9 & 9 & 7 & 8 & 8.8 & $-0.8$ & 0.247 & 0.034 & 0.010 \\
10 & 10 & 10 & 10 & 10 & 0 & 0.260 & 0.000 & 0.001 \\
\hline
\end{tabular}
\end{table}

Among the $41$ candidate pairs with unequal expected sizes, the proxy
centres preserve $37$ strict orders, reverse none, and create four additional
ties: $(1,5)$, $(7,5)$, $(2,6)$, and $(8,6)$
(Table~\ref{tab:exp1b-pilot-centers}).  For $\mu_i<\mu_j$,
\begin{equation}
\label{eq:exp1b-pilot-rank}
\Pr\bigl(\widehat\ell_i^{(a)}<\widehat\ell_j^{(a)}\bigr)
=\Phi\left\{\frac{\sqrt{B}\,(m_j^{(a)}-m_i^{(a)})}
{(\tau_i^2+\tau_j^2)^{1/2}}\right\}.
\end{equation}
For a tied pair this probability equals $1/2$ for every $B$, so a larger
pilot around these centres cannot resolve ties that are absent from the
true size ordering.

\paragraph{Validity and efficiency.}
The pilot noise is independent of $Z=(Z_1,\ldots,Z_K)$.  With
$\mal H=\sigma(E_1,\ldots,E_K)$, every candidate satisfies
$\Pr(t\in\cset_k\mid\mal H)=0.9$ and $w$ is $\mal H$-measurable, so
Proposition~\ref{prop:ct-validity} applies under either centre.  The
centre affects efficiency only through the weights:
\begin{equation}
\label{eq:exp1b-pilot-size-identity}
\mab E\{L\mid\mal H\}=\sum_{k=1}^K w_k\mu_k,\qquad
\mab E\{L\mid\mal H,\cset_{1:K}\}=\sum_{k=1}^K w_k|\cset_k|,\qquad
R(w)=\sum_{k=1}^K w_k\mu_k-\min_j\mu_j .
\end{equation}
The second expression is the replication-level exact expected size reported in
Table~\ref{tab:exp1-fixed-marginal-couplings}\revb{. Both} expressions have the same
unconditional mean.  A different centre therefore changes the weights and the
atomwise marginals $p$, but each fixed-$p$ coupling comparison remains valid
within an arm.

For deterministic, weakly order-preserving centres, Gibbs weighting cannot do
worse than its prior.

\begin{proposition}[Weakly ordered Gibbs centres]
\label{prop:exp1b-weak-order-prior}
Let $\pi_k>0$ with $\sum_k\pi_k=1$, let $\xi>0$, and let
$w_k=\pi_k e^{-\xi m_k}/\sum_j\pi_j e^{-\xi m_j}$.
If $\mu_i<\mu_j$ implies $m_i\le m_j$, then
$\sum_k w_k\mu_k\le\sum_k\pi_k\mu_k$, with equality if and only if
$m_i=m_j$ for every pair with $\mu_i\ne\mu_j$.
\end{proposition}
\begin{proof}
Set $r_k=w_k/\pi_k$, so that $\sum_k\pi_k r_k=1$.  Then
\[
\sum_k w_k\mu_k-\sum_k\pi_k\mu_k
=\tfrac12\sum_{i,j}\pi_i\pi_j(r_i-r_j)(\mu_i-\mu_j)\le0,
\]
because $r_k$ is nonincreasing in $m_k$.  Since $\xi>0$, $r_i\ne r_j$ exactly
when $m_i\ne m_j$, which gives the equality condition.
\end{proof}

The proposition applies to the centres, or to a realized pilot that preserves
the order, and not automatically to every noisy realization.  It compares
with the prior average rather than the oracle and gives no rate.  Strict order
preservation is not sufficient for \revb{a small excess expected size} at a finite tuning parameter:
the strictly increasing but compressed centre $m_k=7+0.1(\mu_k-7)$ gives
\revb{noise-free excess expected size} $1.611$ at $\kappa=20$, compared with $0.373$ for the
proxy.  The size of the gaps and the tuning parameter matter as well as the
order.  Because both synthetic pilots are Gaussian rather than averages of
bounded observations, neither arm is a direct check of
Theorem~\ref{thm:gibbs-bounded-pilot}.

\paragraph{Paired centring ablation.}
For each of the four dependence regimes, we ran $100{,}000$ replications per
arm.  The two arms share $Z$, the pilot noise $E$, and the auxiliary
randomness of every coupling\revb{. Within} each arm all couplings share one $p$,
whereas $p$ differs between arms.  Arm~A reproduces the historical
\revb{Simulation}~1B results to the displayed precision.  The primary paired
estimand is $\Delta R=R(w^{(A)})-R(w^{(B)})$.

\begin{table}[!htbp]
\centering
\footnotesize
\setlength{\tabcolsep}{4pt}
\caption{\revb{Simulation}~1B pilot-centring ablation: pilot-conditional \revb{excess expected size} $R=\sum_k w_k\mu_k-\min_j\mu_j$ under Gibbs weights ($\kappa=20$, $B=25$). Arm~A centres the Gaussian pilot at the original proxy $\ell_k^0$ and Arm~B at $\mu_k$\revb{. Both} arms share $Z$, the pilot noise $E$ and the coupling draws. $\Delta R=R^{(A)}-R^{(B)}$\revb{, and} SE is the paired Monte Carlo standard error. No entries are bolded because Arm~B is an oracle benchmark rather than an implementable procedure. Uniform weighting has $\mab E[L]=9.320$ and \revb{excess expected size} $2.320$ in every row.}
\label{tab:exp1b-pilot-centering-regret}
\begin{adjustbox}{max width=\textwidth}
\begin{tabular}{lrcccccc}
\hline
Regime & $n$ & $\mab E[R^{(A)}]$ & $\mab E[R^{(B)}]$ & $\Delta R$ (SE) & 95\% CI & Rel.\ red. & $\sum_k w_k\mu_k$: A / B \\
\hline
Independent & 100,000 & 0.3728 & 0.1061 & 0.2667 (0.00004) & [0.2667, 0.2668] & 71.5\% & 7.373 / 7.106 \\
Common shock & 100,000 & 0.3729 & 0.1061 & 0.2668 (0.00004) & [0.2667, 0.2668] & 71.5\% & 7.373 / 7.106 \\
Exactly one failure & 100,000 & 0.3728 & 0.1061 & 0.2667 (0.00004) & [0.2667, 0.2668] & 71.5\% & 7.373 / 7.106 \\
Block dependent & 100,000 & 0.3729 & 0.1061 & 0.2668 (0.00004) & [0.2667, 0.2668] & 71.5\% & 7.373 / 7.106 \\
\hline
Pooled & 400,000 & 0.3728 & 0.1061 & 0.2667 (0.00002) & [0.2667, 0.2668] & 71.5\% & 7.373 / 7.106 \\
\hline
\end{tabular}
\end{adjustbox}
\end{table}

Pooling the four regimes ($400{,}000$ paired replications), the mean of
$\Delta R$ is $0.26675$, with paired standard error $1.8\times10^{-5}$,
a $71.5\%$ reduction in \revb{mean excess expected size}
(Table~\ref{tab:exp1b-pilot-centering-regret}).  The mean
pilot-conditional expected sizes are $7.373$ and $7.106$ for Arms~A and~B,
compared with $9.320$ under uniform weights.  The mean weight on the two
size-optimal candidates $\{1,7\}$ increases from $0.621$ to $0.897$, while
the weight on candidate~$5$ decreases from $0.311$ to $0.082$.  The additional
ties account for much of the lost information, but the other centre gaps and
the median normalization also change, so the improvement is not attributable
to the ties alone.  The standard errors describe Monte Carlo uncertainty for
this synthetic design.

\paragraph{Coupling geometry.}
Within each arm, Corollary~\ref{cor:robust-envelope-loss} implies that
\textsc{CT} minimizes the expected robust-envelope loss among all
$p$-feasible couplings.  This is a fixed-$p$ statement: because $p=p(w)$, it
does not compare different weightings.

\begin{table}[!htbp]
\centering
\footnotesize
\setlength{\tabcolsep}{4pt}
\caption{Fixed-marginal geometry in each centring arm (independent regime, 100{,}000 replications). Within an arm all couplings share one $p$, so $\mab E[L]$ is common to its rows\revb{. Between} arms $p$ differs. The last column gives the paired differences B$-$A in $N_{\rm bd}$ and $\Psi_g$ (Monte Carlo SE), with common $Z$, $E$, and coupling draws. No entries are bolded because Arm~B is an oracle benchmark rather than an implementable procedure.}
\label{tab:exp1b-centering-geometry}
\begin{adjustbox}{max width=\textwidth}
\begin{tabular}{llcccccccc}
\hline
Arm & Coupling & CR & $\mab E[L]$ & SD($L$) & $P_0$ & $N_{\rm cc}$ & $N_{\rm bd}$ & $\Psi_g$ & $\Delta N_{\rm bd}$, $\Delta\Psi_g$ (B$-$A) \\
\hline
A & Sel & 0.899 & 7.373 & 0.650 & 0.000 & 2.962 & 5.924 & 0.828 &  \\
A & CT & 0.902 & 7.373 & 4.717 & 0.089 & 2.961 & 5.922 & 0.575 &  \\
A & GC & 0.901 & 7.373 & 1.973 & 0.000 & 3.814 & 7.628 & 0.817 &  \\
A & Ind & 0.901 & 7.373 & 1.615 & 0.000 & 4.240 & 8.479 & 0.827 &  \\
A & Bal & 0.900 & 7.373 & 0.521 & 0.000 & 4.304 & 8.608 & 0.830 &  \\
A & MinE & 0.900 & 7.373 & 0.521 & 0.000 & 4.927 & 9.854 & 0.833 &  \\
\hline
B & Sel & 0.899 & 7.106 & 0.397 & 0.000 & 2.990 & 5.980 & 0.826 & $+0.057$ (0.001), $-0.0021$ (0.0001) \\
B & CT & 0.901 & 7.106 & 3.467 & 0.026 & 2.993 & 5.985 & 0.751 & $+0.063$ (0.006), $+0.1764$ (0.0010) \\
B & GC & 0.900 & 7.106 & 1.604 & 0.000 & 3.618 & 7.235 & 0.822 & $-0.393$ (0.006), $+0.0050$ (0.0003) \\
B & Ind & 0.900 & 7.106 & 1.331 & 0.000 & 3.910 & 7.821 & 0.825 & $-0.659$ (0.006), $-0.0015$ (0.0001) \\
B & Bal & 0.900 & 7.106 & 0.321 & 0.000 & 4.011 & 8.021 & 0.826 & $-0.587$ (0.006), $-0.0037$ (0.0001) \\
B & MinE & 0.900 & 7.106 & 0.321 & 0.000 & 4.519 & 9.039 & 0.827 & $-0.815$ (0.007), $-0.0058$ (0.0001) \\
\hline
\end{tabular}
\end{adjustbox}
\end{table}

Oracle centring reduces the \textsc{CT} size standard deviation from $4.717$
to $3.467$ and its empty-set probability from $0.089$ to $0.026$, but raises
its mean $\Psi_g$ from $0.575$ to $0.751$ (paired change $0.176$, standard
error $0.001$)\revb{. Conditionally} on a nonempty set, the mean $\Psi_g$ rises from
$0.631$ to $0.772$ (Table~\ref{tab:exp1b-centering-geometry}).  Arm~B places
more weight on candidates $1$ and $7$, whose shared peripheral block
$\{35,36\}$ has severity $0.75$--$0.80$, so \textsc{CT} includes these atoms
more often.  For the independent coupling, the mean number of connected
components falls from $4.240$ to $3.910$.  Coverage remains close to $0.90$
throughout.  Thus better pilot information about expected size need not
improve every geometric criterion, and the fixed-marginal optimality of
\textsc{CT} holds within each arm rather than across different $p$.

\paragraph{Scope.}
These results concern one constructed family with $K=10$ and $M=41$, one
pilot-noise profile, and the fixed multiplier $\kappa=20$.  Complete paired
results, validation checks, and exact conditional geometry calculations are
archived with the reproducibility materials.

\subsection{Further results for \revb{Simulation 2 and the California Housing analysis}: fitted-design comparisons}

The full versions of the main-text coupling tables are reported below.

\begin{table}[H]
\centering
\scriptsize
\setlength{\tabcolsep}{3pt}
\caption{Full coupling results for \revb{Simulation}~2. Each Sel--CT pair shares fitted estimators, honest Gibbs weights, base intervals, and atom marginals. Entries are means (replication-level SE) over 100 replications\revb{.} CR, AL, and ML denote coverage, average length, and median length.}
\label{tab:exp2-selector-ct-full}
\begin{adjustbox}{max width=\textwidth}
\begin{tabular}{llccccccc}
\hline
Noise & Method & CR & AL & ML & Empty rate & Components & Boundary changes & $\Psi_g$ \\
\hline
Gaussian & RAhW-\textsc{Gibbs-Sel} & 0.900 (0.002) & \textbf{3.446 (0.019)} & 3.458 (0.024) & 0.000 (0.000) & 1.000 (0.000) & 1.734 (0.004) & 1.028 (0.005) \\
Gaussian & RAhW-\textsc{Gibbs-CT} & 0.900 (0.002) & 3.449 (0.019) & \textbf{3.447 (0.023)} & 0.000 (0.000) & 1.000 (0.000) & \textbf{1.731 (0.005)} & \textbf{1.021 (0.005)} \\
$t_3$ & RAhW-\textsc{Gibbs-Sel} & 0.903 (0.002) & 2.910 (0.020) & 2.879 (0.023) & 0.000 (0.000) & 1.000 (0.000) & 1.765 (0.005) & 1.062 (0.004) \\
$t_3$ & RAhW-\textsc{Gibbs-CT} & \textbf{0.902 (0.002)} & 2.910 (0.020) & \textbf{2.874 (0.022)} & 0.000 (0.000) & 1.000 (0.000) & 1.765 (0.005) & \textbf{1.053 (0.004)} \\
Contaminated & RAhW-\textsc{Gibbs-Sel} & 0.898 (0.002) & 5.886 (0.052) & 5.863 (0.057) & 0.000 (0.000) & 1.000 (0.000) & \textbf{1.712 (0.010)} & 1.103 (0.006) \\
Contaminated & RAhW-\textsc{Gibbs-CT} & \textbf{0.899 (0.002)} & \textbf{5.883 (0.052)} & \textbf{5.836 (0.057)} & 0.000 (0.000) & 1.000 (0.000) & 1.715 (0.010) & \textbf{1.069 (0.005)} \\
\hline
\end{tabular}
\end{adjustbox}
\end{table}

\begin{table}[H]
\centering
\scriptsize
\setlength{\tabcolsep}{3pt}
\caption{Full results for \revb{the} California Housing \revb{analysis}. Entries are means (replication-level SE) over 100 random splits\revb{.} CR, AL, ML, and RL denote coverage, average length, median length, and relative length. RL divides each split's AL by that of RAhW-\textsc{Uniform-CT} on the same split.}
\label{tab:main-exp3-aggregation-full}
\begin{adjustbox}{max width=\textwidth}
\begin{tabular}{lcccccccc}
\hline
Method & CR & AL & ML & RL & Empty rate & \# components & Boundary changes & $\Psi_g$ \\
\hline
RAhW-\textsc{Uniform-Sel} & 0.901 (0.001) & 1.586 (0.005) & 1.457 (0.006) & 1.000 (0.001) & \textbf{0.0000 (0.0000)} & 1.000 (0.000) & 1.600 (0.001) & 1.219 (0.002) \\
RAhW-\textsc{Uniform-CT} & 0.901 (0.001) & 1.586 (0.005) & 1.525 (0.004) & 1.000 (0.000) & 0.0015 (0.0001) & 1.000 (0.000) & \textbf{1.599 (0.001)} & 1.132 (0.002) \\
RAhW-\textsc{Gibbs-Sel} & 0.901 (0.001) & 1.417 (0.003) & 1.403 (0.004) & 0.894 (0.002) & \textbf{0.0000 (0.0000)} & 1.000 (0.000) & 1.833 (0.002) & 1.075 (0.002) \\
RAhW-\textsc{Gibbs-CT} & 0.901 (0.001) & 1.417 (0.003) & \textbf{1.402 (0.004)} & 0.894 (0.002) & 0.0001 (0.0000) & 1.000 (0.000) & 1.832 (0.002) & \textbf{1.055 (0.002)} \\
RAhW-\textsc{Argmin-CT} & 0.901 (0.001) & \textbf{1.402 (0.004)} & \textbf{1.402 (0.004)} & \textbf{0.884 (0.003)} & \textbf{0.0000 (0.0000)} & 1.000 (0.000) & 1.865 (0.003) & 1.067 (0.002) \\
\hline
\end{tabular}
\end{adjustbox}
\end{table}

\begin{table}[H]
\centering
\scriptsize
\setlength{\tabcolsep}{3.2pt}
\caption{Gibbs ($\kappa=20$) versus honest pilot argmin in \revb{Simulation~2 and the California Housing analysis}. Length entries use analytic conditional expected aggregate length and therefore contain no coupling Monte Carlo noise. $\Delta$ is Gibbs minus argmin with replication-level paired SE\revb{.} SD and $q_{.95}$ are computed across independent data replications or splits. $\mab E$[CR] is analytic expected coverage.}
\label{tab:exp23-gibbs-argmin}
\begin{adjustbox}{max width=\textwidth}
\begin{tabular}{lccccccc}
\hline
Scenario & Gibbs $\mab E$[AL] & Pilot argmin $\mab E$[AL] & $\Delta$AL (SE) & SD ratio & Gibbs $q_{.95}$ & Pilot argmin $q_{.95}$ & $\mab E$[CR], Gibbs/pilot argmin \\
\hline
Gaussian & 3.448 (0.019) & \textbf{3.436 (0.022)} & 0.0123 (0.0085) & 0.862 & \textbf{3.740} & 3.768 & 0.901/0.901 \\
$t_3$ & 2.909 (0.020) & \textbf{2.878 (0.021)} & 0.0311 (0.0069) & 0.951 & 3.240 & \textbf{3.227} & 0.903/\textbf{0.902} \\
Contaminated & 5.886 (0.052) & \textbf{5.803 (0.055)} & 0.0832 (0.0191) & 0.930 & 6.725 & \textbf{6.581} & 0.899/\textbf{0.900} \\
California & 1.417 (0.003) & \textbf{1.402 (0.004)} & 0.0147 (0.0016) & 0.864 & 1.471 & \textbf{1.460} & 0.901/0.901 \\
\hline
\end{tabular}
\end{adjustbox}
\end{table}

\begin{table}[H]
\centering
\scriptsize
\setlength{\tabcolsep}{3pt}
\caption{Paired Selector-minus-\textsc{CT} differences in \revb{Simulation~2 and the California Housing analysis}. Column names follow the main-table metric family, and standard errors are computed across independent data replications or splits. Negative differences favour Selector for loss or size quantities.}
\label{tab:exp23-selector-ct-paired}
\begin{adjustbox}{max width=\textwidth}
\begin{tabular}{llcccccc}
\hline
Scenario & Weight design & $\Delta$CR & $\Delta$AL & $\Delta$ empty rate & $\Delta$ components & $\Delta$ boundary changes & $\Delta\Psi_g$ \\
\hline
Gaussian & Uniform & 0.0005 (0.0012) & -0.0063 (0.0058) & 0.0000 (0.0000) & -0.0000 (0.0000) & -0.0080 (0.0043) & 0.0781 (0.0021) \\
Gaussian & Gibbs ($\kappa=20$) & 0.0000 (0.0011) & -0.0035 (0.0036) & 0.0000 (0.0000) & 0.0000 (0.0000) & 0.0021 (0.0024) & 0.0071 (0.0011) \\
$t_3$ & Uniform & 0.0001 (0.0010) & 0.0048 (0.0053) & -0.0005 (0.0001) & -0.0001 (0.0002) & -0.0019 (0.0044) & 0.0867 (0.0025) \\
$t_3$ & Gibbs ($\kappa=20$) & 0.0003 (0.0009) & 0.0008 (0.0030) & -0.0003 (0.0001) & 0.0001 (0.0001) & 0.0003 (0.0022) & 0.0081 (0.0011) \\
Contaminated & Uniform & 0.0009 (0.0010) & -0.0043 (0.0098) & -0.0017 (0.0002) & -0.0002 (0.0003) & -0.0001 (0.0049) & 0.0783 (0.0022) \\
Contaminated & Gibbs ($\kappa=20$) & -0.0005 (0.0008) & 0.0029 (0.0063) & -0.0003 (0.0001) & 0.0000 (0.0001) & -0.0029 (0.0026) & 0.0347 (0.0022) \\
California & Uniform & 0.0001 (0.0004) & -0.0001 (0.0009) & -0.0015 (0.0001) & 0.0000 (0.0001) & 0.0006 (0.0014) & 0.0870 (0.0008) \\
California & Gibbs ($\kappa=20$) & 0.0003 (0.0003) & -0.0005 (0.0006) & -0.0001 (0.0000) & -0.0000 (0.0000) & 0.0003 (0.0007) & 0.0198 (0.0007) \\
\hline
\end{tabular}
\end{adjustbox}
\end{table}

The analytic length comparison removes variation due solely to the auxiliary
coupling draw.  Gibbs is more stable across data splits than the honest pilot
argmin but has a larger mean length, and the upper-tail ordering varies by
scenario.  For these single-interval procedures, Selector and \textsc{CT} have no
meaningful first-order difference, while \textsc{CT} improves the
robust-envelope criterion.

For every scenario, Selector and \textsc{CT} are evaluated from the same
replication-level fitted objects and weights.  Their analytic expected lengths
and coverages agree to numerical precision.  Under point-mass pilot-argmin
weights they return exactly the same set, providing an end-to-end check of the
implementation.

\subsection{External baselines for the fitted-set \revb{studies}}
\label{app:external-baselines-fitted}

As noted in Section~\ref{app:random-threshold-comparison}, the equal-weight
common-threshold rule already coincides with the GR rule $C^U$.  The two
additional GR methods are not added to the fixed-marginal tables above because
their target correction changes the base intervals and hence the atomwise
marginals.  \revb{Simulation}~1A does not construct realized confidence sets, so
these methods do not apply there.  We instead compare them in a separate
end-to-end benchmark for \revb{Simulation~2 and the California Housing analysis}.  The benchmark uses the same
data-generating mechanisms, split proportions, collection of regression estimators, and Gibbs rule
as the main \revb{studies}, but an independent Monte Carlo batch.  Within each replication,
all methods share the fitted regression estimators and data splits.  At target coverage
$1-\alpha=0.90$, the two GR methods recalibrate the base intervals at
$1-\alpha/2=0.95$.  RAhW-\textsc{Gibbs-CT} and \textsc{Naive-Min} use the
ordinary $0.90$ base intervals\revb{.} \textsc{Naive-Min} selects the shortest base
interval at each test point without a validity correction.  The randomized
rows average 10 auxiliary draws within each replication, and standard errors
are computed across replications or data splits.

\begin{table}[H]
\centering
\scriptsize
\setlength{\tabcolsep}{4pt}
\caption{External-baseline comparison for \revb{Simulation~2 and the California Housing analysis}. The GR methods use target-corrected $1-\alpha/2$ base intervals\revb{. All} other methods use $1-\alpha$ base intervals. Entries are means (replication-level SEs) over 100 replications for each synthetic setting and 50 splits for California Housing.}
\label{tab:external-baselines-fitted}
\begin{adjustbox}{max width=\textwidth}
\begin{tabular}{llccc}
\hline
Scenario & Method & CR & AL & ML \\
\hline
Gaussian & RAhW-\textsc{Gibbs-CT} & \textbf{0.903 (0.002)} & \textbf{3.492 (0.017)} & \textbf{3.503 (0.022)} \\
Gaussian & \textsc{Naive-Min} & 0.861 (0.003) & 2.951 (0.016) & 3.293 (0.020) \\
Gaussian & GR-Majority, target-corrected & 0.964 (0.001) & 4.676 (0.023) & 4.635 (0.024) \\
Gaussian & GR-Randomized, target-corrected & 0.926 (0.002) & 3.908 (0.023) & 3.987 (0.024) \\
\hline
$t_3$ & RAhW-\textsc{Gibbs-CT} & \textbf{0.902 (0.002)} & \textbf{2.896 (0.020)} & \textbf{2.872 (0.023)} \\
$t_3$ & \textsc{Naive-Min} & 0.870 (0.002) & 2.528 (0.018) & 2.787 (0.021) \\
$t_3$ & GR-Majority, target-corrected & 0.963 (0.001) & 4.301 (0.028) & 4.263 (0.030) \\
$t_3$ & GR-Randomized, target-corrected & 0.933 (0.002) & 3.550 (0.028) & 3.572 (0.029) \\
\hline
Contaminated & RAhW-\textsc{Gibbs-CT} & \textbf{0.903 (0.002)} & \textbf{6.008 (0.063)} & \textbf{5.988 (0.067)} \\
Contaminated & \textsc{Naive-Min} & 0.881 (0.003) & 5.083 (0.055) & 5.608 (0.056) \\
Contaminated & GR-Majority, target-corrected & 0.955 (0.001) & 12.215 (0.260) & 12.171 (0.262) \\
Contaminated & GR-Randomized, target-corrected & 0.946 (0.002) & 10.952 (0.257) & 11.077 (0.257) \\
\hline
California & RAhW-\textsc{Gibbs-CT} & \textbf{0.900 (0.001)} & \textbf{1.410 (0.004)} & \textbf{1.394 (0.005)} \\
California & \textsc{Naive-Min} & 0.867 (0.001) & 1.198 (0.004) & 1.370 (0.005) \\
California & GR-Majority, target-corrected & 0.960 (0.001) & 2.081 (0.006) & 2.037 (0.006) \\
California & GR-Randomized, target-corrected & 0.927 (0.001) & 1.689 (0.006) & 1.782 (0.006) \\
\hline
\end{tabular}
\end{adjustbox}
\end{table}

Table~\ref{tab:external-baselines-fitted} shows a clear validity--efficiency
trade-off.  RAhW-\textsc{Gibbs-CT} remains close to the $0.90$ target in all
four settings.  \textsc{Naive-Min} is shorter but undercovers, with CR between
$0.861$ and $0.881$.  Both target-corrected GR methods are more conservative
and longer.  Relative to GR-Randomized, RAhW-\textsc{Gibbs-CT} reduces AL by
$10.6\%$, $18.4\%$, $45.1\%$, and $16.5\%$ in the Gaussian, $t_3$,
contaminated, and California settings, respectively.  The reductions relative
to GR-Majority range from $25.3\%$ to $50.8\%$.  Thus the proposed method
attains near-nominal coverage without the length cost induced by the generic
GR target correction.

\subsection{Reproducibility and computation}

The targeted \revb{Simulation}~1B job used seed $20260727$.  The synthetic-regression
jobs used seed $20260731$ for Gaussian noise, $20260801$ for scaled-$t_3$
noise, and $20260802$ for contaminated noise.  The California Housing job used
seed $20260803$.  The external-baseline batch used seed $20260507$.
All formal runs used CPU nodes.  The released result bundle contains the
replication-level CSV files, aggregation scripts, configuration manifests,
paper-ready \LaTeX{} tables, and automated checks of matched marginals,
expected size, coverage, and the point-mass selector identity.

\section{\revb{Simulation 3}: honest aggregation of confidence intervals for an
unknown regression coefficient}
\label{app:exp4-regression-coefficient}

\subsection{Purpose and statistical design}
\label{app:exp4-design}

\revb{Simulations~1 and~2 and the California Housing analysis} consider directly generated exact-valid sets or prediction
intervals for a future response.  \revb{Simulation~3} complements those designs with
finite-sample confidence intervals for a common regression parameter.  The
\revb{simulation} evaluates whether pilot-measurable weighting preserves parameter
coverage, whether the pilot information can identify efficient base
procedures, how selection on realized final-sample length affects coverage,
and how matched-marginal couplings differ in their realized geometry.

In each Monte Carlo replication, \(K\) studies observe
\begin{equation}
  Y_{ki}=\alpha_k+\beta_1X_i+\varepsilon_{ki},\qquad
  i=1,\ldots,n,\quad k=1,\ldots,K,
  \label{eq:exp4-regression-model}
\end{equation}
where the common target is \(c=\beta_1=1\),
\(X_i\stackrel{\mathrm{iid}}{\sim}N(0,1)\), and
\[
  \alpha_k=0.2\left\{k-\frac{K+1}{2}\right\}.
\]
Each study fits its own intercept and slope.  At the beginning of the
replication, we draw the latent efficiency regime
\[
  R\sim\operatorname{Unif}\{1,\lceil K/2\rceil,K\},\qquad
  \sigma_k(R)=\sigma_{\min}+\gamma|k-R|,
\]
and generate cross-study dependent errors
\[
  \varepsilon_{ki}
  =\sigma_k(R)\{\sqrt{\rho}\,Z_i+\sqrt{1-\rho}\,Z_{ki}\},
\]
where the collections \(\{Z_i\}\) and \(\{Z_{ki}\}\) are mutually independent
and consist of standard Gaussian variables.  Thus the errors from two
distinct studies have correlation \(\rho\) at the same observation, while
the errors within each study remain iid Gaussian.

Study \(k\)'s base set is the usual two-sided Student \(t\) confidence
interval for the OLS slope,
\begin{equation}
  \cset_k=
  \left[
    \widehat\beta_{1k}
    -t_{n-2,\,1-\alpha/2}\,
    \widehat{\operatorname{se}}(\widehat\beta_{1k}),
    \ 
    \widehat\beta_{1k}
    +t_{n-2,\,1-\alpha/2}\,
    \widehat{\operatorname{se}}(\widehat\beta_{1k})
  \right].
  \label{eq:exp4-base-interval}
\end{equation}
Because each study is a correctly specified Gaussian linear model,
conditional on \(R\), every \(\cset_k\) has exact coverage \(1-\alpha\).
The main configuration is
\[
  (K,n,B,\rho,\sigma_{\min},\gamma,\alpha)
  =(10,80,50,0.5,0.5,0.25,0.10),
\]
with \(5{,}000\) independent replications.

\subsection{Honest weights, competitors, and evaluation}
\label{app:exp4-methods}

Conditional on the same \(R\), the independent weight split \(\dset_w\)
contains \(B\) fresh regression batches.  For each study,
\(\widehat\ell_k\) is the average length of its \(B\) pilot OLS intervals.
We then apply the honest Gibbs rule in \eqref{eq:gibbs-weights}, with the
uniform prior and the same normalization and frozen \(\kappa=20\) used
in \revb{Simulations~1 and~2 and the California Housing analysis}.  The weighting algorithm observes neither \(R\) nor any
final-sample quantity.  As permitted by the general formulation in
Section~\ref{sec:honest-exact-linear-aggregation}, take
\(\mal H=\sigma(R,\dset_w)\) for the validity argument.  Pilot and final
samples are independent conditional on \(R\), so \(w\) is
\(\mal H\)-measurable and
\[
  \mab P(\beta_1\in\cset_k\mid\mal H)=1-\alpha .
\]
Consequently Proposition~\ref{prop:ct-validity} applies directly.

The primary method is RAhW-\textsc{Gibbs-CT}.  To isolate coupling design,
we compare it with weighted Selector, independent (\textsc{Ind}),
Gaussian-copula (\textsc{GC}), and balanced (\textsc{Bal}) couplings.  These
five methods reuse the same final intervals, Gibbs weights, atomization, and
\(p_m=\sum_k w_k\ind{S_m\subseteq\cset_k}\)\revb{. Only} the auxiliary coupling
draw changes.  To isolate the effect of honest source selection,
RAhW-\textsc{Argmin-CT} places unit weight on
\(\min\arg\min_k\widehat\ell_k\), whereas \textsc{Naive-Min} selects the
shortest realized final interval and therefore violates honesty.

The remaining rows provide reference points used elsewhere in the numerical
studies.  Best-Single oracle selects study \(R\).
Base procedures, avg.\ is the arithmetic mean of the \(K\) study-level metrics
and is descriptive rather than an additional aggregate.  We also report
RAhW-\textsc{Uniform-CT}, GR-Majority, target-corrected, and GR-Randomized,
target-corrected.  The two GR rows use \(1-\alpha/2\) base intervals
constructed from the same final sufficient statistics\revb{. All} other rows use
\(1-\alpha\) base intervals.

We report CR, AL, RL, empty-set rate, number of components, boundary changes,
and \(\Psi_g\), using the definitions in
Section~\ref{app:exp-common-protocol}.  RL divides a method's mean AL by the
mean AL of
RAhW-\textsc{Uniform-CT} in the same scenario\revb{. Its} SE uses the paired
influence function.  Main summaries use exactly one fresh auxiliary draw per
replication.

\subsection{Main results: validity and efficiency}
\label{app:exp4-main-results}

\begin{table}[H]
\centering
\scriptsize
\setlength{\tabcolsep}{3pt}
\caption{\revb{Simulation~3} main configuration: honest aggregation of confidence intervals for the common regression slope. Entries are means (replication-level SE) over $5{,}000$ Monte Carlo replications. CR is coverage, AL is Lebesgue length, RL is the ratio of mean AL to that of RAhW-\textsc{Uniform-CT} (paired delta-method SE), and $\Psi_g$ is the normalized robust-envelope loss. The reported quantities use the same definitions and ordering as the aggregation tables in \revb{Simulations~1 and~2 and the California Housing analysis}.}
\label{tab:exp4-main}
\begin{adjustbox}{max width=\textwidth}
\begin{tabular}{lccccccc}
\hline
Method & CR & AL & RL & Empty rate & \# components & Boundary changes & $\Psi_g$ \\
\hline
Base procedures, avg. & 0.901 (0.002) & 0.551 (0.001) & 1.000 (0.009) & 0.0000 (0.0000) & 1.000 (0.000) & 1.800 (0.000) & 1.354 (0.002) \\
Best-Single oracle & 0.904 (0.004) & 0.188 (0.000) & 0.342 (0.003) & 0.0000 (0.0000) & 1.000 (0.000) & 1.999 (0.000) & 0.580 (0.003) \\
Naive-Min & 0.904 (0.004) & 0.188 (0.000) & 0.342 (0.003) & 0.0000 (0.0000) & 1.000 (0.000) & 1.999 (0.000) & 0.580 (0.003) \\
GR-Majority, target-corrected & 0.989 (0.001) & 0.560 (0.002) & 1.016 (0.009) & \textbf{0.0000 (0.0000)} & 1.000 (0.000) & 2.000 (0.000) & 0.940 (0.002) \\
GR-Randomized, target-corrected & 0.903 (0.004) & 0.360 (0.002) & 0.653 (0.007) & 0.0094 (0.0014) & \textbf{0.998 (0.002)} & 1.996 (0.004) & 0.657 (0.003) \\
RAhW-\textsc{Uniform-CT} & \textbf{0.901 (0.004)} & 0.551 (0.005) & 1.000 (0.000) & 0.0150 (0.0017) & 0.999 (0.002) & \textbf{1.793 (0.010)} & 1.156 (0.010) \\
RAhW-\textsc{Gibbs-Sel} & 0.905 (0.004) & 0.192 (0.000) & 0.349 (0.003) & \textbf{0.0000 (0.0000)} & 1.000 (0.000) & 1.999 (0.000) & 0.586 (0.003) \\
RAhW-\textsc{Gibbs-CT} & 0.903 (0.004) & 0.193 (0.001) & 0.350 (0.003) & \textbf{0.0000 (0.0000)} & 1.000 (0.000) & 2.000 (0.001) & 0.585 (0.003) \\
RAhW-\textsc{Gibbs-Ind} & 0.906 (0.004) & 0.193 (0.000) & 0.350 (0.003) & \textbf{0.0000 (0.0000)} & 1.214 (0.006) & 2.427 (0.013) & 0.608 (0.003) \\
RAhW-\textsc{Gibbs-GC} & 0.904 (0.004) & 0.193 (0.000) & 0.350 (0.003) & \textbf{0.0000 (0.0000)} & 1.173 (0.006) & 2.344 (0.012) & 0.606 (0.003) \\
RAhW-\textsc{Gibbs-Bal} & 0.902 (0.004) & 0.193 (0.000) & 0.349 (0.003) & \textbf{0.0000 (0.0000)} & 1.225 (0.007) & 2.448 (0.014) & 0.610 (0.003) \\
RAhW-\textsc{Argmin-CT} & 0.904 (0.004) & \textbf{0.188 (0.000)} & \textbf{0.342 (0.003)} & \textbf{0.0000 (0.0000)} & 1.000 (0.000) & 1.999 (0.000) & \textbf{0.580 (0.003)} \\
\hline
\end{tabular}
\end{adjustbox}
\end{table}

Table~\ref{tab:exp4-main} gives the central parameter-inference result.  For
every honest method designed for \(0.90\) coverage, the observed deviation
from the nominal level is within Monte Carlo uncertainty.  Relative to
RAhW-\textsc{Uniform-CT}, RAhW-\textsc{Gibbs-CT} reduces AL from \(0.551\)
to \(0.193\), a \(65.0\%\) reduction, while attaining CR \(0.903\).
RAhW-\textsc{Argmin-CT} attains AL \(0.188\) and matches Best-Single
oracle in this strongly separated setting\revb{. The} Gibbs rule at $\kappa=20$
incurs a mean-length increase of \(0.005\).  GR-Majority, target-corrected is
conservative, with CR \(0.989\), whereas GR-Randomized, target-corrected has
CR \(0.903\) and AL \(0.360\).

In the main configuration, RAhW-\textsc{Argmin-CT} and
\textsc{Naive-Min} selected the oracle in all \(5{,}000\) replications.
Their identical main-table entries therefore do not imply that selection on
final-sample length is valid.  Rather, at \(\gamma=0.25\), the separation in
study precision leaves little scope for selection-induced distortion.  The
heterogeneity analysis below isolates this effect.

\begin{table}[H]
\centering
\scriptsize
\setlength{\tabcolsep}{4pt}
\caption{\revb{Simulation~3} regime-stratified validity and efficiency. Entries are means (SE)\revb{. Here} $R$ is the latent location of the most efficient procedure and is not observed by the weighting algorithm.}
\label{tab:exp4-regime}
\begin{tabular}{clcc}
\hline
$R$ & Method & CR & AL \\
\hline
1 & RAhW-\textsc{Gibbs-CT} & \textbf{0.905 (0.007)} & 0.194 (0.001) \\
1 & RAhW-\textsc{Argmin-CT} & 0.906 (0.007) & \textbf{0.189 (0.001)} \\
1 & Naive-Min & 0.906 (0.007) & 0.189 (0.001) \\
\addlinespace
5 & RAhW-\textsc{Gibbs-CT} & 0.897 (0.008) & 0.191 (0.001) \\
5 & RAhW-\textsc{Argmin-CT} & \textbf{0.899 (0.007)} & \textbf{0.189 (0.001)} \\
5 & Naive-Min & 0.899 (0.007) & 0.189 (0.001) \\
\addlinespace
10 & RAhW-\textsc{Gibbs-CT} & \textbf{0.907 (0.007)} & 0.193 (0.001) \\
10 & RAhW-\textsc{Argmin-CT} & 0.908 (0.007) & \textbf{0.188 (0.001)} \\
10 & Naive-Min & 0.908 (0.007) & 0.188 (0.001) \\
\hline
\end{tabular}
\end{table}

The regime-stratified results in Table~\ref{tab:exp4-regime} show that the
aggregate coverage does not conceal regime-specific failure.
RAhW-\textsc{Gibbs-CT} and RAhW-\textsc{Argmin-CT} remain near
\(0.90\) for \(R=1,5,10\).  The modest differences in AL reflect the
different numbers of neighbouring studies available when the most efficient
study lies at the edge or in the interior of the study collection.

\clearpage
\subsection{Heterogeneity and unsafe final-sample selection}
\label{app:exp4-selection}

\begin{table}[H]
\centering
\scriptsize
\setlength{\tabcolsep}{3pt}
\caption{\revb{Simulation~3} sensitivity to efficiency heterogeneity. The $\gamma=0.25$ row is the $5{,}000$-replication main setting\revb{. The} other rows use $3{,}000$ replications. Each method column reports CR/AL. The homogeneous setting $\gamma=0$ isolates selection on realized final-sample precision.}
\label{tab:exp4-gamma}
\begin{adjustbox}{max width=\textwidth}
\begin{tabular}{cllll}
\hline
$\gamma$ & RAhW-\textsc{Uniform-CT} & RAhW-\textsc{Gibbs-CT} & RAhW-\textsc{Argmin-CT} & Naive-Min \\
\hline
0 & 0.907 (0.005)/0.191 (0.001) & \textbf{0.901 (0.005)}/\textbf{0.188 (0.001)} & 0.903 (0.005)/\textbf{0.188 (0.000)} & 0.862 (0.006)/0.168 (0.000) \\
0.1 & \textbf{0.900 (0.005)}/0.329 (0.003) & 0.903 (0.005)/0.194 (0.001) & 0.901 (0.005)/\textbf{0.188 (0.000)} & 0.899 (0.005)/0.188 (0.000) \\
0.25 & \textbf{0.901 (0.004)}/0.551 (0.005) & 0.903 (0.004)/0.193 (0.001) & 0.904 (0.004)/\textbf{0.188 (0.000)} & 0.904 (0.004)/0.188 (0.000) \\
0.5 & 0.899 (0.006)/0.898 (0.012) & \textbf{0.900 (0.005)}/0.193 (0.001) & 0.899 (0.005)/\textbf{0.189 (0.000)} & 0.899 (0.005)/0.189 (0.000) \\
\hline
\end{tabular}
\end{adjustbox}
\end{table}

Table~\ref{tab:exp4-gamma} separates honest adaptation from selection on
realized precision.  When \(\gamma=0\), all studies have the same precision
before the final sample is observed.  In this homogeneous setting,
Naive-Min favours unusually small realized standard errors: its AL decreases
from approximately \(0.188\) to \(0.168\), but its CR falls to \(0.862\).
By contrast, RAhW-\textsc{Gibbs-CT} and
RAhW-\textsc{Argmin-CT} use only the independent pilot and attain CR
\(0.901\) and \(0.903\), respectively.

At \(\gamma=0.10\), Naive-Min already selects the oracle in \(96.1\%\) of
replications, and its undercoverage is no longer detectable at the reported
Monte Carlo precision.  It selects the oracle in every replication at
\(\gamma=0.25\) and \(\gamma=0.50\).  Thus the contrast across rows explains
why a non-honest selector may appear valid when efficiency separation is
strong, even though it fails in the homogeneous design.

\subsection{Matched-marginal coupling comparison}
\label{app:exp4-couplings}

\begin{table}[H]
\centering
\scriptsize
\setlength{\tabcolsep}{4pt}
\caption{\revb{Simulation~3} paired fixed-marginal coupling comparison. All entries are comparator minus \textsc{CT}, with replication-level SE in parentheses. Every row reuses identical confidence intervals, Gibbs weights, atomization, and atomwise marginals\revb{. Only} the auxiliary coupling draw changes.}
\label{tab:exp4-couplings}
\begin{adjustbox}{max width=\textwidth}
\begin{tabular}{lccccc}
\hline
Comparator & $\Delta$AL & $\Delta$ components & $\Delta$ boundary changes & $\Delta$ empty rate & $\Delta\Psi_g$ \\
\hline
Selector & -0.000 (0.001) & -0.000 (0.000) & -0.001 (0.000) & 0.0000 (0.0000) & 0.001 (0.001) \\
Ind & 0.000 (0.000) & 0.214 (0.006) & 0.427 (0.013) & 0.0000 (0.0000) & 0.023 (0.002) \\
GC & -0.000 (0.000) & 0.172 (0.006) & 0.345 (0.012) & 0.0000 (0.0000) & 0.021 (0.002) \\
Bal & -0.000 (0.000) & 0.225 (0.007) & 0.448 (0.014) & 0.0000 (0.0000) & 0.025 (0.002) \\
\hline
\end{tabular}
\end{adjustbox}
\end{table}

Because the atomwise marginals \(p_m\) are fixed, all coupling rows have the
same conditional inclusion probability at \(\beta_1\) and the same
conditional expected length.  Numerical evaluation confirms both identities
to machine precision, while Table~\ref{tab:exp4-couplings} shows that the
realized AL differences are at the scale of paired Monte Carlo error.
Relative to \textsc{CT}, independent, Gaussian-copula, and balanced
couplings add \(0.214\), \(0.172\), and \(0.225\) connected components on
average and increase \(\Psi_g\) by \(0.023\), \(0.021\), and \(0.025\).
Selector and \textsc{CT} are nearly indistinguishable in this design because
the base sets overlap and the Gibbs weights are concentrated: their paired
AL difference is \(-0.0005\) (SE \(0.0005\)).  This parameter-inference
example therefore corroborates the conclusion of \revb{Simulations~1 and~2 and the California Housing analysis}:
coupling changes nonadditive geometry, but not coverage or expected size
when the atomwise marginals are held fixed.

\clearpage
\subsection{Dependence, sample-size, and pilot sensitivity}
\label{app:exp4-sensitivity}

\begin{table}[H]
\centering
\scriptsize
\setlength{\tabcolsep}{3pt}
\caption{\revb{Simulation~3} sensitivity to cross-procedure dependence and final-sample size. Entries are means (SE) over $2{,}000$ replications per cell. Each method column reports CR/AL.}
\label{tab:exp4-rho-n}
\begin{adjustbox}{max width=\textwidth}
\begin{tabular}{ccllll}
\hline
$\rho$ & $n$ & RAhW-\textsc{Uniform-CT} & RAhW-\textsc{Gibbs-CT} & RAhW-\textsc{Argmin-CT} & Naive-Min \\
\hline
0 & 40 & \textbf{0.894 (0.007)}/0.784 (0.013) & 0.892 (0.007)/0.279 (0.001) & 0.890 (0.007)/\textbf{0.272 (0.001)} & 0.889 (0.007)/0.272 (0.001) \\
0 & 80 & 0.897 (0.007)/0.549 (0.009) & \textbf{0.902 (0.007)}/0.193 (0.001) & \textbf{0.898 (0.007)}/\textbf{0.189 (0.000)} & 0.898 (0.007)/0.189 (0.000) \\
0 & 160 & 0.905 (0.007)/0.389 (0.006) & 0.906 (0.007)/0.134 (0.001) & \textbf{0.903 (0.007)}/\textbf{0.131 (0.000)} & 0.903 (0.007)/0.131 (0.000) \\
\addlinespace
0.5 & 40 & 0.886 (0.007)/0.796 (0.012) & \textbf{0.901 (0.007)}/0.279 (0.001) & 0.902 (0.007)/\textbf{0.275 (0.001)} & 0.901 (0.007)/0.275 (0.001) \\
0.5 & 80 & \textbf{0.899 (0.007)}/0.547 (0.008) & 0.909 (0.006)/0.192 (0.001) & 0.909 (0.006)/\textbf{0.189 (0.000)} & 0.909 (0.006)/0.189 (0.000) \\
0.5 & 160 & 0.906 (0.007)/0.390 (0.006) & 0.905 (0.007)/0.134 (0.001) & \textbf{0.902 (0.007)}/\textbf{0.132 (0.000)} & 0.902 (0.007)/0.132 (0.000) \\
\addlinespace
0.9 & 40 & 0.899 (0.007)/0.801 (0.010) & 0.899 (0.007)/0.280 (0.001) & 0.899 (0.007)/\textbf{0.274 (0.001)} & 0.899 (0.007)/0.274 (0.001) \\
0.9 & 80 & \textbf{0.905 (0.007)}/0.543 (0.006) & 0.917 (0.006)/0.192 (0.001) & 0.916 (0.006)/\textbf{0.188 (0.000)} & 0.916 (0.006)/0.188 (0.000) \\
0.9 & 160 & \textbf{0.895 (0.007)}/0.382 (0.004) & 0.893 (0.007)/0.134 (0.000) & 0.893 (0.007)/\textbf{0.131 (0.000)} & 0.893 (0.007)/0.131 (0.000) \\
\hline
\end{tabular}
\end{adjustbox}
\end{table}

Across the \(3\times3\) grid in Table~\ref{tab:exp4-rho-n}, cross-study
dependence changes overlap but does not invalidate honest weighting.  The
coverage estimates fluctuate around \(0.90\) without a systematic dependence
on \(\rho\) or \(n\), while interval length decreases at the expected
\(n^{-1/2}\) scale.  RAhW-\textsc{Gibbs-CT} remains close to
RAhW-\textsc{Argmin-CT} and far shorter than
RAhW-\textsc{Uniform-CT} throughout the grid.

\clearpage
\begin{table}[H]
\centering
\scriptsize
\setlength{\tabcolsep}{3.5pt}
\renewcommand{\arraystretch}{0.85}
\caption{\revb{Simulation~3} pilot-size and tuning-parameter sensitivity for RAhW-\textsc{Gibbs-CT}. Entries are means (SE) over $2{,}500$ replications per $B$. The tuning parameter is $\xi=\kappa/\operatorname{median}_j\widehat\ell_j$\revb{. Near-oracle} mass sums weights over $|k-R|\leq1$.}
\label{tab:exp4-pilot-temperature}
\begin{adjustbox}{max width=\textwidth}
\begin{tabular}{rrccccc}
\hline
$B$ & $\kappa$ & CR & AL & Oracle weight & Near-oracle mass & $H(w)$ \\
\hline
10 & 0 & 0.905 (0.006) & 0.553 (0.007) & 0.100 (0.000) & 0.234 (0.001) & 2.303 (0.000) \\
10 & 1 & 0.895 (0.006) & 0.449 (0.006) & 0.176 (0.000) & 0.368 (0.001) & 2.223 (0.000) \\
10 & 2 & 0.896 (0.006) & 0.381 (0.005) & 0.267 (0.000) & 0.508 (0.001) & 2.026 (0.001) \\
10 & 5 & 0.888 (0.006) & 0.265 (0.003) & 0.526 (0.000) & 0.804 (0.001) & 1.349 (0.002) \\
10 & 10 & \textbf{0.900 (0.006)} & 0.218 (0.002) & 0.790 (0.000) & 0.962 (0.000) & 0.678 (0.001) \\
10 & 20 & 0.897 (0.006) & 0.192 (0.001) & 0.960 (0.000) & 0.998 (0.000) & 0.177 (0.001) \\
10 & 50 & 0.897 (0.006) & \textbf{0.188 (0.000)} & 1.000 (0.000) & 1.000 (0.000) & 0.003 (0.000) \\
\addlinespace[1pt]
25 & 0 & 0.906 (0.006) & 0.548 (0.007) & 0.100 (0.000) & 0.234 (0.001) & 2.303 (0.000) \\
25 & 1 & 0.911 (0.006) & 0.459 (0.006) & 0.176 (0.000) & 0.369 (0.001) & 2.223 (0.000) \\
25 & 2 & 0.902 (0.006) & 0.384 (0.005) & 0.267 (0.000) & 0.508 (0.001) & 2.026 (0.001) \\
25 & 5 & 0.909 (0.006) & 0.264 (0.003) & 0.526 (0.000) & 0.804 (0.001) & 1.350 (0.002) \\
25 & 10 & 0.903 (0.006) & 0.211 (0.001) & 0.791 (0.000) & 0.962 (0.000) & 0.678 (0.001) \\
25 & 20 & \textbf{0.901 (0.006)} & 0.192 (0.001) & 0.961 (0.000) & 0.998 (0.000) & 0.174 (0.001) \\
25 & 50 & 0.904 (0.006) & \textbf{0.189 (0.000)} & 1.000 (0.000) & 1.000 (0.000) & 0.003 (0.000) \\
\addlinespace[1pt]
50 & 0 & 0.901 (0.006) & 0.546 (0.007) & 0.100 (0.000) & 0.233 (0.001) & 2.303 (0.000) \\
50 & 1 & \textbf{0.900 (0.006)} & 0.456 (0.006) & 0.176 (0.000) & 0.368 (0.001) & 2.223 (0.000) \\
50 & 2 & 0.898 (0.006) & 0.379 (0.005) & 0.267 (0.000) & 0.508 (0.001) & 2.025 (0.001) \\
50 & 5 & 0.896 (0.006) & 0.258 (0.003) & 0.527 (0.000) & 0.804 (0.001) & 1.347 (0.002) \\
50 & 10 & 0.899 (0.006) & 0.214 (0.002) & 0.791 (0.000) & 0.962 (0.000) & 0.676 (0.001) \\
50 & 20 & 0.898 (0.006) & 0.192 (0.001) & 0.961 (0.000) & 0.998 (0.000) & 0.174 (0.001) \\
50 & 50 & \textbf{0.900 (0.006)} & \textbf{0.188 (0.000)} & 1.000 (0.000) & 1.000 (0.000) & 0.003 (0.000) \\
\addlinespace[1pt]
100 & 0 & 0.894 (0.006) & 0.541 (0.007) & 0.100 (0.000) & 0.235 (0.001) & 2.303 (0.000) \\
100 & 1 & 0.910 (0.006) & 0.452 (0.006) & 0.176 (0.000) & 0.369 (0.001) & 2.224 (0.000) \\
100 & 2 & \textbf{0.900 (0.006)} & 0.381 (0.005) & 0.266 (0.000) & 0.509 (0.001) & 2.027 (0.001) \\
100 & 5 & 0.898 (0.006) & 0.269 (0.003) & 0.526 (0.000) & 0.804 (0.001) & 1.350 (0.002) \\
100 & 10 & 0.901 (0.006) & 0.215 (0.002) & 0.792 (0.000) & 0.962 (0.000) & 0.677 (0.000) \\
100 & 20 & 0.895 (0.006) & 0.193 (0.001) & 0.962 (0.000) & 0.999 (0.000) & 0.173 (0.001) \\
100 & 50 & 0.894 (0.006) & \textbf{0.189 (0.000)} & 1.000 (0.000) & 1.000 (0.000) & 0.003 (0.000) \\
\hline
\end{tabular}
\end{adjustbox}
\end{table}

Table~\ref{tab:exp4-pilot-temperature} shows the marginal-design trade-off. Here $H(w)=-\sum_k w_k\log w_k$ is weight entropy, oracle weight is $w_R$, and near-oracle mass is $\sum_{k:|k-R|\leq1}w_k$\revb{. Entries} average these quantities across replications.
At \(\kappa=0\), the weights are uniform and
\(H(w)=\log(10)=2.303\).  Increasing the multiplier concentrates mass near
the efficient study and shortens the aggregate.  At \(\kappa=20\), the
oracle weight is about \(0.96\), the near-oracle mass is at least \(0.998\),
and AL is \(0.192\)--\(0.193\).  The weak dependence on \(B\) reflects the
well-separated efficiency ordering in this design and should not be
generalized.

\subsection{Computation and validation}
\label{app:exp4-computation}

The simulator draws the exact sufficient statistics for Gaussian simple
regression and uses shared Gaussian factors to preserve the specified
cross-study correlation.  This representation is distributionally
equivalent to row-level OLS but avoids repeated matrix fits\revb{. The} nuisance
intercepts do not affect the slope pivot.

All reported simulations were run on CPU nodes.  A validation with \(24\)
fixed pilot/final collections and \(2{,}000\) auxiliary draws per coupling
found a maximum atom-marginal identity gap of \(6.7\times10^{-16}\), exact
agreement under the point-mass honest-argmin weights, and a maximum empirical
marginal gap of \(0.0131\).  The reproducibility bundle contains the raw
traces, manifests, seeds, aggregation code, and tables.

	\FloatBarrier
	\clearpage
	\markboth{L. Huang, L. Pang et~al.}{References}
	\phantomsection
	\addcontentsline{toc}{section}{References}
	\bibliographystyle{biometrika}
	\bibliography{weighted_confidence_complete_refs}
	
	\makeatletter
	\ifx\@received\@empty
	\ifx\@revised\@empty\let\printhistory\relax\fi
	\fi
	\makeatother
	
\end{document}